\documentclass[11pt,a4paper]{article}

\usepackage[margin=1in]{geometry}
\usepackage[T1]{fontenc}
\usepackage[utf8]{inputenc}
\usepackage{lmodern}
\usepackage{microtype}
\usepackage{setspace}
\usepackage{parskip}
\usepackage{authblk}

\usepackage{graphicx}
\usepackage{booktabs}
\usepackage{multirow}
\usepackage{array}
\usepackage{tabularx}
\usepackage{amsmath,amssymb,bm}
\usepackage{caption}
\usepackage{subcaption}
\usepackage{tikz}
\usetikzlibrary{positioning,arrows.meta,fit,calc}
\usepackage{placeins}

\usepackage[numbers,sort&compress]{natbib}
\usepackage[hidelinks]{hyperref}
\usepackage{orcidlink}

\usepackage{xcolor}

\newcommand{\methodname}{\textsc{CADeau}}

\newif\ifshowintroheading
\showintroheadingtrue

\title{\methodname{}: Multimodal Generation of CAD Models from Text and Images}

\author[1]{Husam Jubran\orcidlink{0009-0003-4463-1015}}
\author[1]{Jürg Alexander Schiffmann\orcidlink{0000-0001-8822-9974}}
\affil[1]{Laboratory for Applied Mechanical Design, EPFL, Lausanne, Switzerland}
\affil[*]{Correspondence: \texttt{husam.jubran@epfl.ch}}

\date{}

\begin{document}
\maketitle

\begin{abstract}
Computer-aided design (CAD) models provide editable geometry for inspection, modification, manufacturing and simulation, yet generating them from design intent remains time-consuming. We present \methodname{}, a multimodal method that generates executable CadQuery programs from natural-language descriptions and multiview RGB images. We extend existing text-and-code resources into a rendered dataset of 136,132 mechanical components with RGB views, depth maps, object masks and rendering metadata. The model requires only text and RGB images at inference, while depth prediction provides auxiliary geometric supervision during training. Across realistic renderings, CAD-style screenshots and photographs of 45 physical objects, \methodname{} achieves the strongest overall geometric fidelity. On realistic renderings, it reduces median Chamfer distance by 8.8$\times$, increases median F-score@0.05 from 0.2026 to 0.8164, and raises median DINO similarity from 0.7763 to 0.9227 relative to the best external result for each metric. In human evaluation against five competing methods, \methodname{} was selected as the best reconstruction in 53.6\% of cases.

\end{abstract}

\ifshowintroheading
\section*{Introduction}
\fi

Computer-aided design (CAD) is a core representation in mechanical engineering because it encodes not only final geometry but also construction history, parametric constraints, and design intent, all of which are important for downstream editing, manufacturing, and simulation \cite{MCKINNEY1998433, gen_review}. By contrast, many generative models produce images, meshes, or point clouds that may approximate shape well but do not directly expose the editable modeling operations or feature-level structure required by conventional engineering workflows \cite{NEURIPS2019_1d72310e,wang2024llamameshunifying3dmesh, Wu_2023_ICCV}. Programmatic CAD is therefore an attractive target representation: a model can synthesize an executable construction program that can be rendered, inspected, validated, and revised within existing CAD toolchains \cite{CAD_review}.

Recent work has made substantial progress in conditional CAD generation from individual modalities. On the language side, systems such as Text2CAD, Query2CAD, CADFusion, CAD-Coder, and Text-to-CadQuery translate natural-language descriptions into parametric command sequences or executable CadQuery programs \cite{cadquery, khan2024text2cadgeneratingsequentialcad, badagabettu2024query2cadgeneratingcadmodels, wang2025texttocadgenerationinfusingvisual, doris2025cadcoderopensourcevisionlanguagemodel, xie2025texttocadquerynewparadigmcad}. On the visual side, Sketch2CAD, GenCAD, Img2CAD, CAD2Program, and CADCrafter infer editable CAD representations from sketches, drawings, or images \cite{yang2025sketch2cad3dcadmodel,gencad, wang20242dcaddrawings3d, chen2025cadcraftergeneratingcomputeraideddesign}. More recent multimodal systems, such as CAD-MLLM and cadrille, further suggest that combining language and visual evidence can improve alignment between user intent and generated geometry \cite{xu2025cadmllmunifyingmultimodalityconditionedcad,kolodiazhnyi2026cadrillemultimodalcadreconstruction}.

These developments motivate a multimodal text-and-view setting that more closely reflects practical design workflows. A designer may provide both a verbal specification and one or more reference views: text conveys semantic intent, functional information, and dimensions, while images constrain silhouette, proportions, and local geometric details. However, direct generation of executable CadQuery programs from paired text and multiview RGB observations remains comparatively underexplored. Moreover, many existing image-conditioned CAD systems operate on clean CAD-style renderings, sketches, or simplified visual inputs. Training with more realistic synthetic renderings may encourage the model to rely on geometric structure despite variations in materials, illumination, shadows, backgrounds, and viewpoint, while retaining exact correspondence between each observation and its underlying CAD geometry.

An additional challenge concerns how generated CAD models should be evaluated. Existing studies use a range of geometric, dimensional, and rendered-view metrics, including Chamfer distance, F-score, bounding-box error, and learned perceptual similarities. However, the extent to which these automatic measures reflect human judgments of reconstruction quality has received limited systematic investigation. Establishing this relationship is important both for interpreting benchmark improvements and for selecting appropriate evaluation criteria in future CAD-generation research.

The use of depth as auxiliary supervision is also motivated by biological vision. Human visual perception does not recover three-dimensional structure from RGB appearance alone; instead, the visual system combines multiple depth cues to infer surface layout, depth relationships, and object shape \cite{neural}. This suggests that depth-related prediction can provide a useful intermediate supervisory signal for learning shape-aware visual representations. In our setting, rendered depth maps are available during training because they can be generated automatically from the CAD geometry, but they are not required from the user at inference time. We therefore use depth prediction as an auxiliary task that encourages the visual tokens to encode geometry rather than appearance alone.

In this work, we introduce \methodname{}, a vision-language model for multimodal CAD generation from natural-language descriptions and multiview RGB images. We extend existing text-to-CAD and text-to-CadQuery resources into a large-scale rendered CAD dataset by adding realistic views, depth maps, object masks, and rendering metadata to paired textual descriptions and executable CadQuery programs. Unlike approaches that use visual information only as training feedback or that target command-sequence or alternative CAD representations, \methodname{} directly predicts executable CadQuery scripts and uses depth only as auxiliary supervision during training.

We primarily evaluate the method on a large realistic-rendering benchmark against strong recent baselines, including CADFusion, CAD-Coder, Text-to-CadQuery, and cadrille. We additionally evaluate transfer to clean CAD-style screenshots and, as a smaller complementary experiment, to photographs of 45 physical objects. The latter provides an initial indication that training on appearance-diverse realistic renderings can support transfer beyond the synthetic training domain, although it is not intended as a comprehensive real-world reconstruction benchmark. Controlled ablations show that rendered views, text-conditioned visual fusion, and auxiliary depth supervision each contribute to improved geometric fidelity.

We further conduct a human evaluation comparing six generation methods and systematically analyze the agreement between human rankings and a broad range of geometric, dimensional, and rendered-view metrics. Beyond validating the relative performance of the evaluated methods, this analysis provides empirical guidance on which automatic measures most closely reflect human-perceived reconstruction quality and may therefore be most informative in future CAD-generation studies.

The main contributions are:
(i) a large-scale rendered CAD dataset extending existing text-and-code resources with realistic multiview observations and geometry-aware supervision;
(ii) a multimodal model that directly generates executable CadQuery programs from text and RGB images, using auxiliary depth prediction only during training;
(iii) a comprehensive evaluation centered on realistic rendered observations, supported by controlled architectural ablations and complementary tests on CAD-style screenshots and a small real-object photograph benchmark; and
(iv) a human evaluation and systematic human--metric alignment analysis that compares six generation methods and provides empirical guidance for selecting automatic metrics that reflect human-perceived CAD reconstruction quality.

\section{Related Work}

\subsection*{Multimodal}

Multimodal learning aims to jointly process heterogeneous inputs such as text, images, video, audio, or 3D signals. Early vision--language models such as CLIP aligned images and text in a shared embedding space through contrastive pre-training \cite{clip}, while unified models such as OFA formulated multiple vision--language tasks as sequence-to-sequence generation \cite{ofa}. More recent multimodal large language models (MLLMs) extend pre-trained language models with non-textual inputs, typically using a modality encoder, a large language model, and a learnable connector that maps visual features into the language-model space.

A key difference between MLLMs lies in how multimodal fusion is performed. Token-level fusion projects image features into visual tokens and concatenates them with text tokens, as in LLaVA \cite{llava}. Query-based fusion compresses visual features through learnable queries before passing them to the language model, as in BLIP-2 and InstructBLIP \cite{blip-2,instructblip}. Feature-level fusion enables deeper interaction between modalities through cross-attention or visual expert modules, as in Flamingo and CogVLM \cite{flamingo,cogvlm}. These strategies trade off simplicity, visual detail preservation, and computational cost.

Training MLLMs usually follows a staged recipe: modality alignment on image--text pairs, multimodal instruction tuning, and optionally preference alignment to improve faithfulness and reduce hallucinations. Recent studies show that performance depends not only on the connector, but also on visual resolution, token budget, data quality, and task diversity \cite{mm1}. Models such as Qwen-VL, Qwen2.5-VL, and LLaVA-OneVision further extend this direction toward higher-resolution inputs, multi-image reasoning, and video understanding \cite{qwen-vl,qwen2.5-vl,llava-onevision}. Overall, the field has moved from simple image--text alignment toward general-purpose multimodal reasoning systems that combine strong language priors with grounded visual evidence.

\subsection*{CAD generation}

Learning-based CAD generation aims to produce editable parametric models rather than only surface-based 3D representations such as meshes or point clouds. A foundational step in this direction is DeepCAD, which represents CAD models as sequences of sketch and extrusion operations and trains a Transformer-based generative model on a large collection of CAD construction sequences \cite{deepcad}. This formulation makes CAD generation closer to sequence modeling, while preserving the procedural structure required for downstream editing.

More recent work has introduced natural language as a user-friendly interface for CAD creation. Text2CAD builds on DeepCAD by annotating CAD models with beginner-to-expert textual descriptions and training an autoregressive model to generate parametric CAD command sequences from text \cite{khan2024text2cadgeneratingsequentialcad}. Query2CAD follows a similar motivation, targeting CAD generation from natural-language queries \cite{badagabettu2024query2cadgeneratingcadmodels}. These methods show that language can provide useful design intent, but they typically rely on specialized CAD token sequences that must later be decoded into geometry.

A complementary direction is to generate executable CAD programs directly. Text-to-CadQuery reformulates text-to-CAD generation as Python-based CadQuery code generation, allowing pretrained language models to exploit their code-generation ability while producing editable CAD scripts \cite{xie2025texttocadquerynewparadigmcad}. CAD-Coder also adopts CadQuery as the output representation, and improves generation using chain-of-thought planning and reinforcement learning with geometric and format rewards \cite{doris2025cadcoderopensourcevisionlanguagemodel}. These approaches reduce the gap between language-model outputs and executable CAD models, while enabling direct validation through program execution and geometric metrics.

Recent work also explores the role of visual and multimodal feedback. CADFusion argues that CAD sequences and rendered shapes provide complementary supervision, and alternates between sequential learning from ground-truth commands and visual feedback from rendered objects \cite{wang2025texttocadgenerationinfusingvisual}. cadrille further extends CAD reconstruction to a multimodal setting by jointly considering text, multi-view images, and point clouds, followed by supervised and reinforcement-learning fine-tuning with programmatic feedback \cite{kolodiazhnyi2026cadrillemultimodalcadreconstruction}. These methods indicate a shift from single-modal CAD generation toward models that combine user intent, visual appearance, and geometric validity.

Overall, existing CAD generation methods have progressed from unconditional CAD sequence modeling, to text-conditioned parametric generation, to executable code generation and multimodal reconstruction. However, generating valid and faithful CAD programs remains challenging, especially for mechanical parts with fine local details, repeated structures, holes, symmetries, and proportions that may be difficult to fully specify from a single modality. Moreover, while recent methods have incorporated visual feedback, rendered views, point clouds, or programmatic rewards, the use of a lightweight auxiliary depth-map prediction loss to encourage geometry-aware visual representations remains comparatively underexplored. This motivates our use of depth supervision as an auxiliary training signal: depth maps are automatically available from rendered CAD geometry during training, but are not required from the user at inference time.

\section{Methods}

\subsection*{Dataset construction}
\label{sec:dataset-statistics}

We construct a multimodal CAD dataset by pairing natural-language design descriptions, executable CadQuery programs, and rendered visual observations. The textual descriptions are taken from the Text2CAD dataset~\cite{khan2024text2cadgeneratingsequentialcad}, where each CAD instance is annotated at multiple levels of specification: abstract shape descriptions (L0), beginner-level simplified descriptions (L1), intermediate geometric descriptions (L2), and expert-level detailed geometric instructions with relative values (L3). The corresponding CadQuery scripts are obtained from the Text-to-CadQuery dataset~\cite{xie2025texttocadquerynewparadigmcad}. Each sample therefore contains textual supervision of varying granularity paired with a parametric CAD program that can be executed to recover the target geometry. The text descriptions and CadQuery programs are inherited from prior datasets; our contribution is the construction of the associated multimodal visual supervision.

To generate visual supervision, we developed an automated rendering pipeline that executes each CadQuery script, exports the resulting geometry as an STL mesh, and renders it from multiple camera viewpoints. Each object is centered, automatically framed according to its bounding box, and rendered under diverse material and lighting conditions. For each CAD instance, the pipeline targets three RGB views. Alongside the RGB renderings, we also generate aligned depth maps and object masks, enabling both image-conditioned CAD generation and auxiliary geometry-aware supervision.

The realistic rendered RGB views are rendered using physically based materials and environment illumination to produce visually diverse observations. We vary object materials, support surfaces, camera viewpoints, and lighting environments so that the model is exposed to a broad range of appearance conditions while the underlying CAD geometry remains unchanged. Examples are shown in Fig.~\ref{fig:dataset_examples}. Further rendering details are provided in Appendix~\ref{app:dataset_details}.

\begin{figure*}[!t]
\centering
\includegraphics[width=\textwidth,height=0.82\textheight,keepaspectratio]{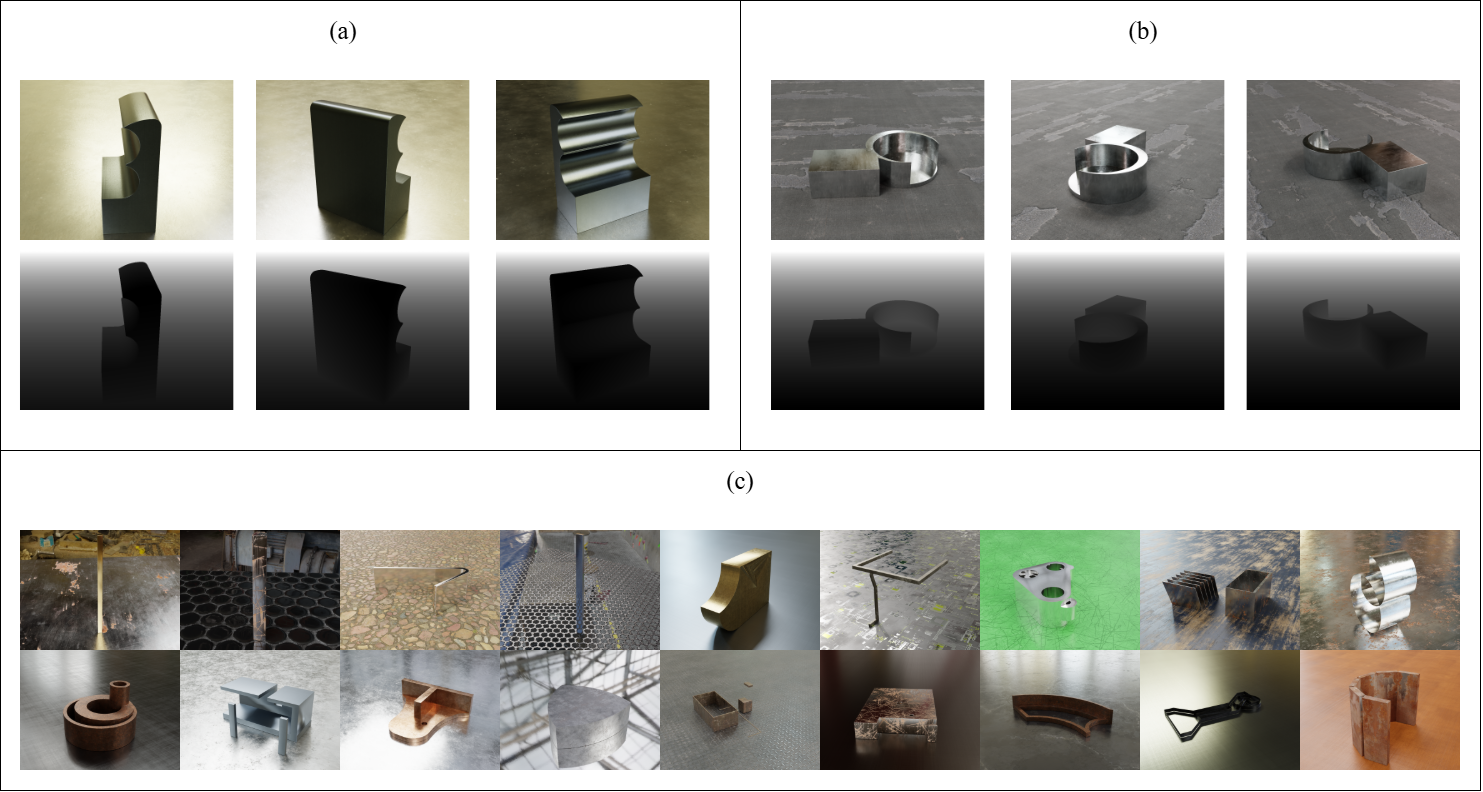}
\caption{
Examples from the proposed CAD dataset.
(a,b) Two CAD instances shown from three rendered viewpoints, together with the corresponding depth maps for each view.
(c) Additional randomly selected examples illustrating the visual diversity of the dataset, including variations in object geometry, material appearance, support surfaces, camera viewpoints, and illumination conditions.
}
\label{fig:dataset_examples}
\end{figure*}

\subsection*{Dataset statistics}

The final dataset contains 136,132 CAD instances, split into 122,519 training samples and 13,613 validation samples, with no overlap in instance identifiers. Each instance is associated with a textual description, an executable CadQuery program, a STEP file, and up to three rendered views. The generated visual assets are highly complete: 99.79\% of instances contain all three expected views, 98.84\% contain complete realistic RGB--depth--mask supervision, and 98.83\% contain the full set of expected assets across all rendering modalities. Table~\ref{tab:dataset_statistics} summarizes the dataset statistics.

\begin{table}[t]
\centering
\caption{Summary of the generated multimodal CAD dataset. The text descriptions and CadQuery programs are inherited from prior datasets; the reported visual assets are generated by our rendering pipeline.}
\label{tab:dataset_statistics}
\begin{tabular}{@{}lr@{}}
\toprule
Statistic & Value \tabularnewline
\midrule
Total CAD instances & 136,132 \tabularnewline
Training instances & 122,519 \tabularnewline
Validation instances & 13,613 \tabularnewline
Train/validation ID overlap & 0 \tabularnewline
Total listed rendered views & 407,557 \tabularnewline
Mean views per instance & 2.99 \tabularnewline
Instances with expected three views & 135,852 (99.79\%) \tabularnewline
Instances with STEP file & 136,132 (100.00\%) \tabularnewline
Complete RGB--depth--mask samples & 134,550 (98.84\%) \tabularnewline
Complete CAD-style samples & 135,842 (99.79\%) \tabularnewline
Complete all-asset samples & 134,543 (98.83\%) \tabularnewline
Number of storage shards & 781 \tabularnewline
Total storage size & 1.56 TB \tabularnewline
\bottomrule
\end{tabular}
\end{table}

\subsection*{Model architecture}

\begin{figure*}[!t]
\centering
\includegraphics[width=\textwidth,height=0.72\textheight,keepaspectratio]{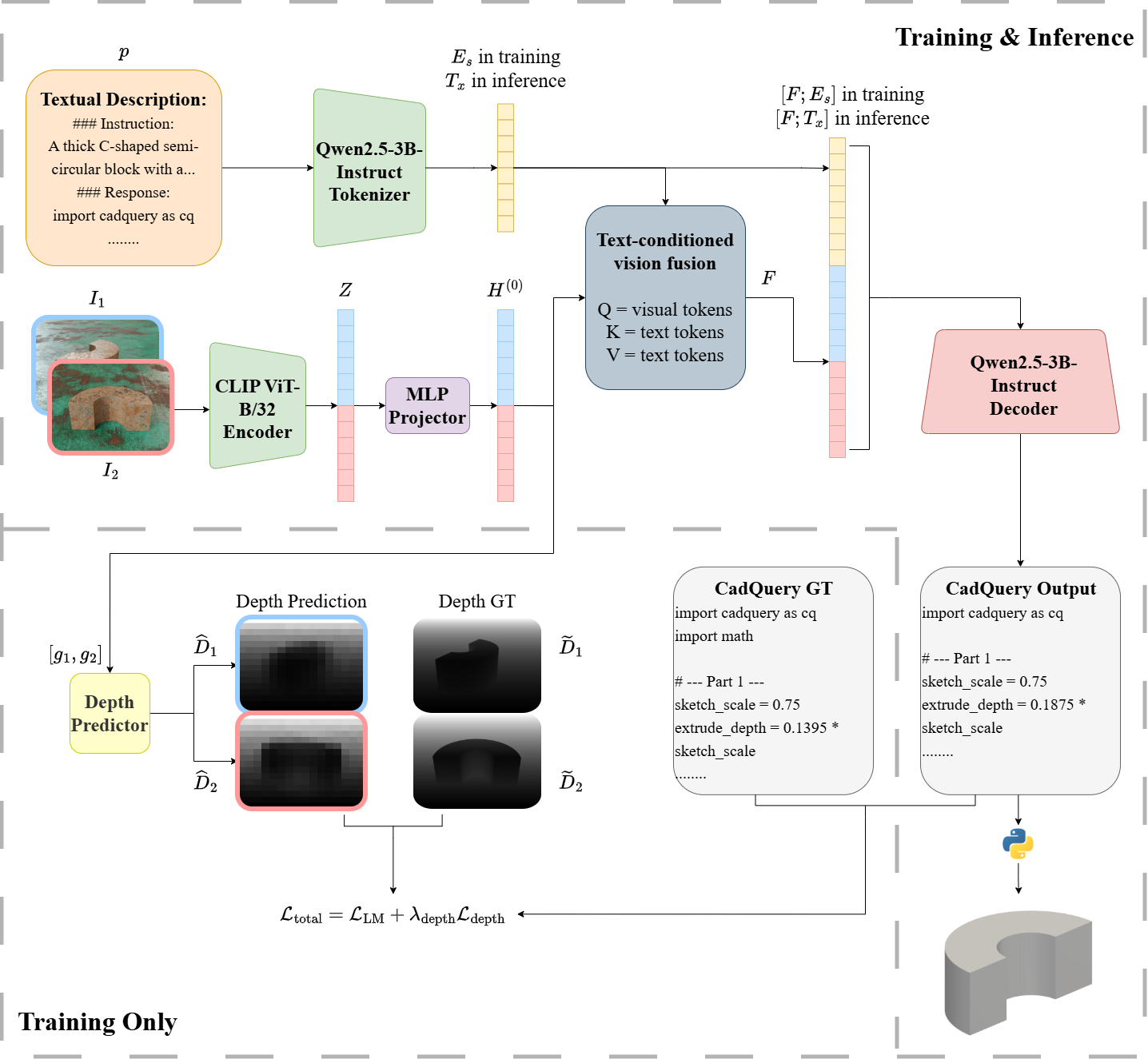}
\caption{
Overview of the proposed multimodal CAD-code generation pipeline. The model receives a natural-language description and one or more rendered RGB views of the target object. Each image is encoded into visual tokens, projected to the language-model hidden dimension, and refined by a text-conditioned vision-fusion module. The fused visual tokens are prepended to the text embeddings as a soft visual prefix and decoded autoregressively by Qwen2.5-3B-Instruct into an executable CadQuery program. During training, an auxiliary depth-prediction head supervises the visual representation using rendered depth maps. The figure illustrates the two-view case.
}
\label{fig:model_architecture}
\end{figure*}

Our model is an autoregressive multimodal CAD-code generator that predicts an executable CadQuery program from a natural-language description and one or more rendered views of the target object. Given a textual description $d$ and a set of $V$ rendered RGB images $\mathcal{I}=\{I_v\}_{v=1}^{V}$, the model generates a CadQuery token sequence $y=(y_1,\ldots,y_T)$. The language backbone is Qwen2.5-3B-Instruct~\cite{qwen2.5_instruct}. The overall pipeline is shown in Fig.~\ref{fig:model_architecture}.

\noindent\textbf{Input formulation.}
The model receives a natural-language object description $d$ and a set of rendered RGB views $\mathcal{I}=\{I_v\}_{v=1}^{V}$. The description is inserted into a fixed instruction prompt template, denoted by $p=\phi(d)$ as shown in Appendix~\ref{app:implementation_details}. During training, the language sequence contains the prompt followed by the target CadQuery program:
\begin{equation}
\label{eq:input_sequence}
s = (x_1,\ldots,x_P,y_1,\ldots,y_T,y_{\mathrm{eos}}).
\end{equation}
Here, $x=(x_1,\ldots,x_P)$ are the prompt tokens, $y=(y_1,\ldots,y_T)$ are the target CadQuery tokens, and $y_{\mathrm{eos}}$ is the end-of-sequence token. The model is trained to predict the CadQuery program conditioned on both the prompt and the rendered views.

\noindent\textbf{Image encoding.}
Each rendered image $I_v$ is resized to $224\times224$ pixels and normalized using CLIP image statistics. We encode each view independently using a pretrained CLIP ViT-B/32 visual encoder~\cite{clip}:
\begin{equation}
\label{eq:image_encoding}
Z_v = E_{\mathrm{vis}}(I_v),
\qquad
Z_v \in \mathbb{R}^{M \times D_v}.
\end{equation}
Here, $Z_v$ is the visual-token sequence for view $v$, $M$ is the number of visual tokens per view, and $D_v$ is the visual-encoder hidden dimension. Since the CLIP class token is retained, each view produces $M=50$ tokens: one class token and a $7\times7$ grid of patch tokens.

\noindent\textbf{Multi-view token construction.}
For multi-view input, the visual-token sequences from all views are concatenated along the token dimension:
\begin{equation}
\label{eq:multiview_concat}
Z=[Z_1;Z_2;\ldots;Z_V].
\end{equation}
The resulting sequence has shape
\begin{equation}
\label{eq:multiview_shape}
Z \in \mathbb{R}^{N_v \times D_v},
\qquad
N_v=VM.
\end{equation}
Thus, the two-view model receives $100$ visual tokens before projection, while the three-view model receives $150$ visual tokens.

\noindent\textbf{Visual projection.}
The visual tokens are mapped to the Qwen hidden dimension using a trainable MLP projector. Let $D_h$ denote the hidden dimension of the language model. The projected visual tokens are
\begin{equation}
\label{eq:visual_projection}
H^{(0)} = P_{\mathrm{vis}}(Z),
\qquad
H^{(0)} \in \mathbb{R}^{N_v \times D_h}.
\end{equation}
The projector is a two-layer MLP with hidden dimension 2048. These projected tokens form the initial visual prefix before text-conditioned fusion.

\noindent\textbf{Prompt-only text representation.}
The prompt tokens are embedded using the Qwen token-embedding matrix:
\begin{equation}
\label{eq:text_embedding}
T_{\mathrm{x}} = E_{\mathrm{txt}}(x),
\qquad
T_{\mathrm{x}} \in \mathbb{R}^{P \times D_h}.
\end{equation}
During training, this representation contains only the prompt tokens and excludes the ground-truth CadQuery target tokens. This prevents the fusion module from seeing the answer sequence and keeps the training-time conditioning consistent with inference.

\noindent\textbf{Text-conditioned vision fusion.}
The projected visual tokens are refined using a text-conditioned fusion module. At fusion layer $\ell$, the visual tokens attend to the prompt-token representations through cross-attention:
\begin{equation}
\label{eq:fusion_attention}
\widetilde{H}^{(\ell)}
=
H^{(\ell)}
+
\operatorname{MHA}
\left(
\operatorname{LN}\left(H^{(\ell)}\right),
\operatorname{LN}\left(T_{\mathrm{x}}\right),
\operatorname{LN}\left(T_{\mathrm{x}}\right)
\right),
\end{equation}
where $\operatorname{MHA}$ denotes multi-head attention, $\operatorname{LN}$ denotes layer normalization, and the three arguments of $\operatorname{MHA}$ are the query, key, and value sequences, respectively. The output is then passed through a feed-forward sublayer:
\begin{equation}
\label{eq:fusion_ffn}
H^{(\ell+1)}
=
\widetilde{H}^{(\ell)}
+
\operatorname{FFN}
\left(
\operatorname{LN}
\left(
\widetilde{H}^{(\ell)}
\right)
\right).
\end{equation}
In practice, we use four fusion layers, eight attention heads, residual connections, layer normalization, and feed-forward sublayers. The output of the final fusion layer is the text-conditioned visual prefix:
\begin{equation}
\label{eq:fused_prefix}
F=H^{(L)},
\qquad
F \in \mathbb{R}^{N_v \times D_h}.
\end{equation}

\noindent\textbf{Soft visual-prefix conditioning.}
The fused visual tokens are prepended to the language-token embeddings as a soft visual prefix. Let $E_s=E_{\mathrm{txt}}(s)$ be the embedding sequence of the prompt and target tokens. The language model receives in training
\begin{equation}
\label{eq:soft_prefix}
U=[F;E_s].
\end{equation}
The visual-prefix positions are included in the attention context but are not assigned language labels. Similarly, prompt tokens condition the generation but are excluded from the loss.

\noindent\textbf{Language-modeling objective.}
The model is trained with the standard autoregressive next-token prediction objective over the target CadQuery program:
\begin{equation}
\label{eq:lm_loss}
\mathcal{L}_{\mathrm{LM}}
=
-\frac{1}{T}
\sum_{t=1}^{T}
\log
p_{\Theta}
\left(
y_t
\mid
F,x,y_{<t}
\right).
\end{equation}
The loss is computed only on the target CadQuery tokens; visual-prefix and prompt-token labels are masked out.

\noindent\textbf{Auxiliary depth prediction.}
To encourage the visual representation to encode geometry-aware information, we add an auxiliary depth-prediction head during training. For each view $v$, we pool the corresponding pre-fusion projected visual tokens into a view-level representation:
\begin{equation}
\label{eq:view_pooling}
g_v
=
\operatorname{Pool}
\left(
H^{(0)}_{(v-1)M:vM}
\right),
\qquad
g_v \in \mathbb{R}^{D_h}.
\end{equation}
The depth head predicts a low-resolution depth map:
\begin{equation}
\label{eq:depth_prediction}
\widehat{D}_v
=
\sigma
\left(
D_{\mathrm{aux}}(g_v)
\right),
\qquad
\widehat{D}_v \in [0,1]^{S \times S}.
\end{equation}
Here, $S=16$, $D_{\mathrm{aux}}$ is an MLP depth decoder, and $\sigma$ is a sigmoid function.

The rendered ground-truth depth map $D_v$ is resized and normalized before supervision:
\begin{equation}
\label{eq:depth_normalization}
\widetilde{D}_v
=
\frac{
R(D_v)-\min R(D_v)
}{
\max R(D_v)-\min R(D_v)+\epsilon
}.
\end{equation}
Here, $R(\cdot)$ denotes resizing to $S\times S$, and $\epsilon$ is a small constant for numerical stability.

We supervise depth using the Smooth L1 loss. For a residual $r$, the elementwise loss is
\begin{equation}
\label{eq:smooth_l1}
\ell_{\beta}(r)
=
\begin{cases}
\dfrac{1}{2}\dfrac{r^2}{\beta},
& \text{if } |r| < \beta, \\[6pt]
|r|-\dfrac{1}{2}\beta,
& \text{otherwise}.
\end{cases}
\end{equation}
The auxiliary depth loss is
\begin{equation}
\label{eq:depth_loss}
\mathcal{L}_{\mathrm{depth}}
=
\frac{1}{V}
\sum_{v=1}^{V}
\frac{1}{S^2}
\sum_{i=1}^{S}
\sum_{j=1}^{S}
\ell_{\beta}
\left(
\widehat{D}_{v,i,j}
-
\widetilde{D}_{v,i,j}
\right).
\end{equation}

\noindent\textbf{Total objective.}
The final training objective combines the autoregressive language-modeling loss and the auxiliary depth loss:
\begin{equation}
\label{eq:total_loss}
\mathcal{L}
=
\mathcal{L}_{\mathrm{LM}}
+
\lambda_{\mathrm{depth}}
\mathcal{L}_{\mathrm{depth}}.
\end{equation}
We use $\lambda_{\mathrm{depth}}=0.03$. The main task remains executable CadQuery generation, while the auxiliary depth term regularizes the visual prefix toward geometry-aware representations.

\subsection*{Training setup}

\noindent\textbf{Optimization.}
All components of the main model are fine-tuned end-to-end: the Qwen language model, CLIP visual encoder, MLP projector, text-conditioned fusion module, and depth-prediction head. Unless otherwise specified, all internal models use the same optimization setup. We use AdamW with learning rate $1\times10^{-5}$, $\beta_1=0.9$, $\beta_2=0.999$, and weight decay 0.01. The learning rate follows a cosine schedule with 1000 warmup steps.

\noindent\textbf{Batching and precision.}
Models are trained for 10 epochs with per-device batch size 6, gradient accumulation over 2 steps, and gradient clipping at norm 1.0. This gives an effective batch size of 12 for single-GPU training. We use bfloat16 mixed precision and enable gradient checkpointing for the language model to reduce memory usage.

\noindent\textbf{Data loading.}
Training and validation samples are read from manifest files. Rendered views
and auxiliary supervision signals are loaded from tar shards. For the two-view
configuration, two of the three available rendered views are selected uniformly
at random without replacement for each sample, together with their corresponding
depth maps. To avoid expensive random access across large tar files, training
samples are ordered by shard locality, while the shard order and the sample
order within each shard are shuffled at each epoch.

\noindent\textbf{Validation and checkpointing.}
Validation is performed every 10,000 optimizer steps and at the end of each epoch. Intermediate validation is limited to 1000 validation samples for efficiency. We save checkpoints after every epoch and every 10,000 optimizer steps, and retain both the latest checkpoint and the best checkpoint according to validation loss. Training metrics, validation losses, learning rate, gradient norm, auxiliary losses, and trainable-parameter counts are logged for each experiment.

\section{Experiments}

\noindent\textbf{Evaluation benchmarks.}
We evaluate editable CAD generation under three visual input benchmarks. The first is the \textbf{realistic-rendering benchmark}, where each input consists of a natural-language description and physically based RGB renderings of the target CAD object (Fig.~\ref{fig:dataset_examples}). This benchmark evaluates whether a model can use realistic visual observations, together with the text prompt, to generate an executable CadQuery program. Unless otherwise stated, models in this benchmark are evaluated on 5000 validation instances using deterministic decoding.

The second is the \textbf{CAD-style screenshot benchmark}, where the object is shown as a clean CAD-style screenshot with reduced appearance variation, as illustrated by the input images in rows (i)--(l) of Fig.~\ref{fig:qualitative_comparison}. These images contain the same underlying CAD geometries but remove most realistic rendering effects, such as textured materials, support surfaces, and environment illumination. We include this benchmark because all the image-conditioned external baselines, CAD-Coder and the image variant of cadrille, are designed for cleaner CAD-like visual inputs rather than realistic rendered scenes. The CAD-style screenshot benchmark therefore provides a comparison closer to their intended visual domain, while also testing whether our model transfers to a cleaner screenshot-like setting despite being trained only on realistic RGB renderings. For this benchmark, we evaluate the single-view variant of our model and the image-conditioned external baselines on a 500-instance subset.

The third benchmark is the \textbf{real-object photograph benchmark}, which provides a complementary evaluation of transfer from synthetically rendered training images to photographs of physical objects. The benchmark contains 45 objects photographed using an iPhone~13 and paired with reference CadQuery models representing their ground-truth geometry. Each object is associated with a single natural-language description, whose level of geometric detail varies across instances. Representative inputs are shown in rows (m)--(n) of Fig.~\ref{fig:qualitative_comparison}. These examples illustrate several challenges that are absent or less pronounced in synthetic renderings, including cluttered backgrounds with shape-like structures, small geometric features occupying only a limited image region, real illumination and shadows, reflections, and partial occlusions. The benchmark therefore serves as a small-scale test of whether training on appearance-diverse realistic renderings supports transfer beyond the synthetic domain.

\noindent\textbf{Compared methods.}
We compare our model with recent CAD-generation systems under the same validation split and the same geometry evaluator wherever possible. Our main realistic-rendering configuration is the full multimodal model described in the Model architecture section and illustrated in Fig.~\ref{fig:model_architecture}. It uses a natural-language description and two rendered RGB views as input, and combines visual-prefix conditioning, text-conditioned visual fusion, and auxiliary depth supervision during training. For the CAD-style screenshot benchmark, we use the same architecture and training strategy, but evaluate the corresponding single-view variant.

Text-to-CadQuery and CADFusion are evaluated as text-conditioned baselines. CAD-Coder is evaluated as an image-conditioned baseline using a single rendered view and a fixed generic CadQuery-generation instruction, following the image-prompted usage setting described in CAD-Coder~\cite{doris2025cadcoderopensourcevisionlanguagemodel}; it does not receive the ground-truth textual description. We also evaluate the text and image variants of cadrille where applicable. In the released interface used for our main experiments, cadrille accepts either textual or visual input for a given run, rather than a joint text-and-image prompt, so we report these variants separately~\cite{kolodiazhnyi2026cadrillemultimodalcadreconstruction}. The image-input interface expects four views. Because our realistic-rendering dataset contains at most three views per instance, we provide all three available views and obtain the fourth by resampling one of them.

In the real-world single-image setting described in the cadrille paper, the input photograph is first converted into an intermediate 3D representation using InstantMesh~\cite{instantmesh}, from which point clouds or rendered multiview images are subsequently provided to cadrille. Since this complete InstantMesh-based preprocessing pipeline was not available in the released repository at the time of our main evaluation, the main benchmark uses the released image-input mode directly on our realistic RGB renderings. To assess whether this input mismatch disadvantages cadrille, we additionally conduct a dedicated input-diagnostic experiment in Appendix~\ref{app:cadrille_input_diagnostics}. In this diagnostic, cadrille receives four views generated using its paper-style multiview preprocessing, matching its expected visual input format. We evaluate \methodname{} on the same processed visual domain using its standard two-view input. This controlled comparison separates differences attributable to input preprocessing from those attributable to the generative models themselves.

CADFusion produces a structured CAD command sequence rather than CadQuery code; we therefore use the official CADFusion conversion pipeline to translate the predicted command sequence into geometry for STEP/STL export and geometric evaluation, while treating code-level text similarity as not applicable for this baseline~\cite{wang2025texttocadgenerationinfusingvisual}.

\noindent\textbf{Model size.}
\methodname{} contains approximately 3.39 billion parameters, including the
Qwen language backbone, CLIP visual encoder, visual projector,
text-conditioned fusion module, and auxiliary depth-prediction head. The
reported values denote total model parameters, including the language
backbone, visual encoder, and any method-specific projection or fusion
components included in the evaluated architecture. This is only moderately
larger than the Qwen-only baseline at 3.18 billion parameters and
Text-to-CadQuery at 3.09 billion parameters, while remaining substantially
smaller than CADFusion at 9.09 billion parameters and CAD-Coder at 13.35
billion parameters. The text and image variants of cadrille use the same
2.21-billion-parameter backbone. These comparisons indicate that the
performance improvements of \methodname{} are unlikely to arise solely from
a larger parameter count.

\noindent\textbf{Main component ablation.}
To isolate the contribution of each pipeline component, we evaluate a set of controlled variants around the full two-view multimodal model. We first compare against a text-only Qwen model and a simple visual-concatenation model to measure whether rendered views improve CAD-code generation beyond language alone. We then compare simple visual concatenation with text-conditioned visual fusion to measure the effect of cross-attention-based visual refinement. Finally, we compare fusion models with and without auxiliary depth supervision to test whether geometry-aware visual supervision improves the learned representation. Additional controlled variants, including depth-decoder design, auxiliary-loss weighting, text-drop robustness, visual encoder choice, and multiview settings, are reported in Appendix~\ref{app:ablation_studies}.

\noindent\textbf{Human evaluation.}
We conducted a human evaluation to complement the automatic geometric and
perceptual metrics. The study protocol received formal approval from the EPFL
Human Research Ethics Committee (HREC No.~HREC000789). Thirty evaluators were
initially assigned across 15 groups, with two evaluators assigned independently
to each group. Two invited evaluators did not participate, each from a
different group, resulting in 28 participants: 13 groups were evaluated by two
participants and two groups by one participant. Participants were recruited
from the Laboratory for Applied Mechanical Design (LAMD) at EPFL.
Participation was voluntary, and all participants provided informed consent
before beginning the study. Of the 28 participants, 26 had backgrounds in
mechanical engineering and varying levels of experience using CAD software.
The remaining two participants had backgrounds in other disciplines, providing
broader disciplinary diversity within the participant pool. Participants
received no financial compensation for taking part in the study.

Each participant evaluated between 28 and 30 CAD cases. For every case,
participants were shown the ground-truth object and six anonymized candidate
reconstructions, each rendered from the same three viewpoints. The candidate
identities were hidden using labels A--F, and their ordering was randomized
independently for each case. Participants were asked to select the candidate
that best matched the ground truth, followed by the second-best and third-best
candidates. They then rated the quality of their selected best match on a
three-point ordinal scale: 3 for a very good match, 2 for a partial match, and
1 for a poor match. The resulting rankings were used to compare the methods at
Rank~1, Rank~2, and Rank~3, as well as using cumulative Top-1, Top-2, and Top-3
preference rates.

\noindent\textbf{Metrics.}
We evaluate generated CAD programs using validity, geometric fidelity,
perceptual similarity, and efficiency metrics. The main paper reports the
compact set of metrics used in
Tables~\ref{tab:main_results_realistic},
\ref{tab:main_ablation},
\ref{tab:solidworks_results}, and
\ref{tab:real_object_results}; additional diagnostic variants are described
in Appendix~\ref{app:additional_metrics}.

\noindent\textbf{Geometry preprocessing.} For geometric evaluation, the predicted and ground-truth CAD objects are converted to triangle meshes, and we sample surface point clouds $P$ and $G$ from the predicted and ground-truth meshes, respectively. The raw metric is computed directly in the original coordinate frame. Because a generated CAD program may recover the correct shape while differing in global translation, scale, or orientation, we also compute an alignment-tolerant variant. Each point cloud is centered at its centroid and normalized by its root-mean-square distance from the centroid: \begin{equation} \label{eq:metrics_main_rms_normalization} \widetilde{P} = \frac{P-\mu_P}{s_P}, \qquad s_P = \sqrt{ \frac{1}{|P|} \sum_{p \in P} \lVert p-\mu_P\rVert_2^2 }. \end{equation} The same normalization is applied to $G$. We then compute principal-component bases $B_P$ and $B_G$ for the normalized point clouds and align the predicted point cloud to the ground truth by \begin{equation} \label{eq:metrics_main_pca_alignment} \widetilde{P}_{S} = \widetilde{P} B_P S B_G^\top , \end{equation} where $S$ is a diagonal sign-flip matrix. In the main paper, PCA-aligned metrics use the rotation-only variant, which considers only sign flips with $\det(S)=+1$. Reflection-tolerant variants are reported in the Appendix~\ref{app:additional_benchmark_results}. 

\noindent\textbf{Chamfer distance.} The first geometric metric is the symmetric squared Chamfer distance, \begin{equation} \label{eq:metrics_main_chamfer} d_{\mathrm{CD}}(P,G) = \frac{1}{|P|} \sum_{p \in P} \min_{g \in G} \lVert p-g\rVert_2^2 + \frac{1}{|G|} \sum_{g \in G} \min_{p \in P} \lVert g-p\rVert_2^2 . \end{equation} This follows standard point-set evaluation practice in 3D reconstruction~\cite{fan2016pointsetgenerationnetwork}. Lower values indicate better geometric agreement. In the main tables, ``Chamfer'' denotes the median raw Chamfer distance, while ``PCA-Chamfer'' denotes the median Chamfer distance after the PCA rotation alignment in Eq.~\ref{eq:metrics_main_pca_alignment}. The raw score measures agreement in the original CAD coordinate frame, while PCA-Chamfer indicates whether the generated object has the correct shape up to global pose. 

\noindent\textbf{F-score.} To complement Chamfer distance, we report F-score at the largest normalized threshold, $\tau=0.05$. After centering, scaling, and PCA rotation alignment, precision is the fraction of predicted surface points within distance $\tau$ of the ground-truth surface, and recall is the fraction of ground-truth surface points within distance $\tau$ of the predicted surface: \begin{equation} \label{eq:metrics_main_precision_recall} \mathrm{Prec}_{\tau} = \frac{1}{|P|} \sum_{p \in P} \mathbf{1} \left[ \min_{g \in G} \lVert p-g\rVert_2 < \tau \right], \qquad \mathrm{Rec}_{\tau} = \frac{1}{|G|} \sum_{g \in G} \mathbf{1} \left[ \min_{p \in P} \lVert g-p\rVert_2 < \tau \right]. \end{equation} The F-score is \begin{equation} \label{eq:metrics_main_fscore} F_{\tau} = \frac{ 2\,\mathrm{Prec}_{\tau}\,\mathrm{Rec}_{\tau} }{ \mathrm{Prec}_{\tau}+\mathrm{Rec}_{\tau} }. \end{equation} Unlike Chamfer distance, F-score measures the fraction of the reconstructed surface that lies within a fixed tolerance of the target surface, and is commonly used as a complementary 3D reconstruction metric~\cite{tatarchenko2019singleview3dreconstructionnetworks}. Higher values indicate better surface overlap. 

\noindent\textbf{Bounding-box error.} Because CAD models must preserve dimensions as well as shape, we also report bounding-box relative error. Let $b_{\mathrm{pred},k}$ and $b_{\mathrm{gt},k}$ denote the predicted and ground-truth axis-aligned bounding-box sizes along axis $k \in \{x,y,z\}$. The bounding-box error is \begin{equation} \label{eq:metrics_main_bbox_error} e_{\mathrm{bbox}} = \frac{1}{3} \sum_{k \in \{x,y,z\}} \frac{ \left| b_{\mathrm{pred},k} - b_{\mathrm{gt},k} \right| }{ \left| b_{\mathrm{gt},k} \right| +\epsilon }. \end{equation} Lower values indicate better dimensional agreement. 

\noindent\textbf{Multiview rendered similarity.} As a perceptual complement to point-cloud metrics, we render the predicted and ground-truth meshes from six fixed viewpoints after the same normalization and PCA rotation alignment. We extract DINOv2 features from the rendered views and average the cosine
similarity between corresponding CLS-token features across the six viewpoints
for each evaluated case~\cite{oquab2024dinov2learningrobustvisual}. The main
tables report the median of these case-level similarities across the
successfully evaluated geometries. This metric captures whether the generated object appears similar to the reference from multiple views. Higher values indicate better rendered-view similarity. 

\noindent\textbf{Efficiency.} Finally, we report inference time per sample. This measures the wall-clock time required to generate the CAD program, excluding downstream manual editing. Lower values indicate faster generation.

\section{Results}

\noindent\textbf{Realistic-rendering benchmark.}
Table~\ref{tab:main_results_realistic} reports the main comparison on the realistic-rendering benchmark. The full multimodal model achieves the strongest geometric accuracy among all evaluated methods. It obtains a median Chamfer distance of $0.0158$, compared with $0.1390$ for Text-to-CadQuery, $0.1833$ for CAD-Coder, $0.4024$ for CADFusion, $7002.4748$ for cadrille-text, and $9478.6945$ for cadrille-image. This corresponds to an $8.8\times$ reduction in median Chamfer distance relative to the best external baseline. The same trend appears under alignment-tolerant evaluation: our model reaches a PCA-aligned Chamfer distance of $0.0043$, which is $11.5\times$ lower than the best external baseline.

The improvement is also reflected in overlap and rendered-view similarity metrics. Our model achieves an F-score@0.05 of $0.8164$, compared with $0.2026$ for the strongest external baseline, and a multi-view DINO-CLS similarity of $0.9227$, compared with $0.7763$ for the strongest external baseline. cadrille-text and cadrille-image both produce executable outputs for a substantial fraction of samples, but their exported geometries are often poorly aligned with the target objects in this evaluation setting, leading to large Chamfer and bounding-box errors. These results show that the programs generated by \methodname{} are not only executable, but also substantially closer to the target geometry and rendered appearance. Although several baselines achieve high execution rates, their generated geometries are often much less faithful to the target object. This confirms that execution success alone is insufficient for evaluating CAD generation.

Qualitative results are shown in
Fig.~\ref{fig:qualitative_comparison}. The textual descriptions used for
these examples are listed in Appendix
Table~\ref{tab:qualitative_text_prompts}. In the realistic-rendering examples, rows (a)--(h), \methodname{} often produces geometries that are closer to the ground truth than those of the compared methods, despite substantial variation in object material, lighting, camera viewpoint, and background. Row (b) illustrates a challenging case in which the target object is very thin and barely visible in the rendered image. In this example, the visual evidence alone is ambiguous, and the results suggest that the textual description provides an important complementary signal; methods that use the text input are better able to recover the intended thin geometry. This supports the motivation for multimodal conditioning, where language can compensate when the image is visually ambiguous, while the image can constrain geometry when the text is underspecified. Row (d) shows a failure case for our model: the generated geometry is less faithful than the outputs of CAD-Coder and cadrille-image. One possible explanation is that the strong shadowing and dark interior region in the input image make the object boundaries harder to interpret, leading the model to infer an incorrect structure.

\begin{table}[t]
\centering
\caption{
Main comparison on the realistic-rendering benchmark.
Execution is reported as the percentage of attempted samples that execute
successfully. Chamfer, PCA-Chamfer, F-score@0.05, DINO similarity, and
bounding-box error are medians over successfully evaluated geometries.
Inference time is the mean wall-clock time per sample.
Best values are shown in bold.
}
\label{tab:main_results_realistic}
\scriptsize
\setlength{\tabcolsep}{3.0pt}
\renewcommand{\arraystretch}{1.12}
\resizebox{\linewidth}{!}{%
\begin{tabular}{@{}l l r r r r r r r@{}}
\toprule
Method & Input & Exec. $\uparrow$ & Chamfer $\downarrow$ & PCA-Chamfer $\downarrow$ & F@0.05 $\uparrow$ & DINO $\uparrow$ & BBox err. $\downarrow$ & Time $\downarrow$ \tabularnewline
\midrule
Text-to-CadQuery & Text & 99.1 & 0.1390 & 0.1079 & 0.1107 & 0.7141 & 0.9193 & \textbf{0.50} \tabularnewline
CADFusion & Text & 94.2 & 0.4024 & 0.1133 & 0.1143 & 0.6995 & 2.7941 & 8.57 \tabularnewline
CAD-Coder & Image & \textbf{99.4} & 0.1833 & 0.0494 & 0.2026 & 0.7763 & 1.1971 & 30.95 \tabularnewline
cadrille-text & Text & 96.4 & 7002.4748 & 0.3921 & 0.0311 & 0.4357 & 330.4846 & 2.16 \tabularnewline
cadrille-image & Image & 71.6 & 9478.6945 & 0.1860 & 0.1113 & 0.5364 & 712.0975 & 6.51 \tabularnewline
Qwen-only & Text & \textbf{99.4} & 0.0815 & 0.0714 & 0.1318 & 0.7890 & 0.6436 & 1.99 \tabularnewline
\textbf{Ours} & Text + 2 views & 95.7 & \textbf{0.0158} & \textbf{0.0043} & \textbf{0.8164} & \textbf{0.9227} & \textbf{0.1199} & 2.76 \tabularnewline
\bottomrule
\end{tabular}%
}
\end{table}

\begin{figure*}[!t]
\centering
\includegraphics[width=\textwidth]{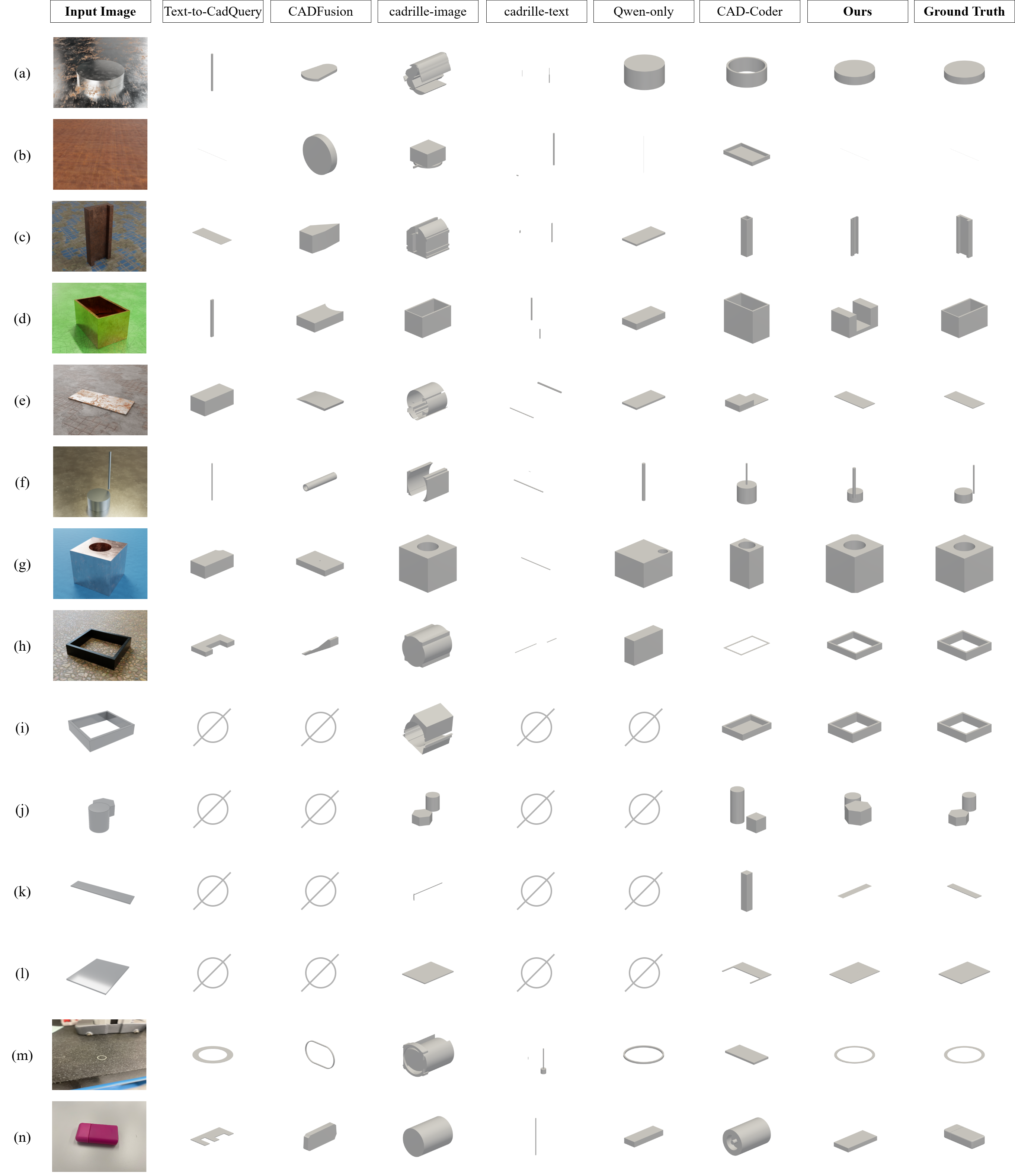}
\caption{
Qualitative comparison of generated CAD outputs across different methods.
Each row shows one example, and each column shows the corresponding result
from a different model together with the input image and ground-truth geometry.
Rows (a)--(h) correspond to the realistic-rendering benchmark. In this
setting, our model uses text and two RGB views, although only one input view
is shown for compactness.
Rows (i)--(l) correspond to the CAD-style screenshot benchmark. In this
setting, our model uses text and a single CAD-style image.
Rows (m)--(n) correspond to the real-object photograph benchmark, containing
photographs of physical objects. CAD-Coder receives
one photograph, whereas our model receives two photographs together with a
textual description.
Overall, the figure compares the visual fidelity of the generated geometries
across synthetic renderings, CAD-style screenshots, and real-object photographs.
}
\label{fig:qualitative_comparison}
\end{figure*}

\noindent\textbf{Human evaluation.}
The human evaluation supports the conclusions obtained from the automatic
metrics. We analyze 806 complete Top-3 rankings covering 443 distinct CAD
cases. Because 13 groups were evaluated by two participants while two groups
were evaluated by one participant, we first average the judgments within each
case and then average across cases, so that every CAD case receives equal
weight. As reported in Table~\ref{tab:human_evaluation_main}, \methodname{} was
selected as the best reconstruction in 53.6\% of cases, with a 95\%
case-bootstrap confidence interval of 49.3--57.9\%. The next-highest Top-1 rate
was obtained by cadrille-image at 22.8\%, followed by CAD-Coder at 9.5\%.
\methodname{} appeared among the first two selections in 83.0\% of cases and
among the first three in 90.9\%, and achieved a mean human-ranking score of
2.274 out of 3.

The pairwise results show the same pattern. Among comparisons in which at least
one of the two methods was ranked, participants preferred \methodname{} over
cadrille-image in 72.2\% of comparisons, CAD-Coder in 83.0\%, CADFusion in
87.1\%, Text-to-CadQuery in 88.6\%, and cadrille-text in 92.8\%. Agreement
between evaluators was also high. Across the 13 groups with two completed
evaluations, the evaluators selected the same first-ranked method in 84.1\% of
jointly evaluated cases, corresponding to Cohen's $\kappa=0.755$. The mean
Spearman correlation between their complete six-method ranking-score vectors
was 0.846. Agreement on the three-level quality rating was 82.4\%, with a
quadratic weighted $\kappa$ of 0.808.

Across the 833 answered quality questions, the best available reconstruction
was rated as a very good match in 67.2\% of judgments, a partial match in
22.1\%, and a poor match in 10.7\%. These results indicate that
\methodname{} is not only favored more frequently than the competing methods,
but is also consistently placed among the strongest candidate reconstructions.

\begin{table}[t]
\centering
\caption{
Human evaluation on the realistic-rendering benchmark.
Top-$k$ denotes the cumulative percentage of cases in which a method was
included among the first $k$ selections. Results are case-weighted so that
cases evaluated by two participants do not receive greater weight than cases
evaluated by one participant. The human score assigns 3 points to first place,
2 to second, 1 to third, and 0 when unranked. The Top-1 column includes
95\% case-bootstrap confidence intervals. Best values are shown in bold.
}
\label{tab:human_evaluation_main}
\scriptsize
\setlength{\tabcolsep}{4.0pt}
\renewcommand{\arraystretch}{1.12}
\resizebox{0.80\linewidth}{!}{%
\begin{tabular}{@{}lrrrr@{}}
\toprule
Method
& Top-1 (\%)
& Top-2 (\%)
& Top-3 (\%)
& Human score $\uparrow$ \\
\midrule
Text-to-CadQuery
& 4.3 [2.7, 6.1]
& 19.1
& 46.4
& 0.698 \\

CADFusion
& 6.8 [4.6, 9.0]
& 17.7
& 38.8
& 0.633 \\

CAD-Coder
& 9.5 [7.1, 12.1]
& 41.1
& 67.7
& 1.183 \\

cadrille-text
& 3.0 [1.7, 4.5]
& 7.1
& 18.3
& 0.284 \\

cadrille-image
& 22.8 [19.2, 26.6]
& 32.1
& 37.9
& 0.928 \\

\textbf{Ours}
& \textbf{53.6 [49.3, 57.9]}
& \textbf{83.0}
& \textbf{90.9}
& \textbf{2.274} \\
\bottomrule
\end{tabular}%
}
\end{table}

\noindent\textbf{Agreement between automatic metrics and human judgments.}
We additionally examine whether the automatic evaluation metrics rank the six
candidate reconstructions consistently with the human evaluators. The primary
statistic is the mean within-case Spearman correlation, computed between the
metric values and human ranking scores across the candidates for the same CAD
case. The strongest agreement is obtained by the centered-and-scaled multiview
DINO patch-Chamfer similarity, with a mean Spearman correlation of
$\rho=0.735$ (95\% bootstrap confidence interval 0.705--0.763). This is
followed by centered-and-scaled DINO patch-correlation similarity at
$\rho=0.719$ and centered-and-scaled DINO-CLS similarity at $\rho=0.718$.
Among the compact metrics reported in the main benchmark, PCA-aligned
DINO-CLS reaches $\rho=0.678$, bounding-box error reaches $\rho=0.624$,
PCA-Chamfer reaches $\rho=0.598$, raw Chamfer reaches $\rho=0.535$, and
F-score@0.05 reaches $\rho=0.535$.

These results show that all principal metrics provide meaningful signals of
human-perceived reconstruction quality, while multiview DINO-based similarities
correspond most closely to visual human judgments in our evaluation. Based on
this evidence, we recommend that future CAD-generation benchmarks report a
multiview DINO-based measure, such as the centered-and-scaled patch-Chamfer
variant, alongside geometric and dimensional metrics. Such a metric should not
replace Chamfer distance, F-score, or dimensional errors, which capture
complementary properties of the generated CAD model, but can provide a more
human-aligned assessment of rendered shape similarity. The complete
metric--human correlation analysis is provided in
Appendix~\ref{app:human_metric_alignment}.

\noindent\textbf{Main component ablation.}
Table~\ref{tab:main_ablation} summarizes the main architecture ablation. Adding rendered views to the text-only model substantially improves geometric fidelity: median Chamfer decreases from $0.0815$ to $0.0506$, PCA-Chamfer decreases from $0.0714$ to $0.0188$, and F-score@0.05 increases from $0.1318$ to $0.4149$. Text-conditioned fusion further improves the result, reducing Chamfer to $0.0220$ and PCA-Chamfer to $0.0057$, while increasing F-score@0.05 to $0.7364$ and DINO similarity to $0.9149$. Finally, adding the auxiliary pre-fusion depth objective gives the best overall geometry, reaching a Chamfer distance of $0.0158$, PCA-Chamfer of $0.0043$, F-score@0.05 of $0.8164$, DINO similarity of $0.9227$, and bounding-box error of $0.1199$. This progression supports the role of each component: visual evidence improves over text alone, text-conditioned fusion improves how visual information is used, and auxiliary depth supervision encourages more geometry-aware representations. The execution rate remains high across all variants, although the strongest geometry is obtained by the full multimodal model rather than by the model with the highest execution rate.

\begin{figure*}[!t]
\centering
\includegraphics[width=\textwidth]{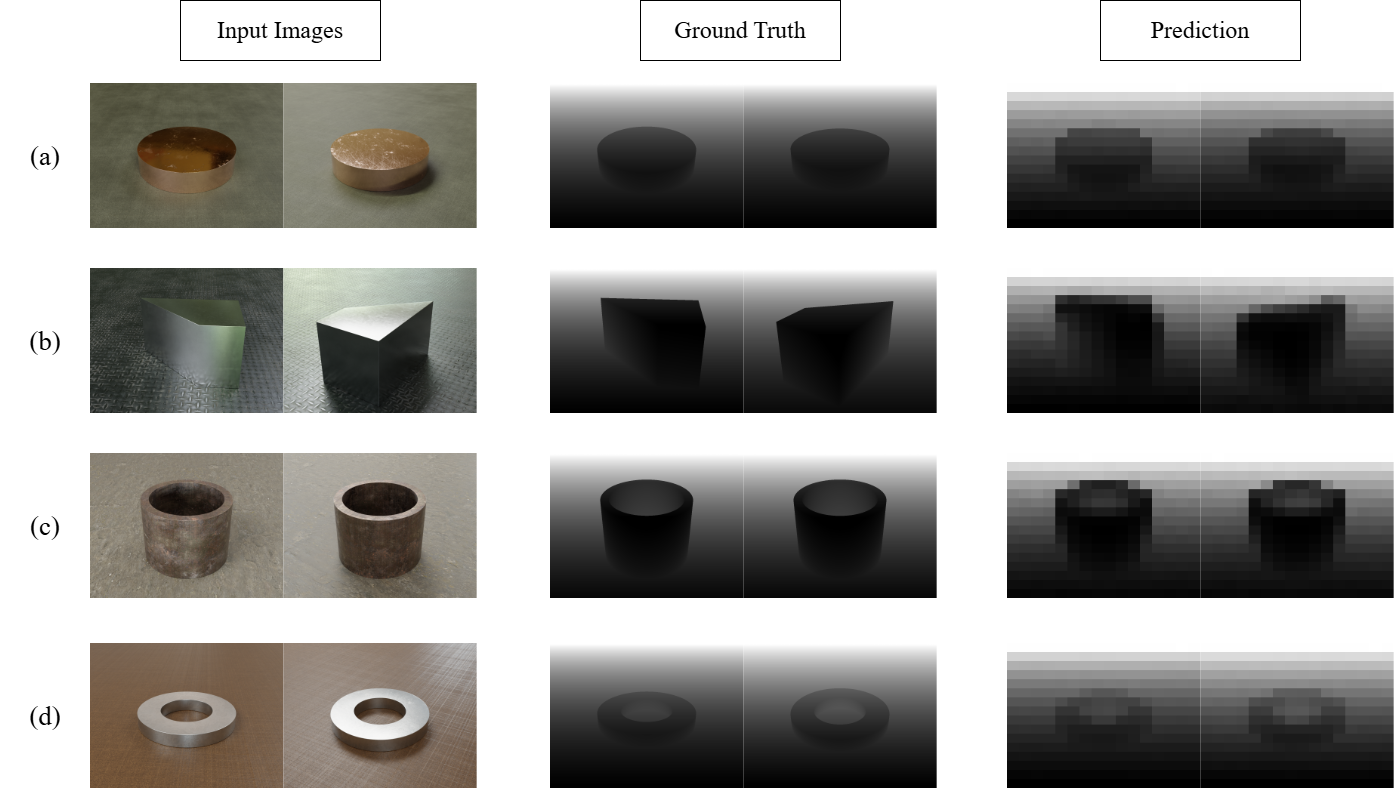}
\caption{
Examples of auxiliary depth prediction on the realistic-rendering benchmark.
Each row shows the input RGB rendering, the corresponding ground-truth depth map, and the predicted depth map from the auxiliary depth head.
The predicted depth maps are intentionally low resolution, $16\times16$, because the depth objective is used only as an auxiliary training signal rather than as an output required at inference time.
Even at this coarse resolution, the predictions capture useful geometric structure, such as diagonal surfaces and hollow regions, which encourages the image encoder and visual-prefix representation to encode depth-aware shape information.
}
\label{fig:depth_prediction_examples}
\end{figure*}

Figure~\ref{fig:depth_prediction_examples} provides qualitative examples of the auxiliary depth-prediction task used during training. Row (a) shows a simple case in which the predicted $16\times16$ depth map captures the coarse foreground--background structure of the object. Row (b) is more informative: despite the low output resolution, the depth head recovers the diagonal part of the object, suggesting that the visual representation has learned a geometry-aware cue that can help the CAD decoder infer the correct slanted structure. Rows (c) and (d) show cases where the model identifies hollow regions in the object, which is important for predicting the correct CAD geometry rather than only the outer silhouette. Importantly, these depth maps are not used as inputs at inference time; the CAD program is generated only from the text prompt and RGB views. The depth objective is used only during training to guide the visual representation toward depth-aware shape information, which is consistent with the improvement observed when auxiliary depth supervision is added in Table~\ref{tab:main_ablation}.

Training and validation curves for these ablation models are provided in Appendix~\ref{app:ablation_training_curves}.

\begin{table}[t]
\centering
\caption{
Main component ablation on the realistic-rendering benchmark.
Each row adds one component to the previous configuration: rendered visual
tokens, text-conditioned fusion, and auxiliary depth supervision.
Execution is reported as the percentage of attempted samples that execute
successfully. Chamfer, PCA-Chamfer, F-score@0.05, DINO similarity, and
bounding-box error are medians over successfully evaluated geometries.
Inference time is the mean wall-clock time per sample.
Best values are shown in bold.
}
\label{tab:main_ablation}
\scriptsize
\setlength{\tabcolsep}{3.0pt}
\renewcommand{\arraystretch}{1.12}
\resizebox{\linewidth}{!}{%
\begin{tabular}{@{}l l r r r r r r r@{}}
\toprule
Model & Input & Exec. $\uparrow$ & Chamfer $\downarrow$ & PCA-Chamfer $\downarrow$ & F@0.05 $\uparrow$ & DINO $\uparrow$ & BBox err. $\downarrow$ & Time $\downarrow$ \tabularnewline
\midrule
Qwen-only & Text & \textbf{99.4} & 0.0815 & 0.0714 & 0.1318 & 0.7890 & 0.6436 & \textbf{1.99} \tabularnewline
+ CLIP views & Text + 2 views & 96.1 & 0.0506 & 0.0188 & 0.4149 & 0.8568 & 0.3016 & 2.96 \tabularnewline
+ text-conditioned fusion & Text + 2 views & 96.5 & 0.0220 & 0.0057 & 0.7364 & 0.9149 & 0.1518 & 2.60 \tabularnewline
\textbf{Ours} & Text + 2 views & 95.7 & \textbf{0.0158} & \textbf{0.0043} & \textbf{0.8164} & \textbf{0.9227} & \textbf{0.1199} & 2.76 \tabularnewline
\bottomrule
\end{tabular}%
}
\end{table}

\noindent\textbf{CAD-style screenshot benchmark.}
Table~\ref{tab:solidworks_results} reports the comparison on the CAD-style screenshot benchmark. Despite the domain shift in this case, the single-view version of our model achieves the strongest geometric accuracy in this setting, with a median Chamfer distance of $0.0273$ and F-score@0.05 of $0.7393$, compared with $0.2009$ and $0.2864$ for CAD-Coder. This indicates that the learned multimodal representation remains effective when realistic rendering effects are removed and transfers to a cleaner screenshot-like visual domain.

Rows (i)--(l) of Fig.~\ref{fig:qualitative_comparison} show examples from the plain CAD-style screenshot setting. The corresponding abstract-level textual descriptions are also reported in Appendix Table~\ref{tab:qualitative_text_prompts}, making clear that our model uses both the CAD-style view and the inherited Text2CAD prompt in this setting. Although our model was trained primarily on realistic renderings rather than CAD-style screenshots, it still produces outputs that are visually closer to the ground truth than those of the image-conditioned baselines in several cases. This is notable because the competing image-based methods are better matched to this cleaner visual domain. The results suggest that the visual representation learned from realistic rendered images transfers effectively to simpler CAD-style inputs, supporting the model's ability to generalize across rendering styles.

\begin{table}[t]
\centering
\caption{
Comparison on the CAD-style screenshot benchmark.
The benchmark uses a 500-instance subset and evaluates the single-view version
of our model against image-conditioned baselines.
Execution is reported as the percentage of attempted samples that execute
successfully. Chamfer, PCA-Chamfer, F-score@0.05, DINO similarity, and
bounding-box error are medians over successfully evaluated geometries.
Inference time is the mean wall-clock time per sample.
Best values are shown in bold.
}
\label{tab:solidworks_results}
\scriptsize
\setlength{\tabcolsep}{3.2pt}
\renewcommand{\arraystretch}{1.12}
\resizebox{\linewidth}{!}{%
\begin{tabular}{@{}l l r r r r r r r@{}}
\toprule
Method & Input & Exec. $\uparrow$ & Chamfer $\downarrow$ & PCA-Chamfer $\downarrow$ & F@0.05 $\uparrow$ & DINO $\uparrow$ & BBox err. $\downarrow$ & Time $\downarrow$ \tabularnewline
\midrule
CAD-Coder & Image & \textbf{99.4} & 0.2009 & 0.0256 & 0.2864 & 0.8366 & 1.3202 & 23.90 \tabularnewline
cadrille-image & Image & 67.8 & 10866.9341 & 0.1256 & 0.1517 & 0.5376 & 800.8637 & 7.66 \tabularnewline
\textbf{Ours} & Text + 1 view & 97.0 & \textbf{0.0273} & \textbf{0.0061} & \textbf{0.7393} & \textbf{0.9041} & \textbf{0.2424} & \textbf{2.84} \tabularnewline
\bottomrule
\end{tabular}%
}
\end{table}

\noindent\textbf{Real-object photograph benchmark.}
Table~\ref{tab:real_object_results} reports the results on the real-object
photograph benchmark, consisting of 45 physical objects, each paired with a
single textual description whose level of geometric detail varies across
instances. \methodname{} achieves the strongest performance across all three
primary reconstruction metrics. Compared with CADFusion, the strongest
external baseline on these metrics, \methodname{} reduces PCA-Chamfer from
$0.0438$ to $0.0400$, increases F-score@0.05 from $0.2170$ to $0.2938$, and
improves DINO similarity from $0.6529$ to $0.6964$. These correspond to an
8.7\% reduction in PCA-Chamfer, a 35.4\% improvement in F-score, and a 6.7\%
improvement in DINO similarity.

The comparison with the Qwen-only text baseline further demonstrates the
contribution of the photographic inputs. Relative to Qwen-only, \methodname{}
reduces PCA-Chamfer from $0.0681$ to $0.0400$, increases F-score@0.05 from
$0.1438$ to $0.2938$, and improves DINO similarity from $0.5875$ to $0.6964$.
These correspond to a 41.3\% reduction in PCA-Chamfer, a 104.3\% improvement
in F-score, and an 18.5\% improvement in DINO similarity. The execution rate
also increases from 86.7\% for Qwen-only to 100.0\% for the multimodal model.
This comparison indicates that the photographs provide substantial geometric
information beyond that available from the textual descriptions alone.

\methodname{} achieves a 100.0\% execution rate, matching CAD-Coder and
exceeding the execution rates of the remaining methods. The combination of
stronger geometric overlap, higher rendered-view similarity, and complete
execution success indicates that the model transfers effectively from
synthetic training renderings to real photographs, despite variations in
background, illumination, reflections, occlusions, and textual-description
detail.

Qualitative examples from the real-object photograph benchmark are shown in
rows (m)--(n) of Fig.~\ref{fig:qualitative_comparison}. In row (m), the object
occupies only a small region of the photograph, which particularly affects the
image-only methods. Text-to-CadQuery and Qwen-only recover the overall shape
more successfully, while \methodname{} produces the closest reconstruction to
the ground truth. In row (n), none of the methods correctly reconstructs both
the cap and the main body, although \methodname{} provides the closest overall
approximation.

\begin{table}[t]
\centering
\caption{
Comparison on the real-object photograph benchmark containing 45 physical
objects. Execution is reported as the percentage of attempted samples that
execute successfully. PCA-Chamfer, F-score@0.05, and DINO similarity are
medians over successfully evaluated geometries. Best values are shown in bold.
}
\label{tab:real_object_results}
\scriptsize
\setlength{\tabcolsep}{4.0pt}
\renewcommand{\arraystretch}{1.12}
\resizebox{0.80\linewidth}{!}{%
\begin{tabular}{@{}l l r r r r@{}}
\toprule
Method
& Input
& Exec. $\uparrow$
& PCA-Chamfer $\downarrow$
& F@0.05 $\uparrow$
& DINO $\uparrow$ \\
\midrule

Text-to-CadQuery
& Text
& 37.8
& 0.0668
& 0.1662
& 0.6527 \\

CADFusion
& Text
& 48.9
& 0.0438
& 0.2170
& 0.6529 \\

CAD-Coder
& Image
& \textbf{100.0}
& 0.0782
& 0.1787
& 0.6044 \\

cadrille-text
& Text
& 95.6
& 0.2905
& 0.0280
& 0.3478 \\

cadrille-image
& Image
& 68.9
& 0.1854
& 0.1100
& 0.4334 \\

Qwen-only
& Text
& 86.7
& 0.0681
& 0.1438
& 0.5875 \\

\textbf{Ours}
& Text + 2 photographs
& \textbf{100.0}
& \textbf{0.0400}
& \textbf{0.2938}
& \textbf{0.6964} \\

\bottomrule
\end{tabular}%
}
\end{table}

\noindent\textbf{Efficiency and validity.}
Our model is not the fastest method overall, because the text-only Text-to-CadQuery baseline is faster at $0.50$ seconds per sample. However, our model remains practical at $2.76$ seconds per sample and is substantially faster than image-conditioned CAD-Coder and CADFusion, which require $30.95$ and $8.57$ seconds per sample, respectively. The slight reduction in execution rate compared with some baselines is offset by a much larger gain in geometric fidelity, suggesting that the main bottleneck for current CAD generation is not only syntactic validity but faithful reconstruction of the intended shape.

\noindent\textbf{Additional analyses.}
The Appendix provides a broader set of evaluations and controlled ablations that support the same conclusions as the main results. On the realistic-rendering benchmark, \methodname{} remains strongest not only in raw median Chamfer distance, but also under PCA-rotation and PCA-reflection alignment, surface-overlap metrics, multiview DINO similarity variants, and global shape-property errors, confirming that the improvement is not specific to a single geometric metric (Appendix~\ref{app:realistic_extended_results}). The same pattern holds on the CAD-style screenshot benchmark, where the single-view variant obtains the best Chamfer, F-score, DINO similarity, and dimensional-error metrics despite this benchmark being closer to the intended visual domain of image-conditioned baselines (Appendix~\ref{app:cadstyle_extended_results}).

The optimization curves for the main architecture ablation further show that the full multimodal model achieves stronger training and validation behavior than the simpler variants, consistent with the quantitative ablation results (Appendix~\ref{app:ablation_training_curves}). The auxiliary-depth ablations show that depth supervision is most effective when moderately weighted: $\lambda_{\mathrm{depth}}=0.03$ gives the best overall results among the tested weights, and the $16\times16$ depth head provides the strongest geometric and perceptual performance among the tested depth resolutions (Appendix~\ref{app:ablation_depth_loss_weight} and Appendix~\ref{app:ablation_depth_resolution}). Comparing depth-branch designs shows that the default pooled MLP16 pre-fusion depth head gives the best raw median Chamfer distance while keeping the auxiliary branch simple, whereas the Transformer-CNN16 post-fusion variant slightly improves PCA-Chamfer, F-score@0.05, DINO-CLS similarity, and inference time but uses a heavier decoder and does not improve raw Chamfer (Appendix~\ref{app:ablation_depth_branch}).

The text-drop and visual-encoder ablations provide additional diagnostics. Text dropping improves geometry metrics in the simpler visual-concatenation setting, suggesting that reducing reliance on the textual prompt can encourage stronger use of visual evidence, although these runs are not used as the final model-selection criterion (Appendix~\ref{app:ablation_text_drop}). The visual-encoder comparison shows that DINOv2-reg performs best under simple visual concatenation, while CLIP becomes the strongest encoder once combined with the full text-conditioned fusion and depth-supervised architecture, motivating its use in the final model (Appendix~\ref{app:ablation_vision_encoder}).

Finally, the robustness and uncertainty analyses show that the multimodal models remain strong across alternative prompt granularities. In the random-text setting, the two-view model gives the best PCA-aligned Chamfer, F-score@0.05, and DINO similarity among the multimodal variants, and the multimodal approach remains stronger than the external baselines across abstract, beginner, intermediate, and expert descriptions for the main geometric metrics (Appendix~\ref{app:random_text_robustness}). Bootstrap confidence intervals further indicate that the gains in surface overlap and rendered-view similarity are stable, while the wider intervals for mean Chamfer reflect sensitivity to occasional extreme failures and motivate the use of median Chamfer as the primary geometric summary (Appendix~\ref{app:bootstrap_confidence_intervals}).

\section{Limitations}

Although \methodname{} improves geometric fidelity across the evaluated benchmarks, several limitations remain. First, the execution rate is high but not yet perfect. For editable CAD generation, even a small fraction of non-executable programs can be problematic in practical engineering workflows, where users expect generated models to run reliably before they can be inspected, modified, or exported. Improving syntactic and procedural validity is therefore an important direction for future work. One promising approach is reinforcement learning with programmatic feedback, as explored in recent CAD-code generation systems \cite{doris2025cadcoderopensourcevisionlanguagemodel}. In this setting, generated CadQuery programs could be executed during training or fine-tuning, and successful execution, STEP/STL export, or valid object recovery could be rewarded directly. However, execution success alone is insufficient because a program can run while producing an incorrect shape. Future reward functions should therefore combine execution validity with geometric and perceptual agreement, for example using Chamfer distance, surface-overlap metrics, rendered-view similarity, and dimensional-error terms.

Second, the current model is built on the Text2CAD and Text-to-CadQuery datasets and achieves the strongest results among the evaluated methods on the present benchmarks. However, these datasets are largely composed of relatively simple, isolated CAD parts and therefore do not fully represent the complexity of real mechanical design. More challenging objects may contain interacting features, intricate internal geometry, multiple functional subcomponents, and construction histories that are substantially more complex than those represented in the current data. Future work should therefore develop larger datasets of more complex mechanical components and extend the task beyond standalone parts toward editable assemblies, mating constraints, tolerance specifications, manufacturing constraints, simulation requirements, and iterative modification of existing designs.

\section{Discussion and future work}

The results show that combining language, rendered visual observations, and geometry-aware auxiliary supervision substantially improves executable CAD-code generation. Text provides semantic and dimensional cues, while images constrain proportions, silhouettes, and local geometric structure. The ablation results indicate that these sources of information are complementary: adding visual tokens improves over the text-only model, text-conditioned fusion improves how visual evidence is incorporated, and auxiliary depth supervision further encourages the CLIP representation to encode geometry-relevant structure.

These findings support a broader view of CAD generation as a multimodal reasoning problem rather than a purely text-to-code or image-to-shape task. In practical design scenarios, users may communicate intent through several complementary channels, including textual descriptions, reference images, existing parts, sketches, or screenshots from CAD environments. A model that combines these signals while producing executable and editable code can integrate more naturally into engineering workflows because its output remains inspectable, modifiable, and compatible with standard CAD tools.

The complementary real-object photograph experiment further suggests that training on appearance-diverse realistic renderings can support transfer beyond the synthetic training domain. Although this experiment contains only 45 physical objects and is not intended as a comprehensive real-world benchmark, the results indicate that synthetic rendering with varied materials, lighting, backgrounds, and viewpoints can help bridge the gap between clean CAD observations and photographs of existing components.

The human evaluation also supports the conclusions obtained from the automatic benchmarks. Across six compared methods, \methodname{} was selected as the best reconstruction substantially more often than the competing systems. Moreover, the human--metric alignment analysis shows that multiview DINO-based similarities correspond more closely to visual human judgments than the evaluated geometric metrics alone. This suggests that future CAD-generation benchmarks should report perceptual rendered-view measures alongside Chamfer distance, F-score, and dimensional errors, since these metrics capture complementary aspects of reconstruction quality.

Future work should first address execution reliability. Reinforcement learning or preference optimization could reward programs that execute successfully, export valid CAD geometry, and reproduce the intended shape. Such training could use programmatic feedback in which generated scripts are executed and evaluated geometrically rather than compared only at the token level. Reward functions should combine execution validity with geometric, dimensional, and rendered-view agreement so that improvements in syntactic correctness do not come at the expense of shape fidelity.

A second direction is richer geometric supervision. In this work, low-resolution depth prediction is used as an auxiliary training signal but is not required at inference time. Future models could incorporate additional supervision from surface normals, silhouettes, segmentation masks, multiview consistency, or differentiable rendering. These signals may help recover thin structures, holes, repeated features, and ambiguous internal geometry that remain difficult to infer from RGB observations.

A third direction is the development of more challenging CAD datasets. The present model is built on the Text2CAD and Text-to-CadQuery resources, which primarily contain relatively simple, isolated parts. Future datasets should include more complex mechanical components with interacting features, intricate internal geometry, multiple functional subcomponents, and richer construction histories. Extending the output domain toward assemblies, mating constraints, tolerance specifications, parametric dimensions, and manufacturing-aware design would further improve the relevance of generated CAD programs to professional engineering practice.

Finally, future work could broaden the supported input domain by incorporating larger collections of real photographs, technical drawings, sketches, partial views, and interactive user edits. Combining these sources with more complex output representations would move multimodal CAD generation from isolated part reconstruction toward practical systems for creating, modifying, and reusing engineering designs.

\section*{Use of generative artificial intelligence tools}

Generative artificial intelligence tools were used to assist with language editing, organization of the manuscript structure and clarity checks. The authors reviewed and edited all generated text and take full responsibility for the content of the manuscript. No artificial intelligence tool is listed as an author.

\section*{Code availability}

The code used to train the models, generate CAD outputs,
render evaluation views, compute metrics, and reproduce
the main experiments will be made publicly available on
GitHub upon publication of the peer-reviewed article.
The repository will include environment files,
configuration files, evaluation scripts, and instructions
for reproducing the reported experiments.

\section*{Data availability}

The dataset generated in this study, including rendered
views, depth maps and metadata, will be released publicly
on Hugging Face Datasets upon publication of the
peer-reviewed article. Existing datasets used in this
study are cited in the reference list where applicable.

\section*{Acknowledgements}

The authors thank members of the Laboratory for Applied Mechanical Design at EPFL for helpful discussions and feedback. The calculations were performed using the facilities of the Scientific IT and Application Support Center of EPFL. The authors also acknowledge computational resources provided by the Swiss National Supercomputing Centre (CSCS) through the Swiss AI Initiative.

\section*{Funding}

This project was co-funded by a Swiss AI Small Grant. Computational resources were provided by the Swiss National Supercomputing Centre (CSCS) through the Swiss AI Initiative. No grant number was available at the time of writing.

\section*{Author contributions}

H.J.: Conceptualization, Methodology, Software, Validation, Formal analysis, Investigation, Data curation, Visualization, Writing -- original draft, Writing -- review and editing. J.S.: Conceptualization, Methodology, Supervision, Project administration, Funding acquisition, Writing -- review and editing. All authors discussed the results and approved the final manuscript.

\section*{Competing interests}

The authors declare no competing interests.

\section*{Additional information}

Additional methodological details, experimental results,
and analyses are provided in the appendices.
Correspondence and requests for materials should be
addressed to H.J.

\FloatBarrier
\clearpage

\bibliography{references}

\begin{thebibliography}{39}
\providecommand{\natexlab}[1]{#1}
\providecommand{\url}[1]{\texttt{#1}}
\expandafter\ifx\csname urlstyle\endcsname\relax
  \providecommand{\doi}[1]{doi: #1}\else
  \providecommand{\doi}{doi: \begingroup \urlstyle{rm}\Url}\fi

\bibitem[McKinney and Fischer(1998)]{MCKINNEY1998433}
Kathleen McKinney and Martin Fischer.
\newblock Generating, evaluating and visualizing construction schedules with cad tools.
\newblock \emph{Automation in Construction}, 7\penalty0 (6):\penalty0 433--447, 1998.
\newblock ISSN 0926-5805.
\newblock \doi{https://doi.org/10.1016/S0926-5805(98)00053-3}.
\newblock URL \url{https://www.sciencedirect.com/science/article/pii/S0926580598000533}.

\bibitem[Regenwetter et~al.(2022)Regenwetter, Nobari, and Ahmed]{gen_review}
Lyle Regenwetter, Amin~Heyrani Nobari, and Faez Ahmed.
\newblock Deep generative models in engineering design: A review.
\newblock \emph{Journal of Mechanical Design}, 144\penalty0 (7):\penalty0 071704, 03 2022.
\newblock ISSN 1050-0472.
\newblock \doi{10.1115/1.4053859}.
\newblock URL \url{https://doi.org/10.1115/1.4053859}.

\bibitem[Li et~al.(2019)Li, Qi, Lukasiewicz, and Torr]{NEURIPS2019_1d72310e}
Bowen Li, Xiaojuan Qi, Thomas Lukasiewicz, and Philip Torr.
\newblock Controllable text-to-image generation.
\newblock In H.~Wallach, H.~Larochelle, A.~Beygelzimer, F.~d\textquotesingle Alch\'{e}-Buc, E.~Fox, and R.~Garnett, editors, \emph{Advances in Neural Information Processing Systems}, volume~32. Curran Associates, Inc., 2019.
\newblock URL \url{https://proceedings.neurips.cc/paper_files/paper/2019/file/1d72310edc006dadf2190caad5802983-Paper.pdf}.

\bibitem[Wang et~al.(2024{\natexlab{a}})Wang, Lorraine, Wang, Su, Zhu, Fidler, and Zeng]{wang2024llamameshunifying3dmesh}
Zhengyi Wang, Jonathan Lorraine, Yikai Wang, Hang Su, Jun Zhu, Sanja Fidler, and Xiaohui Zeng.
\newblock Llama-mesh: Unifying 3d mesh generation with language models, 2024{\natexlab{a}}.
\newblock URL \url{https://arxiv.org/abs/2411.09595}.

\bibitem[Wu et~al.(2023)Wu, Wang, Feng, Xie, and Mian]{Wu_2023_ICCV}
Zijie Wu, Yaonan Wang, Mingtao Feng, He~Xie, and Ajmal Mian.
\newblock Sketch and text guided diffusion model for colored point cloud generation.
\newblock In \emph{Proceedings of the IEEE/CVF International Conference on Computer Vision (ICCV)}, pages 8929--8939, October 2023.

\bibitem[Wu et~al.(2026)Wu, Wu, Xing, Li, Fu, Chen, and Liu]{CAD_review}
Wenzheng Wu, Kang Wu, Siyuan Xing, Yifei Li, Xiao-Ming Fu, Falai Chen, and Ligang Liu.
\newblock Ai-driven generation of 3d cad models: A survey.
\newblock \emph{Computational Visual Media}, 12\penalty0 (3):\penalty0 575--614, 2026.
\newblock \doi{10.26599/CVM.2025.9450521}.

\bibitem[contributors(2026)]{cadquery}
CadQuery contributors.
\newblock Cadquery, June 2026.
\newblock URL \url{https://doi.org/10.5281/zenodo.20777093}.

\bibitem[Khan et~al.(2024)Khan, Sinha, Sheikh, Stricker, Ali, and Afzal]{khan2024text2cadgeneratingsequentialcad}
Mohammad~Sadil Khan, Sankalp Sinha, Talha~Uddin Sheikh, Didier Stricker, Sk~Aziz Ali, and Muhammad~Zeshan Afzal.
\newblock Text2cad: Generating sequential cad models from beginner-to-expert level text prompts, 2024.
\newblock URL \url{https://arxiv.org/abs/2409.17106}.

\bibitem[Badagabettu et~al.(2024)Badagabettu, Yarlagadda, and Farimani]{badagabettu2024query2cadgeneratingcadmodels}
Akshay Badagabettu, Sai~Sravan Yarlagadda, and Amir~Barati Farimani.
\newblock Query2cad: Generating cad models using natural language queries, 2024.
\newblock URL \url{https://arxiv.org/abs/2406.00144}.

\bibitem[Wang et~al.(2025)Wang, Yuan, Sun, and Bian]{wang2025texttocadgenerationinfusingvisual}
Ruiyu Wang, Yu~Yuan, Shizhao Sun, and Jiang Bian.
\newblock Text-to-cad generation through infusing visual feedback in large language models, 2025.
\newblock URL \url{https://arxiv.org/abs/2501.19054}.

\bibitem[Doris et~al.(2025)Doris, Alam, Nobari, and Ahmed]{doris2025cadcoderopensourcevisionlanguagemodel}
Anna~C. Doris, Md~Ferdous Alam, Amin~Heyrani Nobari, and Faez Ahmed.
\newblock Cad-coder: An open-source vision-language model for computer-aided design code generation, 2025.
\newblock URL \url{https://arxiv.org/abs/2505.14646}.

\bibitem[Xie and Ju(2025)]{xie2025texttocadquerynewparadigmcad}
Haoyang Xie and Feng Ju.
\newblock Text-to-cadquery: A new paradigm for cad generation with scalable large model capabilities, 2025.
\newblock URL \url{https://arxiv.org/abs/2505.06507}.

\bibitem[Yang(2025)]{yang2025sketch2cad3dcadmodel}
Hong-Bin Yang.
\newblock Sketch2cad: 3d cad model reconstruction from 2d sketch using visual transformer, 2025.
\newblock URL \url{https://arxiv.org/abs/2309.16850}.

\bibitem[Alam and Ahmed(2025)]{gencad}
Md~Ferdous Alam and Faez Ahmed.
\newblock Gencad: Image-conditioned computer-aided design generation with transformer-based contrastive representation and diffusion priors, 2025.
\newblock URL \url{https://arxiv.org/abs/2409.16294}.

\bibitem[Wang et~al.(2024{\natexlab{b}})Wang, Zheng, Hu, Zhu, Yu, and Zhou]{wang20242dcaddrawings3d}
Xilin Wang, Jia Zheng, Yuanchao Hu, Hao Zhu, Qian Yu, and Zihan Zhou.
\newblock From 2d cad drawings to 3d parametric models: A vision-language approach, 2024{\natexlab{b}}.
\newblock URL \url{https://arxiv.org/abs/2412.11892}.

\bibitem[Chen et~al.(2025)Chen, Wei, Chen, Zhang, Yang, Zhang, Yang, Foo, Lin, Huang, and Liu]{chen2025cadcraftergeneratingcomputeraideddesign}
Cheng Chen, Jiacheng Wei, Tianrun Chen, Chi Zhang, Xiaofeng Yang, Shangzhan Zhang, Bingchen Yang, Chuan-Sheng Foo, Guosheng Lin, Qixing Huang, and Fayao Liu.
\newblock Cadcrafter: Generating computer-aided design models from unconstrained images, 2025.
\newblock URL \url{https://arxiv.org/abs/2504.04753}.

\bibitem[Xu et~al.(2025)Xu, Wang, Zhao, Liu, Ma, and Gao]{xu2025cadmllmunifyingmultimodalityconditionedcad}
Jingwei Xu, Chenyu Wang, Zibo Zhao, Wen Liu, Yi~Ma, and Shenghua Gao.
\newblock Cad-mllm: Unifying multimodality-conditioned cad generation with mllm, 2025.
\newblock URL \url{https://arxiv.org/abs/2411.04954}.

\bibitem[Kolodiazhnyi et~al.(2026)Kolodiazhnyi, Tarasov, Zhemchuzhnikov, Nikulin, Zisman, Vorontsova, Konushin, Kurenkov, and Rukhovich]{kolodiazhnyi2026cadrillemultimodalcadreconstruction}
Maksim Kolodiazhnyi, Denis Tarasov, Dmitrii Zhemchuzhnikov, Alexander Nikulin, Ilya Zisman, Anna Vorontsova, Anton Konushin, Vladislav Kurenkov, and Danila Rukhovich.
\newblock cadrille: Multi-modal cad reconstruction with reinforcement learning, 2026.
\newblock URL \url{https://arxiv.org/abs/2505.22914}.

\bibitem[Anzai and DeAngelis(2010)]{neural}
Akiyuki Anzai and Gregory~C DeAngelis.
\newblock Neural computations underlying depth perception.
\newblock \emph{Current Opinion in Neurobiology}, 20\penalty0 (3):\penalty0 367--375, 2010.
\newblock ISSN 0959-4388.
\newblock \doi{https://doi.org/10.1016/j.conb.2010.04.006}.
\newblock URL \url{https://www.sciencedirect.com/science/article/pii/S0959438810000577}.
\newblock Sensory systems.

\bibitem[Radford et~al.(2021)Radford, Kim, Hallacy, Ramesh, Goh, Agarwal, Sastry, Askell, Mishkin, Clark, Krueger, and Sutskever]{clip}
Alec Radford, Jong~Wook Kim, Chris Hallacy, Aditya Ramesh, Gabriel Goh, Sandhini Agarwal, Girish Sastry, Amanda Askell, Pamela Mishkin, Jack Clark, Gretchen Krueger, and Ilya Sutskever.
\newblock Learning transferable visual models from natural language supervision.
\newblock \emph{CoRR}, abs/2103.00020, 2021.
\newblock URL \url{https://arxiv.org/abs/2103.00020}.

\bibitem[Wang et~al.(2022)Wang, Yang, Men, Lin, Bai, Li, Ma, Zhou, Zhou, and Yang]{ofa}
Peng Wang, An~Yang, Rui Men, Junyang Lin, Shuai Bai, Zhikang Li, Jianxin Ma, Chang Zhou, Jingren Zhou, and Hongxia Yang.
\newblock Ofa: Unifying architectures, tasks, and modalities through a simple sequence-to-sequence learning framework, 2022.
\newblock URL \url{https://arxiv.org/abs/2202.03052}.

\bibitem[Liu et~al.(2023)Liu, Li, Wu, and Lee]{llava}
Haotian Liu, Chunyuan Li, Qingyang Wu, and Yong~Jae Lee.
\newblock Visual instruction tuning, 2023.
\newblock URL \url{https://arxiv.org/abs/2304.08485}.

\bibitem[Li et~al.(2023)Li, Li, Savarese, and Hoi]{blip-2}
Junnan Li, Dongxu Li, Silvio Savarese, and Steven Hoi.
\newblock Blip-2: Bootstrapping language-image pre-training with frozen image encoders and large language models, 2023.
\newblock URL \url{https://arxiv.org/abs/2301.12597}.

\bibitem[Dai et~al.(2023)Dai, Li, Li, Tiong, Zhao, Wang, Li, Fung, and Hoi]{instructblip}
Wenliang Dai, Junnan Li, Dongxu Li, Anthony Meng~Huat Tiong, Junqi Zhao, Weisheng Wang, Boyang Li, Pascale Fung, and Steven Hoi.
\newblock Instructblip: Towards general-purpose vision-language models with instruction tuning, 2023.
\newblock URL \url{https://arxiv.org/abs/2305.06500}.

\bibitem[Alayrac et~al.(2022)Alayrac, Donahue, Luc, Miech, Barr, Hasson, Lenc, Mensch, Millican, Reynolds, Ring, Rutherford, Cabi, Han, Gong, Samangooei, Monteiro, Menick, Borgeaud, Brock, Nematzadeh, Sharifzadeh, Binkowski, Barreira, Vinyals, Zisserman, and Simonyan]{flamingo}
Jean-Baptiste Alayrac, Jeff Donahue, Pauline Luc, Antoine Miech, Iain Barr, Yana Hasson, Karel Lenc, Arthur Mensch, Katie Millican, Malcolm Reynolds, Roman Ring, Eliza Rutherford, Serkan Cabi, Tengda Han, Zhitao Gong, Sina Samangooei, Marianne Monteiro, Jacob Menick, Sebastian Borgeaud, Andrew Brock, Aida Nematzadeh, Sahand Sharifzadeh, Mikolaj Binkowski, Ricardo Barreira, Oriol Vinyals, Andrew Zisserman, and Karen Simonyan.
\newblock Flamingo: a visual language model for few-shot learning, 2022.
\newblock URL \url{https://arxiv.org/abs/2204.14198}.

\bibitem[Wang et~al.(2024{\natexlab{c}})Wang, Lv, Yu, Hong, Qi, Wang, Ji, Yang, Zhao, Song, Xu, Xu, Li, Dong, Ding, and Tang]{cogvlm}
Weihan Wang, Qingsong Lv, Wenmeng Yu, Wenyi Hong, Ji~Qi, Yan Wang, Junhui Ji, Zhuoyi Yang, Lei Zhao, Xixuan Song, Jiazheng Xu, Bin Xu, Juanzi Li, Yuxiao Dong, Ming Ding, and Jie Tang.
\newblock Cogvlm: Visual expert for pretrained language models, 2024{\natexlab{c}}.
\newblock URL \url{https://arxiv.org/abs/2311.03079}.

\bibitem[McKinzie et~al.(2024)McKinzie, Gan, Fauconnier, Dodge, Zhang, Dufter, Shah, Du, Peng, Weers, Belyi, Zhang, Singh, Kang, Jain, Hè, Schwarzer, Gunter, Kong, Zhang, Wang, Wang, Du, Lei, Wiseman, Yin, Lee, Wang, Pang, Grasch, Toshev, and Yang]{mm1}
Brandon McKinzie, Zhe Gan, Jean-Philippe Fauconnier, Sam Dodge, Bowen Zhang, Philipp Dufter, Dhruti Shah, Xianzhi Du, Futang Peng, Floris Weers, Anton Belyi, Haotian Zhang, Karanjeet Singh, Doug Kang, Ankur Jain, Hongyu Hè, Max Schwarzer, Tom Gunter, Xiang Kong, Aonan Zhang, Jianyu Wang, Chong Wang, Nan Du, Tao Lei, Sam Wiseman, Guoli Yin, Mark Lee, Zirui Wang, Ruoming Pang, Peter Grasch, Alexander Toshev, and Yinfei Yang.
\newblock Mm1: Methods, analysis \& insights from multimodal llm pre-training, 2024.
\newblock URL \url{https://arxiv.org/abs/2403.09611}.

\bibitem[Bai et~al.(2023)Bai, Bai, Yang, Wang, Tan, Wang, Lin, Zhou, and Zhou]{qwen-vl}
Jinze Bai, Shuai Bai, Shusheng Yang, Shijie Wang, Sinan Tan, Peng Wang, Junyang Lin, Chang Zhou, and Jingren Zhou.
\newblock Qwen-vl: A versatile vision-language model for understanding, localization, text reading, and beyond, 2023.
\newblock URL \url{https://arxiv.org/abs/2308.12966}.

\bibitem[Bai et~al.(2025)Bai, Chen, Liu, Wang, Ge, Song, Dang, Wang, Wang, Tang, Zhong, Zhu, Yang, Li, Wan, Wang, Ding, Fu, Xu, Ye, Zhang, Xie, Cheng, Zhang, Yang, Xu, and Lin]{qwen2.5-vl}
Shuai Bai, Keqin Chen, Xuejing Liu, Jialin Wang, Wenbin Ge, Sibo Song, Kai Dang, Peng Wang, Shijie Wang, Jun Tang, Humen Zhong, Yuanzhi Zhu, Mingkun Yang, Zhaohai Li, Jianqiang Wan, Pengfei Wang, Wei Ding, Zheren Fu, Yiheng Xu, Jiabo Ye, Xi~Zhang, Tianbao Xie, Zesen Cheng, Hang Zhang, Zhibo Yang, Haiyang Xu, and Junyang Lin.
\newblock Qwen2.5-vl technical report, 2025.
\newblock URL \url{https://arxiv.org/abs/2502.13923}.

\bibitem[Li et~al.(2024)Li, Zhang, Guo, Zhang, Li, Zhang, Zhang, Zhang, Li, Liu, and Li]{llava-onevision}
Bo~Li, Yuanhan Zhang, Dong Guo, Renrui Zhang, Feng Li, Hao Zhang, Kaichen Zhang, Peiyuan Zhang, Yanwei Li, Ziwei Liu, and Chunyuan Li.
\newblock Llava-onevision: Easy visual task transfer, 2024.
\newblock URL \url{https://arxiv.org/abs/2408.03326}.

\bibitem[Wu et~al.(2021)Wu, Xiao, and Zheng]{deepcad}
Rundi Wu, Chang Xiao, and Changxi Zheng.
\newblock Deepcad: A deep generative network for computer-aided design models, 2021.
\newblock URL \url{https://arxiv.org/abs/2105.09492}.

\bibitem[Qwen et~al.(2025)Qwen, :, Yang, Yang, Zhang, Hui, Zheng, Yu, Li, Liu, Huang, Wei, Lin, Yang, Tu, Zhang, Yang, Yang, Zhou, Lin, Dang, Lu, Bao, Yang, Yu, Li, Xue, Zhang, Zhu, Men, Lin, Li, Tang, Xia, Ren, Ren, Fan, Su, Zhang, Wan, Liu, Cui, Zhang, and Qiu]{qwen2.5_instruct}
Qwen, :, An~Yang, Baosong Yang, Beichen Zhang, Binyuan Hui, Bo~Zheng, Bowen Yu, Chengyuan Li, Dayiheng Liu, Fei Huang, Haoran Wei, Huan Lin, Jian Yang, Jianhong Tu, Jianwei Zhang, Jianxin Yang, Jiaxi Yang, Jingren Zhou, Junyang Lin, Kai Dang, Keming Lu, Keqin Bao, Kexin Yang, Le~Yu, Mei Li, Mingfeng Xue, Pei Zhang, Qin Zhu, Rui Men, Runji Lin, Tianhao Li, Tianyi Tang, Tingyu Xia, Xingzhang Ren, Xuancheng Ren, Yang Fan, Yang Su, Yichang Zhang, Yu~Wan, Yuqiong Liu, Zeyu Cui, Zhenru Zhang, and Zihan Qiu.
\newblock Qwen2.5 technical report, 2025.
\newblock URL \url{https://arxiv.org/abs/2412.15115}.

\bibitem[Xu et~al.(2024)Xu, Cheng, Gao, Wang, Gao, and Shan]{instantmesh}
Jiale Xu, Weihao Cheng, Yiming Gao, Xintao Wang, Shenghua Gao, and Ying Shan.
\newblock Instantmesh: Efficient 3d mesh generation from a single image with sparse-view large reconstruction models, 2024.
\newblock URL \url{https://arxiv.org/abs/2404.07191}.

\bibitem[Fan et~al.(2016)Fan, Su, and Guibas]{fan2016pointsetgenerationnetwork}
Haoqiang Fan, Hao Su, and Leonidas Guibas.
\newblock A point set generation network for 3d object reconstruction from a single image, 2016.
\newblock URL \url{https://arxiv.org/abs/1612.00603}.

\bibitem[Tatarchenko et~al.(2019)Tatarchenko, Richter, Ranftl, Li, Koltun, and Brox]{tatarchenko2019singleview3dreconstructionnetworks}
Maxim Tatarchenko, Stephan~R. Richter, René Ranftl, Zhuwen Li, Vladlen Koltun, and Thomas Brox.
\newblock What do single-view 3d reconstruction networks learn?, 2019.
\newblock URL \url{https://arxiv.org/abs/1905.03678}.

\bibitem[Oquab et~al.(2024)Oquab, Darcet, Moutakanni, Vo, Szafraniec, Khalidov, Fernandez, Haziza, Massa, El-Nouby, Assran, Ballas, Galuba, Howes, Huang, Li, Misra, Rabbat, Sharma, Synnaeve, Xu, Jegou, Mairal, Labatut, Joulin, and Bojanowski]{oquab2024dinov2learningrobustvisual}
Maxime Oquab, Timothée Darcet, Théo Moutakanni, Huy Vo, Marc Szafraniec, Vasil Khalidov, Pierre Fernandez, Daniel Haziza, Francisco Massa, Alaaeldin El-Nouby, Mahmoud Assran, Nicolas Ballas, Wojciech Galuba, Russell Howes, Po-Yao Huang, Shang-Wen Li, Ishan Misra, Michael Rabbat, Vasu Sharma, Gabriel Synnaeve, Hu~Xu, Hervé Jegou, Julien Mairal, Patrick Labatut, Armand Joulin, and Piotr Bojanowski.
\newblock Dinov2: Learning robust visual features without supervision, 2024.
\newblock URL \url{https://arxiv.org/abs/2304.07193}.

\bibitem[{ambientCG}()]{ambientcg}
{ambientCG}.
\newblock ambientcg.
\newblock \url{https://ambientcg.com/}.
\newblock PBR materials and 3D assets. Accessed: 2026-06-15.

\bibitem[{Poly Haven}()]{polyhaven}
{Poly Haven}.
\newblock Poly haven.
\newblock \url{https://polyhaven.com/}.
\newblock HDRI environments and 3D assets. Accessed: 2026-06-15.

\bibitem[Choy et~al.(2016)Choy, Xu, Gwak, Chen, and Savarese]{choy20163dr2n2unifiedapproachsingle}
Christopher~B. Choy, Danfei Xu, JunYoung Gwak, Kevin Chen, and Silvio Savarese.
\newblock 3d-r2n2: A unified approach for single and multi-view 3d object reconstruction, 2016.
\newblock URL \url{https://arxiv.org/abs/1604.00449}.

\end{thebibliography}

\clearpage

\appendix

\section{Additional implementation details}
\label{app:implementation_details}

\noindent\textbf{Prompt formatting.}
Each textual object description is inserted into a fixed instruction--response template. The prompt used by the model has the following form:
\begin{verbatim}
### Instruction:

{description}

### Response:
\end{verbatim}
The target sequence is the full CadQuery script. The model is therefore trained to continue the response field with executable CadQuery code.

\noindent\textbf{Tokenizer configuration.}
We use the Qwen2.5-3B-Instruct tokenizer with maximum sequence length 1024. Tokenization is performed without the Qwen chat template, because the prompt is already formatted using the instruction--response template above. Left padding is used. If the tokenizer does not define a padding token, the end-of-sequence token is used as the padding token.

\noindent\textbf{Filtering long samples.}
Some CadQuery scripts exceed the maximum token length when concatenated with the prompt. For these cases, we use a filtering strategy during collation: if the prompt-plus-target sequence is longer than the maximum length, the sample is skipped. This keeps the prompt, target, image, depth, and metadata fields aligned within the batch.

\noindent\textbf{Loss masking.}
The input language sequence contains both prompt tokens and target CadQuery tokens:
\begin{equation}
s=(x_1,\ldots,x_P,y_1,\ldots,y_T,y_{\mathrm{eos}}).
\end{equation}
However, the language loss is applied only to the target region. In implementation, prompt-token labels are set to $-100$, which is ignored by the cross-entropy loss. Target-token labels are kept unchanged. After prepending the visual prefix, an additional $N_v$ ignored labels are added so that visual-prefix tokens do not contribute directly to the loss.

\noindent\textbf{Prompt-only fusion during training.}
During training, the full token sequence contains the ground-truth CadQuery program. The text-conditioned vision-fusion module must not see these target tokens. Therefore, the implementation identifies the first target-token position from the first non-ignored label and constructs a prompt-only sequence for fusion. This prompt-only sequence is used to produce the text embeddings $T$ used as keys and values in the fusion blocks.

\noindent\textbf{Multi-view image tensors.}
For a sample with $V$ views, the dataset returns an image tensor of shape $(V,3,H,W)$. After collation, the batch shape is $(B,V,3,H,W)$. The visual encoder processes each view independently by reshaping the batch to $(BV,3,H,W)$. The resulting token sequence is reshaped back to the batch and view dimensions before the view tokens are concatenated.

\noindent\textbf{Visual-token counts.}
The main CLIP ViT-B/32 encoder retains the class token. For a $224\times224$ image, the patch grid is $7\times7$, giving 49 patch tokens and one class token. Each view therefore produces 50 visual tokens. With $V$ views, the number of visual prefix tokens before projection is
\begin{equation}
N_v = 50V.
\end{equation}

\noindent\textbf{Auxiliary depth head.}
The depth-prediction head receives projected visual tokens of shape $(B,N_v,D_h)$. For multi-view samples, these tokens are reshaped into $(B,V,M,D_h)$, where $M$ is the number of tokens per view. The same depth decoder is then applied independently to each view. In the main model, the depth head is attached before text-conditioned fusion.

\noindent\textbf{Depth decoder.}
The main depth decoder is a pooled MLP. For each view, it first computes the mean visual token:
\begin{equation}
g_v
=
\frac{1}{M}
\sum_{m=1}^{M}
H^{(0)}_{v,m},
\qquad
g_v \in \mathbb{R}^{D_h}.
\end{equation}
It then maps $g_v$ to a vector of length $S^2$, reshapes the vector to $S\times S$, and applies a sigmoid to obtain the predicted depth map:
\begin{equation}
\widehat{D}_v
=
\sigma
\left(
D_{\mathrm{aux}}(g_v)
\right),
\qquad
\widehat{D}_v \in [0,1]^{S\times S}.
\end{equation}
We use $S=16$ in the main experiments.

\noindent\textbf{Alternative depth decoders.}
The implementation also supports token-CNN and transformer-CNN depth decoders. These variants first remove the class token when necessary, infer a square patch grid from the remaining patch tokens, and decode a spatial depth map using convolutional layers. The main model uses the pooled MLP depth decoder because it is lightweight and adds only a small auxiliary branch.

\noindent\textbf{Experiment naming.}
Experiment names summarize the active components. The token \texttt{qwen\_only} indicates a text-only model. The tokens \texttt{clip}, \texttt{dinov2}, and \texttt{siglip} indicate the visual encoder. The tokens \texttt{1views}, \texttt{2views}, and \texttt{3views} indicate the number of rendered views. The token \texttt{concat} indicates multi-view token concatenation. The token \texttt{tcv} indicates text-conditioned vision fusion. The token \texttt{xattn} indicates cross-attention-based fusion. The token \texttt{depthaux} indicates auxiliary depth prediction. The suffix \texttt{prefusion} indicates that the depth head is attached before text-conditioned fusion.

\section{Additional dataset construction details}
\label{app:dataset_details}

\noindent\textbf{Rendering pipeline.}
For each CadQuery file, the script is executed in an isolated Python process to prevent failures from propagating across the dataset generation procedure. The resulting CadQuery object is exported as an STL mesh, which is then imported into Blender for rendering. This intermediate representation allows us to use Blender's rendering engine while preserving the geometry generated by the original procedural CAD program.

\noindent\textbf{Camera and scene setup.}
For each CAD model, we render three views by orbiting the camera around the object. The object is centered in the scene, placed on a support surface, and framed automatically according to its bounding box. We use a perspective camera with a focal length of $50\,\mathrm{mm}$ and render images at a resolution of $1024 \times 768$ pixels. The camera elevation is initialized at approximately $28^\circ$, and small random perturbations are applied to the azimuth, elevation, and lighting to increase visual diversity while keeping the object clearly visible.

\noindent\textbf{Realistic RGB rendering.}
The realistic RGB images are rendered using Blender Cycles with GPU acceleration, adaptive sampling, and denoising. We use 128 samples per image. To obtain visually realistic appearances, both the CAD object and the support surface are assigned physically based rendering (PBR) materials. The object and surface material libraries are obtained from ambientCG~\cite{ambientcg}, while the HDRI illumination environments are obtained from Poly Haven~\cite{polyhaven}. Texture sets may include base color, roughness, metallic, normal, displacement, and ambient-occlusion maps. Environment illumination is provided by randomly selected HDR images, introducing variation in reflections, shadows, and global lighting.

\noindent\textbf{Appearance diversity.}
To prevent the model from overfitting to a narrow visual domain, we intentionally include a diverse set of rendering conditions. In addition to conventional engineering-like materials and indoor lighting environments, approximately 20\% of the object materials, surface materials, and HDRI environments are sampled from less typical categories. For example, support surfaces may include outdoor or natural textures such as grass, and HDRI maps may correspond to visually distinctive environments such as museums or other non-standard scenes. This increases appearance diversity while preserving the underlying CAD geometry and encourages the model to rely on shape and structure rather than a fixed rendering style. We additionally apply a small bevel proportional to the object size to reduce unrealistically sharp mesh edges and improve the visual realism of rendered mechanical parts.

\noindent\textbf{Depth maps and metadata.}
Alongside each RGB image, we save a corresponding depth map from Blender's depth pass. Depth is stored as 32-bit OpenEXR, preserving continuous metric scene-depth values rather than quantized normalized depth. This provides geometry-aware supervision aligned with each rendered RGB view. For every view, we also store metadata containing the camera pose, world-to-camera matrix, intrinsic parameters, rendered file paths, object bounding box, framing parameters, and lighting information. These metadata make the generated views reproducible and allow the rendered observations to be used for downstream multimodal training and evaluation.

\noindent\textbf{Text-description statistics.}
We additionally characterize the inherited textual inputs~\cite{khan2024text2cadgeneratingsequentialcad}, since their length affects the multimodal model input distribution; the resulting word-length statistics are summarized in Table~\ref{tab:text_statistics}. The dataset provides four levels of description. The shortest descriptions are the beginner and abstract fields, with median lengths of 16 and 21 words, respectively. The intermediate descriptions are more detailed, with a median length of 66 words, while the expert descriptions are substantially longer and more procedural, with a median length of 219 words and a 95th percentile of 438 words.

\begin{table}[t]
\centering
\caption{Word-length statistics for the inherited text descriptions.}
\label{tab:text_statistics}
\begin{tabular}{l r r r r}
\toprule
Text field & Mean & Median & 95th percentile & Max \\
\midrule
Abstract & 25.7 & 21 & 55 & 86 \\
Beginner & 19.4 & 16 & 40 & 556 \\
Intermediate & 71.0 & 66 & 109 & 452 \\
Expert & 244.9 & 219 & 438 & 1034 \\
\bottomrule
\end{tabular}
\end{table}

\noindent\textbf{CadQuery-program statistics.}
For completeness, we also analyze the inherited CadQuery programs to understand the geometric construction distribution represented in the dataset~\cite{xie2025texttocadquerynewparadigmcad}. The programs are predominantly extrusion-based: 96.48\% of scripts contain an \texttt{extrude} operation. Transformations are also common, with \texttt{translate} and \texttt{rotate} appearing in 70.16\% and 58.40\% of scripts, respectively. Boolean operations are frequent, with \texttt{union} appearing in 46.30\% and \texttt{cut} in 45.99\% of scripts. Sketch primitives such as \texttt{lineTo}, \texttt{circle}, and \texttt{rect} occur in 37.71\%, 38.32\%, and 37.72\% of scripts, respectively. This suggests that the dataset contains many constructive solid geometry programs composed of sketches, extrusions, transformations, and Boolean operations, which is well aligned with editable CAD generation.

\subsection{Text prompts for qualitative examples}
\label{app:qualitative_text_prompts}

Table~\ref{tab:qualitative_text_prompts} lists the textual descriptions used
for the qualitative examples in Fig.~\ref{fig:qualitative_comparison}. For
the synthetic examples in rows (a)--(l), the descriptions correspond to
abstract-level prompts inherited from the Text2CAD
dataset~\cite{khan2024text2cadgeneratingsequentialcad}. Rows (m)--(n) use the
descriptions paired with the corresponding objects in the real-object
photograph benchmark. We include these descriptions to make the multimodal
inputs transparent, since the main qualitative figure shows only one visual
input view for compactness. The inherited abstract descriptions are
intentionally brief and may not fully specify the target geometry. This
motivates the multimodal setting: when the textual input is incomplete or
coarsely aligned with the target geometry, the visual observations provide
additional evidence that helps constrain the generated CAD program.

\begin{table}[t]
\centering
\caption{Textual descriptions used for the qualitative examples in Fig.~\ref{fig:qualitative_comparison}.}
\label{tab:qualitative_text_prompts}
\scriptsize
\setlength{\tabcolsep}{4pt}
\renewcommand{\arraystretch}{1.18}
\begin{tabularx}{\linewidth}{@{}c l X@{}}
\toprule
Row & Setting & Textual description \\
\midrule
(a) & Realistic rendering &
A cylindrical object with a flat top and bottom, and a slightly tapered middle section. \\

(b) & Realistic rendering &
A cylindrical object with a slightly tapered end. It has a smooth surface and appears to be made of a solid material. The object is centered and occupies a significant portion of the image. \\

(c) & Realistic rendering &
A three-dimensional, rectangular prism with a flat top and bottom, and a slightly tapered shape, with the top and bottom faces being parallel to each other and the sides being perpendicular to the top and bottom faces. The model is centered and appears to be made of a solid material. \\

(d) & Realistic rendering &
A rectangular prism with a flat top and bottom, and a curved side. The dimensions of the prism are 2 units in length, 1 unit in width, and 0.5 units in height. The prism is centered on a white background. \\

(e) & Realistic rendering &
A three-dimensional rectangular prism with a flat top and bottom. The front face is angled at $45^\circ$. \\

(f) & Realistic rendering &
A cylindrical object with a tapered end, resembling a pipe or a tube. \\

(g) & Realistic rendering &
A three-dimensional rectangular prism with a cylindrical hole in the center. \\

(h) & Realistic rendering &
A rectangular prism with a flat top and bottom, and a slightly angled front face. The model has a series of vertical lines along its sides and a horizontal line across the top. The front face is slightly recessed, creating a sense of depth. The model is centered and appears to be made of a solid material. \\

(i) & CAD-style screenshot &
A rectangular prism with a flat top and bottom, and a slightly angled front face. The model has a series of vertical lines along its sides and a horizontal line across the top. The front face is slightly recessed, creating a sense of depth. The model is centered and appears to be made of a solid material. \\

(j) & CAD-style screenshot &
A CAD model of a cylindrical object with a rectangular opening on one side, positioned at a slight angle. The object has a flat top and bottom, and is slightly tilted to the right. \\

(k) & CAD-style screenshot &
For View 1: A CAD model of a rectangular prism with a curved top edge.
For View 2: A simple, triangular shape with a flat base and a pointed top.
For View 3: A rectangular prism with a flat top and bottom. The height is approximately twice the width. \\

(l) & CAD-style screenshot &
A three-dimensional rectangular prism with a flat top and bottom. The sides are parallel and meet at a right angle. The dimensions of the sides are equal and the height is half the length of the sides. \\

(m) & Real-object photograph &
A very thin circular ring with a large central opening. The upper and lower edges are beveled, giving the ring a sharp, tapered profile. \\

(n) & Real-object photograph &
Create a compact, rounded rectangular case. Soften the corners and the upper and lower edges, add a thin vertical seam near one end, and cut a small rectangular label recess into the end face. \\
\bottomrule
\end{tabularx}
\end{table}

\section{Additional evaluation metrics}
\label{app:additional_metrics}

The main paper reports a compact metric set for readability. Here we describe the additional diagnostic metrics reported in the Appendix tables. All geometric metrics use the same mesh-processing pipeline described in the Methods: predicted and ground-truth CAD objects are converted to meshes, surface point clouds $P$ and $G$ are sampled, and metrics are computed either in the raw coordinate frame or after shared normalization and alignment.

\noindent\textbf{Shared alignment variants.}
Several appendix metrics are reported under four variants. The raw variant uses the original CAD coordinate frame. The centered-scaled variant centers each point cloud at its centroid and divides by its root-mean-square distance from the centroid, as in Eq.~\ref{eq:metrics_main_rms_normalization}. The PCA-rotation variant additionally aligns the predicted principal axes to the ground-truth principal axes using Eq.~\ref{eq:metrics_main_pca_alignment}, considering only sign flips with $\det(S)=+1$. The PCA-reflection variant considers all sign flips, including $\det(S)=-1$, and therefore also tolerates mirrored coordinate conventions. For metrics where an alignment must be selected, the sign flip is chosen using the best Chamfer distance for distance-based metrics or the best overlap for IoU-based metrics.

\noindent\textbf{Aggregation convention.}
Unless stated otherwise, the main-paper headline metrics use robust median summaries for Chamfer, PCA-Chamfer, F-score@0.05, DINO-CLS similarity, and bounding-box error. This convention is used to reduce the influence of occasional extreme geometric failures, which are common when a generated CAD program executes but produces an object with an incorrect scale or topology. In the appendix, we additionally report mean-based variants for overlap and rendered-view metrics as diagnostic summaries. Therefore, appendix tables that explicitly state ``aggregate means'' should be interpreted as complementary mean statistics rather than as the source of the median headline values reported in the abstract and main tables.

\noindent\textbf{Mean and median Chamfer variants.}
In addition to the median raw and PCA-rotation Chamfer distances reported in the main paper, the appendix reports both mean and median Chamfer values for the raw, PCA-rotation, and PCA-reflection variants. Mean values are sensitive to occasional extreme failures, while median values provide a more robust summary of typical performance.

\noindent\textbf{Voxel IoU.}
We compute a surface-sample voxel intersection-over-union by discretizing the sampled surface points into a $64^3$ occupancy grid:
\begin{equation}
\label{eq:metrics_app_voxel_iou}
\mathrm{IoU}
=
\frac{
\left|
\mathcal{V}_{P}
\cap
\mathcal{V}_{G}
\right|
}{
\left|
\mathcal{V}_{P}
\cup
\mathcal{V}_{G}
\right|
}.
\end{equation}
Here, $\mathcal{V}_{P}$ and $\mathcal{V}_{G}$ are the occupied voxel sets induced by the predicted and ground-truth surface samples. This metric follows the common use of occupancy overlap in 3D reconstruction benchmarks~\cite{choy20163dr2n2unifiedapproachsingle}, but should be interpreted here as a surface-sample occupancy IoU rather than an exact solid-volume IoU. The appendix reports raw, centered-scaled, PCA-rotation, and PCA-reflection variants where available.

\noindent\textbf{F-score thresholds.}
The main paper reports F-score at $\tau=0.05$, the largest tolerance used in our evaluation. The appendix additionally reports F-score at $\tau \in \{0.01,0.02,0.05\}$ for centered-scaled, PCA-rotation, and PCA-reflection variants. Smaller thresholds measure stricter surface agreement, while $\tau=0.05$ gives a more tolerant measure of whether the overall surface is recovered.

\noindent\textbf{DINO feature variants.}
The main paper reports multiview DINO CLS-token similarity after PCA-rotation alignment. The appendix additionally reports DINO metrics for centered-scaled, PCA-rotation, and PCA-reflection variants. Besides CLS-token similarity, we report corresponding-patch similarity and a Chamfer-style patch-feature similarity. Corresponding-patch similarity compares patches at the same image-token positions, while patch-feature Chamfer matches each rendered patch feature to its nearest feature in the other rendering. These metrics provide complementary rendered-view diagnostics beyond point-cloud distances.

\noindent\textbf{Global shape-property errors.}
The appendix reports relative errors for volume and surface area in addition to the bounding-box error used in the main paper. For a scalar shape property $s$, the relative error is
\begin{equation}
\label{eq:metrics_app_relative_error}
e_{\mathrm{rel}}(s)
=
\frac{
\left|
s_{\mathrm{pred}}
-
s_{\mathrm{gt}}
\right|
}{
\left|
s_{\mathrm{gt}}
\right|
+
\epsilon
}.
\end{equation}
These metrics are useful for diagnosing dimensional failures that may not be fully captured by point-cloud distances. However, they can be strongly affected by outliers when a generated CAD program produces an incorrect scale or degenerate geometry, so both mean and median values are reported where relevant.

\noindent\textbf{Code similarity.}
We compute exact match, normalized exact match, and normalized string similarity between the generated and reference CadQuery programs. These metrics are reported only as diagnostics because many different CadQuery programs can produce the same solid. Therefore, geometry-based metrics are used as the primary quality measures.

\section{Additional benchmark results}
\label{app:additional_benchmark_results}

\subsection{Extended results on realistic renderings}
\label{app:realistic_extended_results}

Table~\ref{app:tab:extended_validity_chamfer_realistic} reports the extended validity and Chamfer-distance comparison on the realistic-rendering benchmark. The full multimodal model obtains the best median geometric accuracy among the compared methods, with a median Chamfer distance of $0.0158$, a PCA-rotation-aligned median Chamfer distance of $0.0043$, and a PCA-reflection-aligned median Chamfer distance of $0.0042$. The best external median Chamfer distance is obtained by Text-to-CadQuery at $0.1390$, while CAD-Coder obtains $0.1833$ and CADFusion obtains $0.4024$. cadrille-text and cadrille-image achieve non-trivial execution rates, but their generated geometries show large raw Chamfer and bounding-box errors in this evaluation setting. This indicates that execution success alone does not imply faithful CAD reconstruction.

\begin{table}[t]
\centering
\caption{Extended validity and Chamfer-distance comparison on the realistic-rendering benchmark. Execution, export, and geometry coverage are percentages. Chamfer values are computed from exported geometry. Lower is better for Chamfer and inference time; higher is better for execution, export, and geometry coverage. Best values are shown in bold.}
\label{app:tab:extended_validity_chamfer_realistic}
\scriptsize
\setlength{\tabcolsep}{2.8pt}
\renewcommand{\arraystretch}{1.12}
\resizebox{\linewidth}{!}{%
\begin{tabular}{@{}l l r r r r r r r r r@{}}
\toprule
Method & Input & N & Exec. $\uparrow$ & Export $\uparrow$ & Geom. cov. $\uparrow$ & Chamfer mean $\downarrow$ & Chamfer med. $\downarrow$ & PCA-rot med. $\downarrow$ & PCA-reflect med. $\downarrow$ & Time $\downarrow$ \tabularnewline
\midrule
\textbf{Ours} & Text + 2 views & 5000 & 95.7 & 95.7 & 95.7 & \textbf{0.1545} & \textbf{0.0158} & \textbf{0.0043} & \textbf{0.0042} & 2.76 \tabularnewline
Qwen-only & Text & 5000 & \textbf{99.4} & \textbf{99.4} & 99.3 & 0.1910 & 0.0815 & 0.0714 & 0.0714 & 1.99 \tabularnewline
Text-to-CadQuery & Text & 5000 & 99.1 & 99.1 & 99.0 & 0.5297 & 0.1390 & 0.1079 & 0.1078 & \textbf{0.50} \tabularnewline
CADFusion & Text & 5000 & 94.2 & 94.2 & 94.1 & 0.5749 & 0.4024 & 0.1133 & 0.1133 & 8.57 \tabularnewline
CAD-Coder & Image & 5000 & \textbf{99.4} & \textbf{99.4} & \textbf{99.4} & 0.2962 & 0.1833 & 0.0494 & 0.0494 & 30.95 \tabularnewline
cadrille-text & Text & 5000 & 96.4 & 96.4 & 96.3 & 11052.3 & 7002.5 & 0.3921 & 0.3920 & 2.16 \tabularnewline
cadrille-image & Image & 5000 & 71.6 & 71.6 & 71.4 & 9756.4 & 9478.7 & 0.1860 & 0.1857 & 6.51 \tabularnewline
\bottomrule
\end{tabular}%
}
\end{table}

\noindent\textbf{Median headline overlap and perceptual metrics.}
The main-paper F-score@0.05 and DINO-CLS values are reported as medians under the PCA-rotation-aligned protocol, matching the robust aggregation convention used for the headline geometric metrics. Under this convention, the full multimodal model obtains F-score@0.05 of $0.8164$ and DINO-CLS similarity of $0.9227$, compared with $0.2026$ and $0.7763$ for CAD-Coder, the strongest external image-conditioned baseline on these median metrics. The following appendix tables report the corresponding mean overlap and perceptual metrics as complementary diagnostics; these mean values are lower for our model because they are more sensitive to occasional failed or low-quality generations.

\noindent\textbf{Surface-overlap metrics.}
Table~\ref{app:tab:voxel_f_realistic} reports voxel IoU and F-score variants. These metrics complement Chamfer distance by measuring the fraction of the reconstructed surface that lies within fixed normalized tolerances of the target surface. The full multimodal model obtains the strongest overlap metrics across raw, centered, PCA-rotation-aligned, and PCA-reflection-aligned variants. In particular, it reaches an F-score@0.05 of $0.6608$ in the centered setting and $0.6613$ after PCA-rotation alignment, compared with $0.2577$ and $0.3405$ for CAD-Coder, the strongest external baseline on these overlap metrics.

\begin{table}[t]
\centering
\caption{Voxel IoU and F-score variants on the realistic-rendering benchmark. All values are aggregate means over successfully evaluated geometries. Higher is better for all metrics. Best values are shown in bold.}
\label{app:tab:voxel_f_realistic}
\scriptsize
\setlength{\tabcolsep}{2.4pt}
\renewcommand{\arraystretch}{1.12}
\resizebox{\linewidth}{!}{%
\begin{tabular}{@{}l r r r r r r r r r r r r r@{}}
\toprule
Method & IoU raw & IoU cent. & IoU rot & IoU refl. & F@0.01 cent. & F@0.01 rot & F@0.01 refl. & F@0.02 cent. & F@0.02 rot & F@0.02 refl. & F@0.05 cent. & F@0.05 rot & F@0.05 refl. \tabularnewline
\midrule
\textbf{Ours} & \textbf{0.1160} & \textbf{0.1458} & \textbf{0.1509} & \textbf{0.1543} & \textbf{0.1437} & \textbf{0.1452} & \textbf{0.1461} & \textbf{0.3279} & \textbf{0.3263} & \textbf{0.3287} & \textbf{0.6608} & \textbf{0.6613} & \textbf{0.6638} \tabularnewline
Qwen-only & 0.0443 & 0.0392 & 0.0503 & 0.0509 & 0.0399 & 0.0488 & 0.0488 & 0.0714 & 0.0927 & 0.0928 & 0.1842 & 0.2479 & 0.2481 \tabularnewline
Text-to-CadQuery & 0.0255 & 0.0203 & 0.0309 & 0.0313 & 0.0196 & 0.0303 & 0.0304 & 0.0431 & 0.0697 & 0.0698 & 0.1312 & 0.1978 & 0.1980 \tabularnewline
CADFusion & 0.0041 & 0.0107 & 0.0173 & 0.0177 & 0.0040 & 0.0077 & 0.0077 & 0.0219 & 0.0375 & 0.0375 & 0.1024 & 0.1639 & 0.1640 \tabularnewline
CAD-Coder & 0.0178 & 0.0246 & 0.0359 & 0.0366 & 0.0226 & 0.0297 & 0.0298 & 0.0834 & 0.1116 & 0.1117 & 0.2577 & 0.3405 & 0.3407 \tabularnewline
cadrille-text & 0.0003 & 0.0068 & 0.0154 & 0.0156 & 0.0039 & 0.0132 & 0.0133 & 0.0122 & 0.0382 & 0.0382 & 0.0380 & 0.1046 & 0.1046 \tabularnewline
cadrille-image & 0.0000 & 0.0123 & 0.0194 & 0.0198 & 0.0029 & 0.0050 & 0.0050 & 0.0169 & 0.0253 & 0.0253 & 0.0870 & 0.1218 & 0.1220 \tabularnewline
\bottomrule
\end{tabular}%
}
\end{table}

\noindent\textbf{Rendered-view similarity metrics.}
Table~\ref{app:tab:dino_realistic} reports the multi-view DINO similarity variants. The full multimodal model obtains the highest similarity across DINO CLS, patch-correlation, and patch-Chamfer variants. This supports the same conclusion as the geometric metrics: the generated CAD programs produce objects that are more similar to the target shapes not only as point clouds, but also when rendered from multiple viewpoints.

\begin{table}[t]
\centering
\caption{Multi-view DINO similarity metrics on the realistic-rendering benchmark. Predicted and target geometries are rendered from fixed viewpoints before feature extraction. Higher is better for all metrics. Best values are shown in bold.}
\label{app:tab:dino_realistic}
\scriptsize
\setlength{\tabcolsep}{2.8pt}
\renewcommand{\arraystretch}{1.12}
\resizebox{\linewidth}{!}{%
\begin{tabular}{@{}l r r r r r r r r r@{}}
\toprule
Method & CLS cent. & CLS rot & CLS refl. & Patch corr. cent. & Patch corr. rot & Patch corr. refl. & Patch Chamfer cent. & Patch Chamfer rot & Patch Chamfer refl. \tabularnewline
\midrule
\textbf{Ours} & \textbf{0.9120} & \textbf{0.8778} & \textbf{0.8533} & \textbf{0.8730} & \textbf{0.8497} & \textbf{0.8249} & \textbf{0.9232} & \textbf{0.8961} & \textbf{0.8778} \tabularnewline
Qwen-only & 0.7854 & 0.7682 & 0.7539 & 0.6861 & 0.7187 & 0.7058 & 0.8254 & 0.8162 & 0.8050 \tabularnewline
Text-to-CadQuery & 0.7125 & 0.6849 & 0.6775 & 0.6196 & 0.6497 & 0.6429 & 0.7708 & 0.7593 & 0.7528 \tabularnewline
CADFusion & 0.6876 & 0.6844 & 0.6775 & 0.5956 & 0.6452 & 0.6380 & 0.7553 & 0.7607 & 0.7537 \tabularnewline
CAD-Coder & 0.7800 & 0.7550 & 0.7404 & 0.6937 & 0.7236 & 0.7118 & 0.8224 & 0.8101 & 0.7998 \tabularnewline
cadrille-text & 0.4960 & 0.4482 & 0.4445 & 0.5058 & 0.5252 & 0.5236 & 0.6302 & 0.6266 & 0.6244 \tabularnewline
cadrille-image & 0.5351 & 0.5239 & 0.5251 & 0.5031 & 0.5220 & 0.5229 & 0.6574 & 0.6545 & 0.6549 \tabularnewline
\bottomrule
\end{tabular}%
}
\end{table}

\noindent\textbf{Global shape-property errors.}
Table~\ref{app:tab:bounding_realistic} reports bounding-box, volume, and surface-area errors. These metrics are sensitive to scale and global dimensions, which are important in CAD design. The full multimodal model obtains the lowest median errors for all three shape-property measures. The mean values are substantially larger than the medians for several methods, indicating occasional extreme failures. For this reason, the main paper emphasizes median Chamfer distance and median bounding-box error as robust geometric summaries, while the appendix reports both mean and median values for completeness.

\begin{table}[t]
\centering
\caption{Global shape-property errors on the realistic-rendering benchmark. Values are relative errors computed from exported geometry. Lower is better for all metrics. Best values are shown in bold.}
\label{app:tab:bounding_realistic}
\scriptsize
\setlength{\tabcolsep}{3.0pt}
\renewcommand{\arraystretch}{1.12}
\resizebox{\linewidth}{!}{%
\begin{tabular}{@{}l r r r r r r@{}}
\toprule
Method & BBox mean $\downarrow$ & BBox med. $\downarrow$ & Volume mean $\downarrow$ & Volume med. $\downarrow$ & Surface mean $\downarrow$ & Surface med. $\downarrow$ \tabularnewline
\midrule
\textbf{Ours} & \textbf{11.2880} & \textbf{0.1199} & \textbf{495765.6} & \textbf{0.2286} & \textbf{5.1538} & \textbf{0.1062} \tabularnewline
Qwen-only & 291.3213 & 0.6436 & 191979959.4 & 0.9991 & 1776844650.0 & 0.5626 \tabularnewline
Text-to-CadQuery & 388.4655 & 0.9193 & 20846155563.4 & 0.9998 & 37432674136.5 & 0.8509 \tabularnewline
CADFusion & 961.2905 & 2.7941 & 1125925672.3 & 22.1323 & 6076972577.4 & 5.7309 \tabularnewline
CAD-Coder & 319.1733 & 1.1971 & 32299962.4 & 4.3357 & 775.5263 & 2.0773 \tabularnewline
cadrille-text & 61016.6 & 330.4846 & 5070149100139.5 & 200467.8 & 3841896780708.7 & 4060.6 \tabularnewline
cadrille-image & 183986.3 & 712.0975 & 1905382234503233.8 & 82234445.9 & 68039532.6 & 219748.1 \tabularnewline
\bottomrule
\end{tabular}%
}
\end{table}

\subsection{Extended results on CAD-style screenshots}
\label{app:cadstyle_extended_results}

Table~\ref{app:tab:chamfer_cad} reports the extended validity and Chamfer-distance comparison on the plain CAD-style screenshot benchmark. This setting uses masked object screenshots with a white background and reduced appearance variation. Although this visual domain is closer to the intended input style of image-conditioned baselines, the single-view version of our model obtains the best median Chamfer distance, with a value of $0.0273$, compared with $0.2009$ for CAD-Coder and $10866.9341$ for cadrille-image. The same trend holds after PCA alignment: our model obtains a PCA-rotation-aligned median Chamfer distance of $0.0061$, compared with $0.0256$ for CAD-Coder and $0.1256$ for cadrille-image.

\begin{table}[t]
\centering
\caption{Extended validity and Chamfer-distance comparison on the plain CAD-style screenshot benchmark. Execution, export, and geometry coverage are percentages. Chamfer values are computed from exported geometry. Lower is better for Chamfer and inference time; higher is better for execution, export, and geometry coverage. Best values are shown in bold.}
\label{app:tab:chamfer_cad}
\scriptsize
\setlength{\tabcolsep}{2.8pt}
\renewcommand{\arraystretch}{1.12}
\resizebox{\linewidth}{!}{%
\begin{tabular}{@{}l l r r r r r r r r r@{}}
\toprule
Method & Input & N & Exec. $\uparrow$ & Export $\uparrow$ & Geom. cov. $\uparrow$ & Chamfer mean $\downarrow$ & Chamfer med. $\downarrow$ & PCA-rot med. $\downarrow$ & PCA-reflect med. $\downarrow$ & Time $\downarrow$ \tabularnewline
\midrule
\textbf{Ours} & Text + 1 view & 500 & 97.0 & 97.0 & 97.0 & \textbf{0.1954} & \textbf{0.0273} & \textbf{0.0061} & \textbf{0.0061} & \textbf{2.84} \tabularnewline
CAD-Coder & Image & 500 & \textbf{99.4} & \textbf{99.4} & \textbf{99.4} & 0.3266 & 0.2009 & 0.0256 & 0.0256 & 23.90 \tabularnewline
cadrille-image & Image & 500 & 67.8 & 67.8 & 67.8 & 14476.9499 & 10866.9341 & 0.1256 & 0.1249 & 7.66 \tabularnewline
\bottomrule
\end{tabular}%
}
\end{table}

\noindent\textbf{Surface-overlap metrics on plain CAD-style screenshots.}
Table~\ref{app:tab:voxel_cad} reports voxel IoU and F-score variants for the plain CAD-style screenshot setting. The single-view version of our model obtains the strongest overlap metrics across all reported variants. In particular, it reaches an F-score@0.05 of $0.5346$ in the centered setting and $0.6240$ after PCA-rotation alignment, compared with $0.2641$ and $0.4683$ for CAD-Coder. These results indicate that the model recovers a larger fraction of the target surface within the chosen geometric tolerance, even though it was trained primarily on realistic rendered images.

\begin{table}[t]
\centering
\caption{Voxel IoU and F-score variants on the plain CAD-style screenshot benchmark. All values are aggregate means over successfully evaluated geometries. Higher is better for all metrics. Best values are shown in bold.}
\label{app:tab:voxel_cad}
\scriptsize
\setlength{\tabcolsep}{2.4pt}
\renewcommand{\arraystretch}{1.12}
\resizebox{\linewidth}{!}{%
\begin{tabular}{@{}l r r r r r r r r r r r r r@{}}
\toprule
Method & IoU raw & IoU cent. & IoU rot & IoU refl. & F@0.01 cent. & F@0.01 rot & F@0.01 refl. & F@0.02 cent. & F@0.02 rot & F@0.02 refl. & F@0.05 cent. & F@0.05 rot & F@0.05 refl. \tabularnewline
\midrule
\textbf{Ours} & \textbf{0.0865} & \textbf{0.0879} & \textbf{0.1354} & \textbf{0.1384} & \textbf{0.0771} & \textbf{0.1396} & \textbf{0.1405} & \textbf{0.2219} & \textbf{0.2890} & \textbf{0.2920} & \textbf{0.5346} & \textbf{0.6240} & \textbf{0.6271} \tabularnewline
CAD-Coder & 0.0200 & 0.0374 & 0.0560 & 0.0568 & 0.0367 & 0.0549 & 0.0551 & 0.0973 & 0.2147 & 0.2151 & 0.2641 & 0.4683 & 0.4686 \tabularnewline
cadrille-image & 0.0002 & 0.0125 & 0.0336 & 0.0341 & 0.0033 & 0.0405 & 0.0406 & 0.0153 & 0.1071 & 0.1071 & 0.0673 & 0.2685 & 0.2686 \tabularnewline
\bottomrule
\end{tabular}%
}
\end{table}

\noindent\textbf{Rendered-view similarity on plain CAD-style screenshots.}
Table~\ref{app:tab:dino_cad} reports multi-view DINO similarity metrics for the plain CAD-style screenshot setting. The single-view version of our model obtains the highest DINO similarity across all centered, PCA-rotation-aligned, and PCA-reflection-aligned variants. This shows that the generated CAD objects remain more visually similar to the target geometries when rendered from fixed viewpoints.

\begin{table}[t]
\centering
\caption{Multi-view DINO similarity metrics on the plain CAD-style screenshot benchmark. Predicted and target geometries are rendered from fixed viewpoints before feature extraction. Higher is better for all metrics. Best values are shown in bold.}
\label{app:tab:dino_cad}
\scriptsize
\setlength{\tabcolsep}{2.8pt}
\renewcommand{\arraystretch}{1.12}
\resizebox{\linewidth}{!}{%
\begin{tabular}{@{}l r r r r r r r r r@{}}
\toprule
Method & CLS cent. & CLS rot & CLS refl. & Patch corr. cent. & Patch corr. rot & Patch corr. refl. & Patch Chamfer cent. & Patch Chamfer rot & Patch Chamfer refl. \tabularnewline
\midrule
\textbf{Ours} & \textbf{0.8722} & \textbf{0.8660} & \textbf{0.8393} & \textbf{0.8275} & \textbf{0.8374} & \textbf{0.8119} & \textbf{0.8917} & \textbf{0.8873} & \textbf{0.8679} \tabularnewline
CAD-Coder & 0.8033 & 0.8113 & 0.7886 & 0.7100 & 0.7725 & 0.7542 & 0.8374 & 0.8459 & 0.8303 \tabularnewline
cadrille-image & 0.5243 & 0.5498 & 0.5476 & 0.5172 & 0.5891 & 0.5875 & 0.6607 & 0.6859 & 0.6842 \tabularnewline
\bottomrule
\end{tabular}%
}
\end{table}

\noindent\textbf{Global shape-property errors on plain CAD-style screenshots.}
Table~\ref{app:tab:global_cad} reports bounding-box, volume, and surface-area errors. The single-view version of our model obtains the lowest median errors for all three shape-property measures, including a median bounding-box error of $0.2424$, compared with $1.3202$ for CAD-Coder and $800.8637$ for cadrille-image. As in the realistic-rendering benchmark, mean values are much larger than median values for some methods, indicating occasional extreme failures. We therefore report both mean and median errors in the appendix, while using robust median summaries in the main paper.

\begin{table}[t]
\centering
\caption{Global shape-property errors on the plain CAD-style screenshot benchmark. Values are relative errors computed from exported geometry. Lower is better for all metrics. Best values are shown in bold.}
\label{app:tab:global_cad}
\scriptsize
\setlength{\tabcolsep}{3.0pt}
\renewcommand{\arraystretch}{1.12}
\resizebox{\linewidth}{!}{%
\begin{tabular}{@{}l r r r r r r@{}}
\toprule
Method & BBox mean $\downarrow$ & BBox med. $\downarrow$ & Volume mean $\downarrow$ & Volume med. $\downarrow$ & Surface mean $\downarrow$ & Surface med. $\downarrow$ \tabularnewline
\midrule
\textbf{Ours} & \textbf{38.2766} & \textbf{0.2424} & \textbf{825.6175} & \textbf{0.4350} & \textbf{17.0937} & \textbf{0.1995} \tabularnewline
CAD-Coder & 251.3621 & 1.3202 & 25745.0696 & 4.3620 & 42.2477 & 1.8925 \tabularnewline
cadrille-image & 115034.7746 & 800.8637 & 2790411984091.6494 & 11701929.1610 & 3541289.4770 & 81038.9412 \tabularnewline
\bottomrule
\end{tabular}%
}
\end{table}

\subsection{Training curves for the main architecture ablation}
\label{app:ablation_training_curves}

\begin{figure}[t]
\centering
\includegraphics[width=\linewidth]{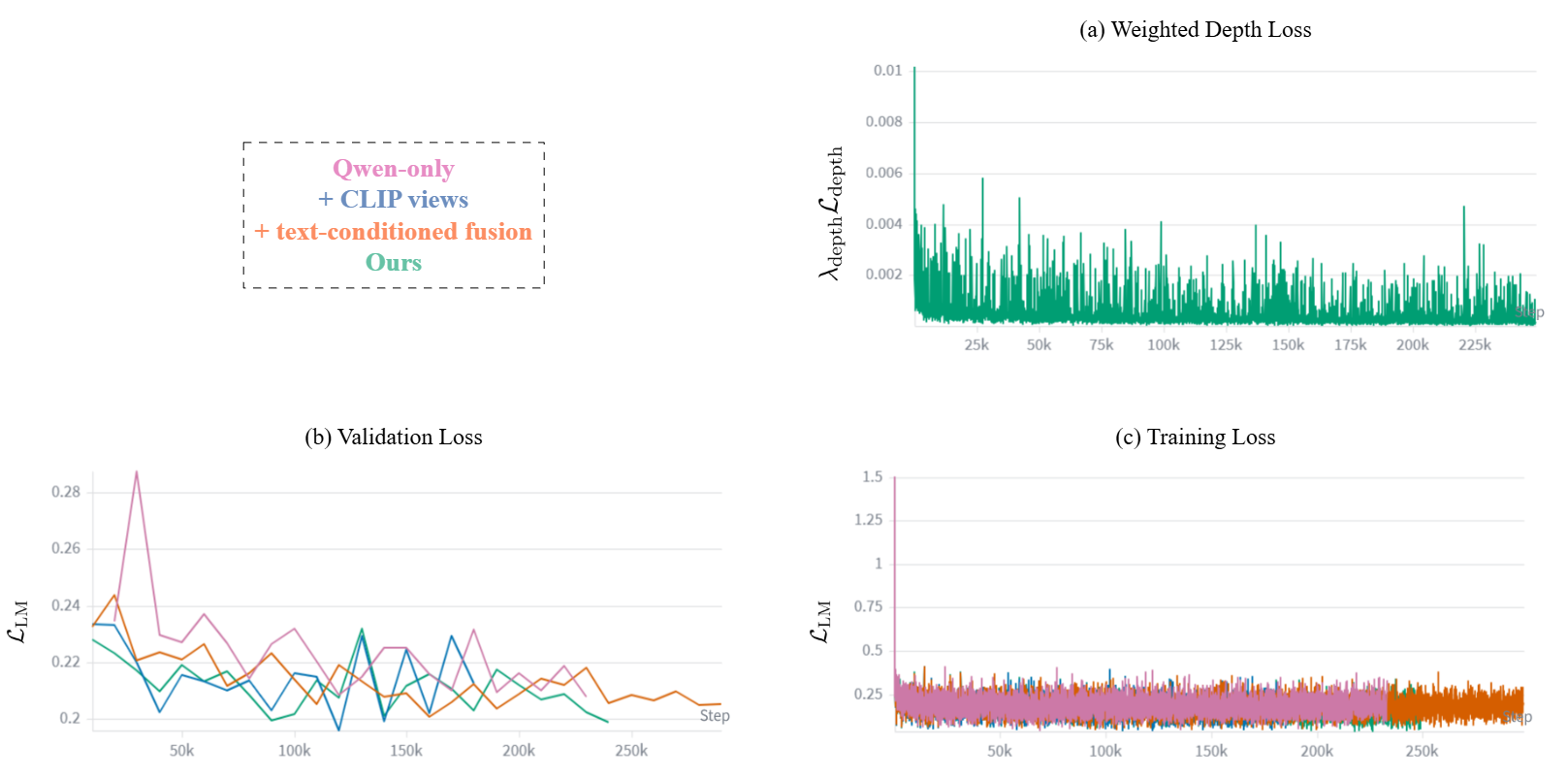}
\caption{
Training curves for the main architecture ablation.
(a) Weighted auxiliary depth loss for the depth-supervised model.
(b) Validation loss across the compared models.
(c) Training loss across the compared models.
The curves complement the quantitative ablation results by showing the optimization behavior of the different configurations throughout training.
}
\label{fig:loss_curves_ablation}
\end{figure}

Figure~\ref{fig:loss_curves_ablation} shows the training and validation curves for the main architecture ablation models. These curves complement the quantitative ablation results by illustrating the optimization behavior of the compared configurations. In Fig.~\ref{fig:loss_curves_ablation}a, the weighted auxiliary depth loss decreases over training, indicating that the depth-prediction objective is successfully optimized. In Fig.~\ref{fig:loss_curves_ablation}b, the full multimodal model generally achieves the lowest validation loss among the compared variants, while the text-only Qwen model remains less favorable overall. Figure~\ref{fig:loss_curves_ablation}c shows a similar trend for the training loss, with the full model obtaining lower loss over much of training. These trends are consistent with the main component ablation, where adding rendered visual tokens, text-conditioned fusion, and auxiliary depth supervision progressively improves geometric fidelity.

\section{Human evaluation}
\label{app:human_evaluation}

\subsection{Evaluation protocol and study coverage}
\label{app:human_eval_protocol}

We conducted a human evaluation to complement the automatic geometric and
rendered-view metrics. The study protocol received formal approval from the
EPFL Human Research Ethics Committee under HREC No.~HREC000789. The study was
approved without comments, and no follow-up action was required.

Thirty evaluators were initially invited and assigned to 15 groups, with two
evaluators assigned independently to each group. Twenty-eight evaluators
completed the study. The two non-participating evaluators belonged to
different groups, resulting in 13 groups with two completed evaluations and
two groups with one completed evaluation.

The evaluated cases were sampled from the realistic-rendering benchmark.
Samples were not reused across groups. A case was eligible only when the
ground-truth mesh and a predicted mesh were available for all six compared
methods. The candidate methods were \methodname{}, CADFusion, CAD-Coder,
Text-to-CadQuery, cadrille-image, and cadrille-text. For the human study, the \methodname{} candidate was generated by the same
two-view model used in the main realistic-rendering benchmark.

For every case, participants were shown the ground-truth CAD object and six
candidate reconstructions. Each object was rendered from the same three
viewpoints. To avoid revealing method identities, the candidates were denoted
by labels A--F. The association between candidate labels and methods was
randomized independently for each case and stored in a private mapping that
was not visible to the evaluators.

Participants answered four questions for each case:

\begin{enumerate}
    \item Which candidate is the best match to the ground truth?
    \item Which candidate is the second-best match?
    \item Which candidate is the third-best match?
    \item How good is the selected best match?
\end{enumerate}

The final question used a three-level ordinal scale: 3 indicated a very good
match, 2 a partial match, and 1 a poor match. Each participant was assigned
between 28 and 30 CAD cases.

All meshes were centered and normalized independently for visualization before
rendering. Consequently, the study primarily evaluates perceived shape
similarity, including overall structure, silhouette, holes, repeated features,
and relative proportions. It does not directly evaluate absolute dimensions,
global scale, translation, or coordinate-frame agreement.

\begin{figure*}[!p]
\centering

\includegraphics[width=0.92\textwidth]
{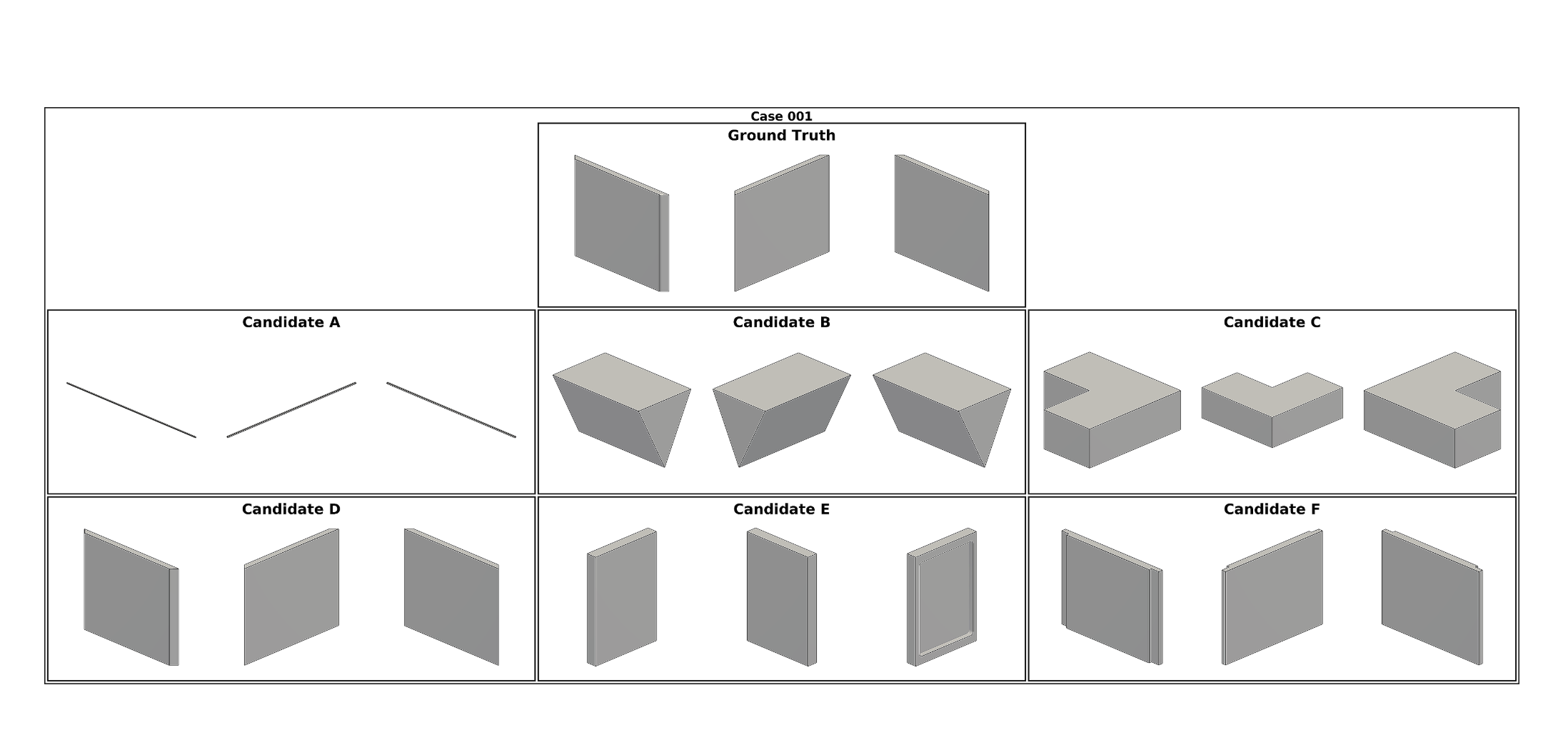}

\vspace{0.6em}

\begin{minipage}[t]{0.48\textwidth}
    \centering
    \includegraphics[width=\textwidth]
    {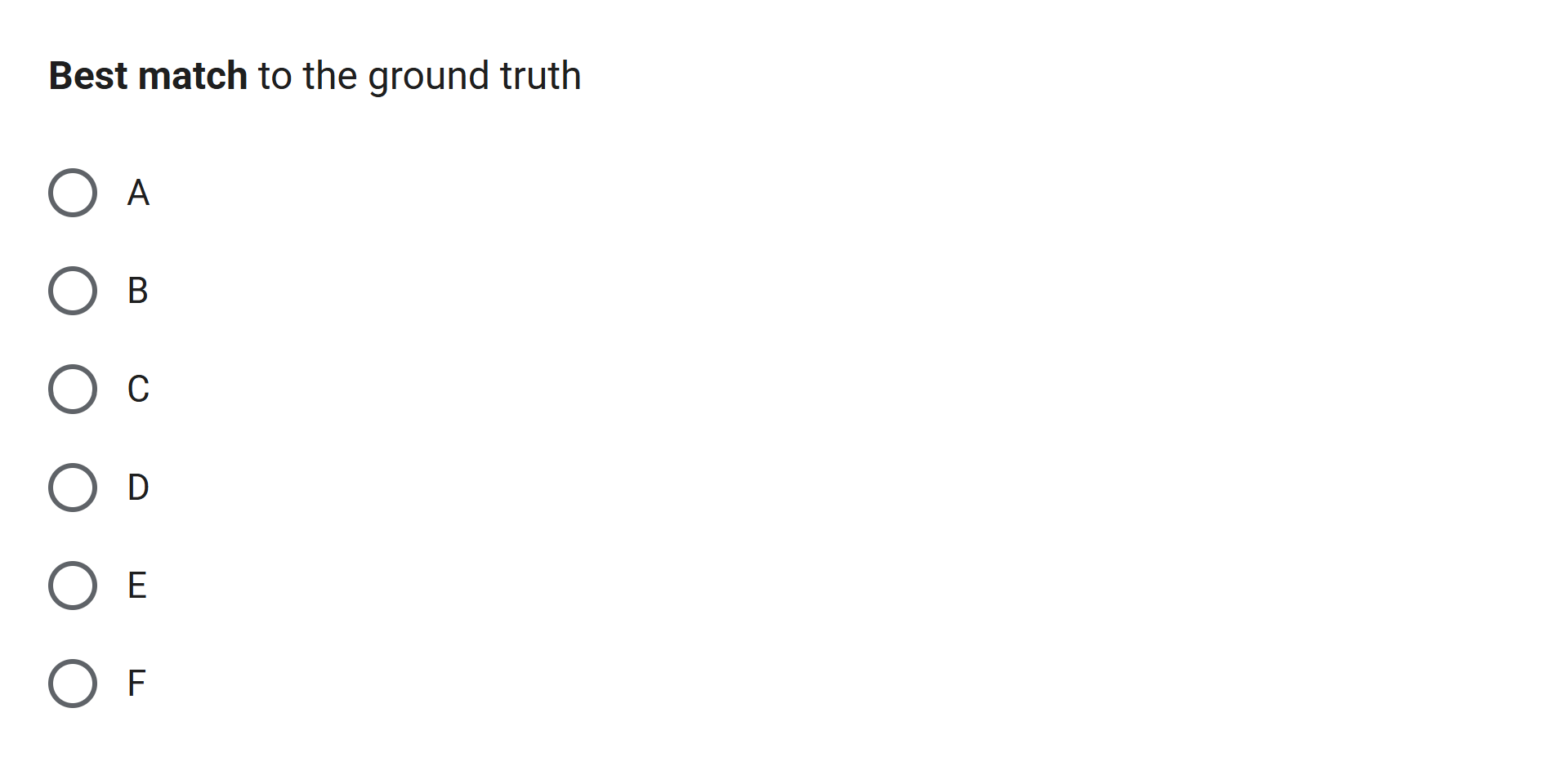}
\end{minipage}
\hfill
\begin{minipage}[t]{0.48\textwidth}
    \centering
    \includegraphics[width=\textwidth]
    {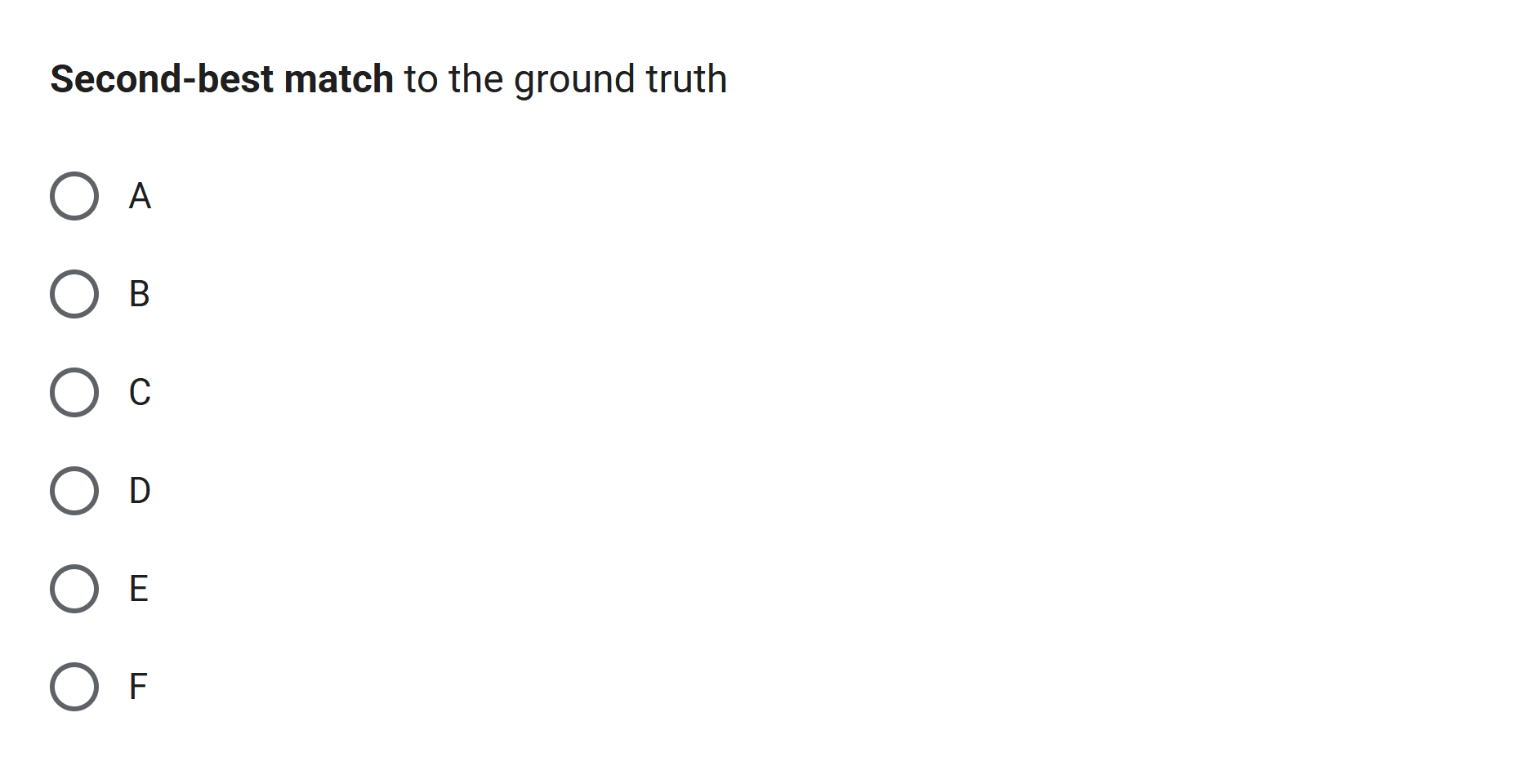}
\end{minipage}

\vspace{0.6em}

\begin{minipage}[t]{0.48\textwidth}
    \centering
    \includegraphics[width=\textwidth]
    {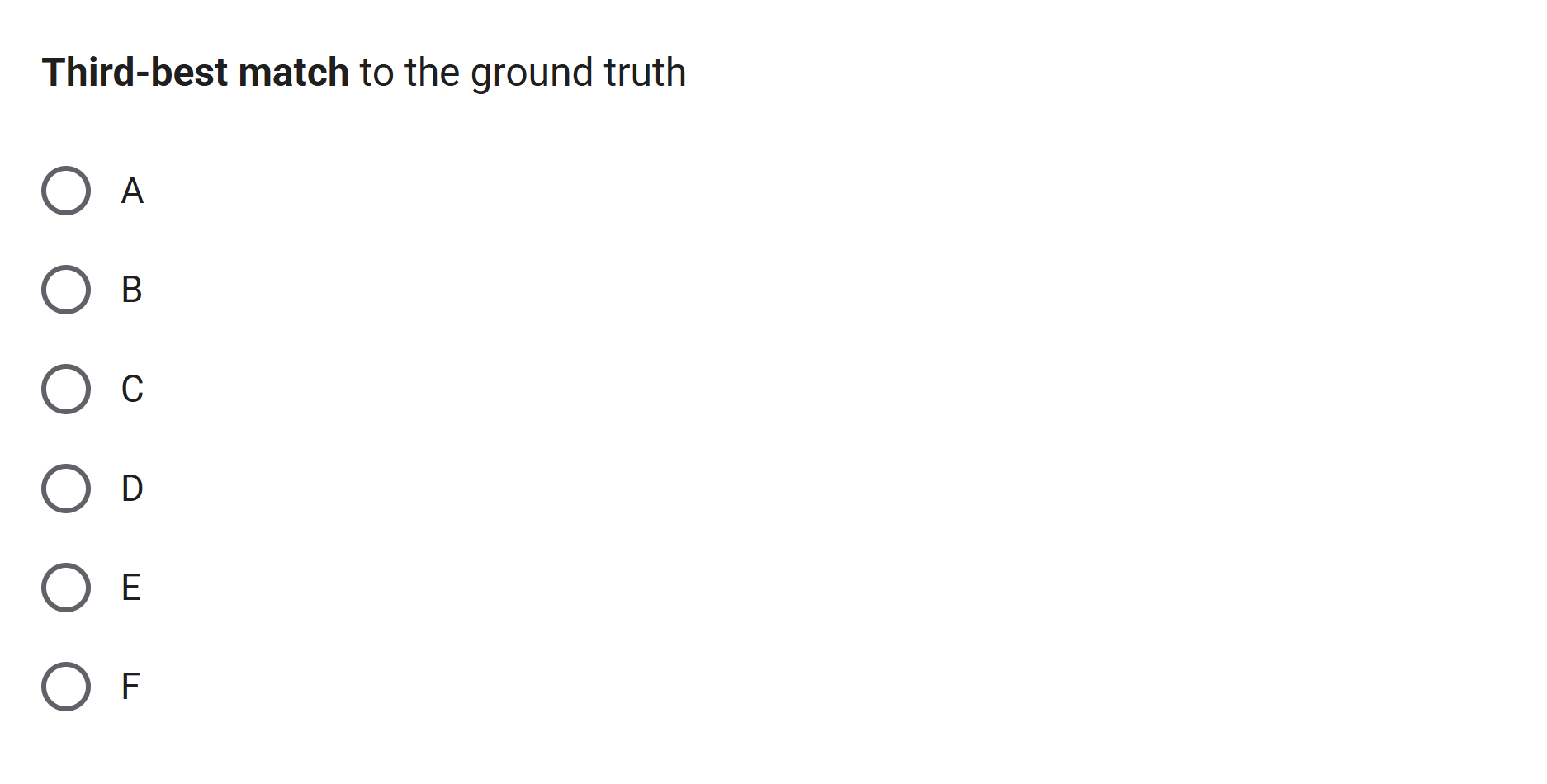}
\end{minipage}
\hfill
\begin{minipage}[t]{0.48\textwidth}
    \centering
    \includegraphics[width=\textwidth]
    {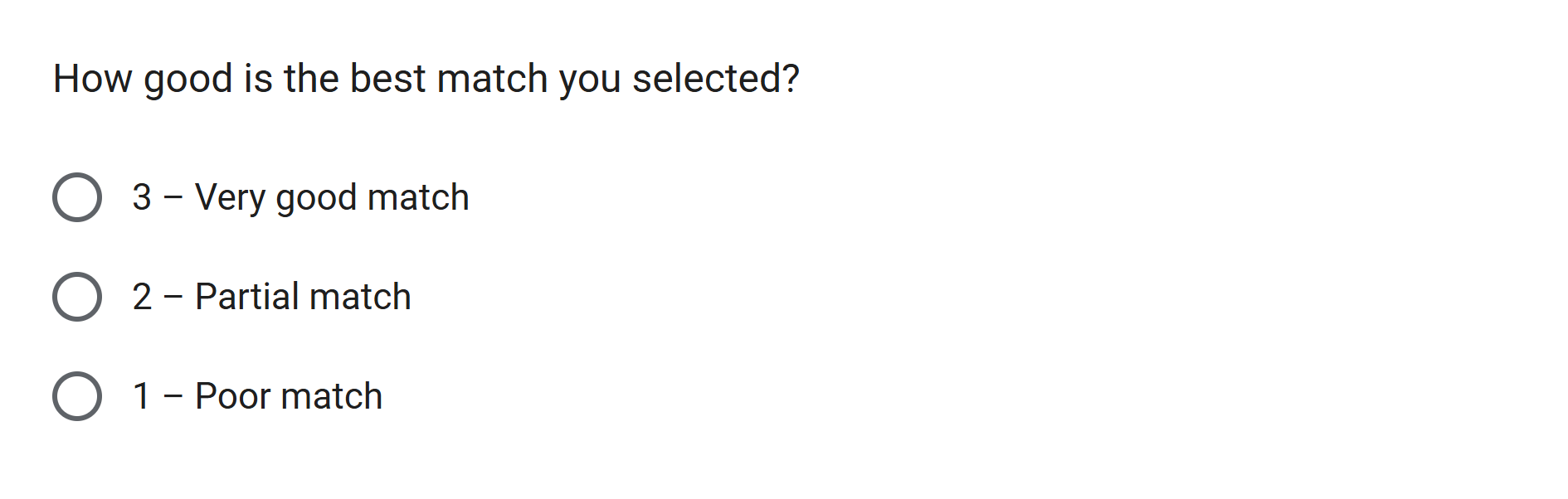}
\end{minipage}

\caption{
Example of the human-evaluation interface.
For each CAD case, participants were shown the ground-truth object and six
anonymized candidate reconstructions, each rendered from three common
viewpoints. Participants then selected the best, second-best, and third-best
matches and rated the quality of the selected best match on a three-level
scale.
}
\label{fig:human_eval_interface}
\end{figure*}

Figure~\ref{fig:human_eval_interface} shows an example of the evaluation
interface.

\FloatBarrier

Table~\ref{tab:human_eval_coverage} summarizes the response coverage. Across
all groups, 827 Rank-1 selections, 822 rankings complete through Rank~2, 806
complete Top-3 rankings, and 833 quality ratings were available. The complete
Top-3 analysis covers 443 distinct CAD cases. Five lower-rank responses that
repeated a candidate already selected at a higher rank were treated as
incomplete at the duplicated rank. Responses involving candidate labels for
which no valid private mapping was available were also excluded at the
affected ranks.

\begin{table}[t]
\centering
\caption{
Human-evaluation coverage by group. ``Complete Top-3'' is the number of
evaluator--case responses containing three valid, distinct, and mapped method
selections. Because most groups had two evaluators, this quantity can be up to
twice the number of cases assigned to the group.
}
\label{tab:human_eval_coverage}
\scriptsize
\setlength{\tabcolsep}{4.2pt}
\renewcommand{\arraystretch}{1.08}
\begin{tabular}{@{}lrrrr@{}}
\toprule
Group & Evaluators & Assigned cases & Complete Top-3 & Quality ratings \\
\midrule
01 & 2 & 29 & 52 & 56 \\
02 & 2 & 30 & 60 & 60 \\
03 & 2 & 30 & 43 & 59 \\
04 & 2 & 30 & 59 & 60 \\
05 & 2 & 30 & 60 & 60 \\
06 & 2 & 29 & 54 & 58 \\
07 & 2 & 30 & 59 & 60 \\
08 & 2 & 30 & 60 & 60 \\
09 & 2 & 30 & 60 & 60 \\
10 & 2 & 30 & 60 & 60 \\
11 & 2 & 30 & 60 & 60 \\
12 & 1 & 30 & 30 & 30 \\
13 & 1 & 30 & 29 & 30 \\
14 & 2 & 30 & 60 & 60 \\
15 & 2 & 30 & 60 & 60 \\
\midrule
\textbf{Total} & \textbf{28} & \textbf{448}
& \textbf{806} & \textbf{833} \\
\bottomrule
\end{tabular}
\end{table}

\subsection{Human-ranking analysis}
\label{app:human_eval_analysis}

Only responses containing three valid and distinct ranked methods were used in
the complete ranking analysis. For evaluator $e$, CAD case $c$, and method
$m$, we assign the human ranking score

\begin{equation}
\label{eq:human_ranking_score}
h_{c,e,m}
=
\begin{cases}
3, & \text{if method } m \text{ is ranked first},\\
2, & \text{if method } m \text{ is ranked second},\\
1, & \text{if method } m \text{ is ranked third},\\
0, & \text{otherwise}.
\end{cases}
\end{equation}

Similarly, the cumulative Top-$k$ indicator is

\begin{equation}
\label{eq:human_topk_indicator}
z^{(k)}_{c,e,m}
=
\mathbf{1}
\left[
m \text{ is included among the first } k \text{ selections}
\right].
\end{equation}

Because 13 groups had two evaluators and two groups had one evaluator, directly
pooling all evaluator responses would give greater weight to cases in
two-evaluator groups. We therefore first average the scores and Top-$k$
indicators over the available evaluators for each case:

\begin{equation}
\label{eq:human_case_average}
\overline{h}_{c,m}
=
\frac{1}{|E_c|}
\sum_{e\in E_c}h_{c,e,m},
\qquad
\overline{z}^{(k)}_{c,m}
=
\frac{1}{|E_c|}
\sum_{e\in E_c}z^{(k)}_{c,e,m},
\end{equation}

where $E_c$ is the set of evaluators who provided a complete Top-3 ranking for
case $c$. The reported method-level results are then obtained by averaging
these case-level values over the 443 evaluated cases. Confidence intervals are
computed using a non-parametric bootstrap over CAD cases.

\subsection{Method-ranking results}
\label{app:human_eval_results}

Table~\ref{tab:human_eval_exact_ranks} reports the distribution across exact
ranking positions. \methodname{} was selected first in 53.6\% of cases,
substantially more often than any competing method. It was selected second in
a further 29.3\% and third in 7.9\% of cases. CAD-Coder was less frequently
ranked first, but was the most frequently selected method at exactly Rank~2
and was also commonly placed third, resulting in a comparatively high Top-3
inclusion rate. In contrast, cadrille-image exhibited a more polarized
behavior: it was the strongest external method at Rank~1, but was less
frequently placed at Ranks~2 or 3.

\begin{table}[t]
\centering
\caption{
Case-weighted distribution of exact human ranking positions. Rank~2 and
Rank~3 denote selection at exactly that position rather than cumulative
Top-$k$ inclusion. The human score is defined in
Eq.~\ref{eq:human_ranking_score} and has a maximum value of 3.
Best values in each column are shown in bold.
}
\label{tab:human_eval_exact_ranks}
\scriptsize
\setlength{\tabcolsep}{4.0pt}
\renewcommand{\arraystretch}{1.10}
\resizebox{0.80\linewidth}{!}{%
\begin{tabular}{@{}lrrrr@{}}
\toprule
Method
& Rank~1 (\%)
& Rank~2 (\%)
& Rank~3 (\%)
& Human score $\uparrow$ \\
\midrule
Text-to-CadQuery
& 4.3 & 14.8 & \textbf{27.3} & 0.698 \\

CADFusion
& 6.8 & 10.9 & 21.1 & 0.633 \\

CAD-Coder
& 9.5 & \textbf{31.6} & 26.6 & 1.183 \\

cadrille-text
& 3.0 & 4.1 & 11.2 & 0.284 \\

cadrille-image
& 22.8 & 9.3 & 5.9 & 0.928 \\

\textbf{Ours}
& \textbf{53.6} & 29.3 & 7.9 & \textbf{2.274} \\
\bottomrule
\end{tabular}%
}
\end{table}

Table~\ref{tab:human_eval_topk_ci} reports cumulative Top-$k$ inclusion with
case-bootstrap confidence intervals. \methodname{} appears within the first
two selections in 83.0\% of cases and within the first three selections in
90.9\%. Its confidence intervals are clearly separated from those of the
strongest external methods for Top-1 and Top-2 inclusion.

\begin{table*}[t]
\centering
\caption{
Case-weighted cumulative Top-$k$ inclusion and human-ranking score.
Values in brackets are 95\% non-parametric bootstrap confidence intervals
obtained by resampling CAD cases. Best values are shown in bold.
}
\label{tab:human_eval_topk_ci}
\scriptsize
\setlength{\tabcolsep}{3.8pt}
\renewcommand{\arraystretch}{1.15}
\resizebox{\textwidth}{!}{%
\begin{tabular}{@{}lrrrr@{}}
\toprule
Method
& Top-1 (\%)
& Top-2 (\%)
& Top-3 (\%)
& Human score \\
\midrule
Text-to-CadQuery
& 4.3 [2.7, 6.1]
& 19.1 [15.8, 22.3]
& 46.4 [41.9, 50.7]
& 0.698 [0.621, 0.772] \\

CADFusion
& 6.8 [4.6, 9.0]
& 17.7 [14.4, 21.1]
& 38.8 [34.8, 42.9]
& 0.633 [0.551, 0.717] \\

CAD-Coder
& 9.5 [7.1, 12.1]
& 41.1 [36.7, 45.4]
& 67.7 [63.8, 71.8]
& 1.183 [1.095, 1.272] \\

cadrille-text
& 3.0 [1.7, 4.5]
& 7.1 [5.1, 9.3]
& 18.3 [15.0, 21.4]
& 0.284 [0.228, 0.343] \\

cadrille-image
& 22.8 [19.2, 26.6]
& 32.1 [27.7, 36.5]
& 37.9 [33.4, 42.4]
& 0.928 [0.810, 1.047] \\

\textbf{Ours}
& \textbf{53.6 [49.3, 57.9]}
& \textbf{83.0 [79.7, 86.1]}
& \textbf{90.9 [88.3, 93.3]}
& \textbf{2.274 [2.192, 2.359]} \\
\bottomrule
\end{tabular}%
}
\end{table*}

\subsection{Pairwise method preferences}
\label{app:human_pairwise_preferences}

To provide a direct comparison between methods, we also compute pairwise
preferences from each complete Top-3 ranking. For a pair of methods, a win is
recorded when one method is placed above the other. A method that appears in
the Top-3 is considered preferred to a method that is unranked. When both
methods are unranked, the comparison is recorded as a tie and excluded from
the preference-rate denominator.

Table~\ref{tab:ours_pairwise_human} reports comparisons between \methodname{}
and every external method. \methodname{} is preferred in at least 72.2\% of
decided comparisons against every competitor. The smallest margin is against
cadrille-image, while the largest is against cadrille-text. The supplementary
binomial tests are two-sided and adjusted across the five comparisons using
the Holm procedure. Because two evaluators assessed many of the same CAD
cases, the preference rates and win--loss counts are the primary descriptive
statistics.

\begin{table}[t]
\centering
\caption{
Pairwise human preferences for \methodname{} against each external method.
The preference rate is the fraction of decided comparisons won by
\methodname{}; cases in which both methods were unranked are shown separately.
The final column reports Holm-adjusted two-sided binomial $p$-values.
}
\label{tab:ours_pairwise_human}
\scriptsize
\setlength{\tabcolsep}{4.0pt}
\renewcommand{\arraystretch}{1.10}
\resizebox{\linewidth}{!}{%
\begin{tabular}{@{}lrrrrr@{}}
\toprule
Opponent
& Ours wins
& Ours losses
& Both unranked
& Preference (\%)
& Adjusted $p$ \\
\midrule
cadrille-image
& 564 & 217 & 25 & 72.2 & $2.17\times10^{-36}$ \\

CAD-Coder
& 653 & 134 & 19 & 83.0 & $2.14\times10^{-82}$ \\

CADFusion
& 676 & 100 & 30 & 87.1 & $2.33\times10^{-105}$ \\

Text-to-CadQuery
& 687 & 88 & 31 & 88.6 & $2.65\times10^{-115}$ \\

cadrille-text
& 706 & 55 & 45 & 92.8 & $2.85\times10^{-144}$ \\
\bottomrule
\end{tabular}%
}
\end{table}

\subsection{Quality of the selected best reconstruction}
\label{app:human_best_quality}

Across the 833 answered quality questions, the selected best reconstruction was
rated as a very good match in 560 judgments (67.2\%), a partial match in 184
judgments (22.1\%), and a poor match in 89 judgments (10.7\%). The overall
mean quality score was 2.565 out of 3, and the median was 3.

Table~\ref{tab:human_quality_by_method} reports the quality rating conditional
on the identity of the selected best method and on a valid mapping being
available for that selection. These values must be interpreted together with
the number of times a method was selected. For example, cadrille-image
received a very high conditional quality score when it was selected as best,
but it was selected substantially less frequently than \methodname{}. Thus,
this table describes the quality of the cases in which a method was preferred
and should not be interpreted as an unconditional method ranking.

\begin{table*}[t]
\centering
\caption{
Quality of the selected best reconstruction, grouped by the method chosen at
Rank~1. The analysis is conditional on a method having been selected as best,
a valid method mapping being available, and a quality rating being provided.
Percentages are computed within each method.
}
\label{tab:human_quality_by_method}
\scriptsize
\setlength{\tabcolsep}{3.8pt}
\renewcommand{\arraystretch}{1.10}
\resizebox{0.80\textwidth}{!}{%
\begin{tabular}{@{}lrrrrrr@{}}
\toprule
Selected method
& $N$
& Mean
& Median
& Poor (\%)
& Partial (\%)
& Very good (\%) \\
\midrule
Text-to-CadQuery
& 38 & 2.132 & 2 & 23.7 & 39.5 & 36.8 \\

CADFusion
& 54 & 2.815 & 3 & 3.7 & 11.1 & 85.2 \\

CAD-Coder
& 77 & 2.065 & 2 & 28.6 & 36.4 & 35.1 \\

cadrille-text
& 27 & 2.704 & 3 & 7.4 & 14.8 & 77.8 \\

cadrille-image
& 192 & 2.943 & 3 & 2.1 & 1.6 & 96.4 \\

\textbf{Ours}
& \textbf{438} & 2.489 & 3 & 11.2 & 28.8 & 60.0 \\
\bottomrule
\end{tabular}%
}
\end{table*}

\subsection{Inter-rater agreement}
\label{app:human_inter_rater}

Inter-rater agreement is computed only for the 13 groups with two completed
evaluations. Exact Rank-$r$ agreement measures whether both evaluators selected
the same method at the same ranking position. Cohen's $\kappa$ additionally
accounts for agreement expected from the marginal method-selection
frequencies.

Because exact agreement at an individual rank does not account for cases in
which the same methods are selected in a different order, we also compute
Top-$k$ set agreement. For evaluator selections $A_k$ and $B_k$, the Jaccard
overlap is

\begin{equation}
\label{eq:human_jaccard}
J_k(A_k,B_k)
=
\frac{|A_k\cap B_k|}{|A_k\cup B_k|}.
\end{equation}

Finally, each evaluator's ranking is converted to a six-method score vector
using Eq.~\ref{eq:human_ranking_score}, and Spearman and Kendall correlations
are computed between the two vectors for each CAD case.

Table~\ref{tab:human_agreement_overall} summarizes the pooled agreement.
Exact agreement is highest at Rank~1, where both evaluators selected the same
best method in 84.1\% of paired judgments. Rank~1 Cohen's $\kappa$ is 0.755.
Although exact agreement decreases for lower ranking positions, the mean
Top-2 and Top-3 Jaccard overlaps remain high at 0.825 and 0.819,
respectively. The mean Spearman correlation between complete six-method score
vectors is 0.846. Agreement on the quality rating is also high, with 82.4\%
exact agreement and quadratic weighted $\kappa=0.808$.

\begin{table*}[t]
\centering
\caption{
Overall inter-rater agreement across the 13 groups with two evaluators.
Rank agreement compares exact ranking positions, whereas Top-$k$ agreement
compares unordered sets of selected methods. The list-level coefficients are
computed between the full six-method ranking-score vectors.
}
\label{tab:human_agreement_overall}
\scriptsize
\setlength{\tabcolsep}{4.0pt}
\renewcommand{\arraystretch}{1.12}
\resizebox{0.80\textwidth}{!}{%
\begin{tabular}{@{}llrr@{}}
\toprule
Category & Measure & Value & $N$ \\
\midrule
Rank~1
& Exact agreement
& 0.841
& 383 \\

& Cohen's $\kappa$
& 0.755
& 383 \\
\addlinespace

Rank~2
& Exact agreement
& 0.654
& 379 \\

& Cohen's $\kappa$
& 0.551
& 379 \\
\addlinespace

Rank~3
& Exact agreement
& 0.533
& 364 \\

& Cohen's $\kappa$
& 0.406
& 364 \\
\addlinespace

Top-1 set
& Mean Jaccard / exact set agreement
& 0.841 / 0.841
& 383 \\

Top-2 set
& Mean Jaccard / exact set agreement
& 0.825 / 0.741
& 378 \\

Top-3 set
& Mean Jaccard / exact set agreement
& 0.819 / 0.647
& 363 \\
\addlinespace

Full ranking
& Mean / median Spearman $\rho$
& 0.846 / 0.935
& 363 \\

& Mean Kendall $\tau_b$
& 0.799
& 363 \\
\addlinespace

Quality rating
& Exact agreement
& 0.824
& 386 \\

& Mean absolute error
& 0.176
& 386 \\

& Spearman $\rho$
& 0.824
& 386 \\

& Linear weighted $\kappa$
& 0.719
& 386 \\

& Quadratic weighted $\kappa$
& 0.808
& 386 \\
\bottomrule
\end{tabular}%
}
\end{table*}

Table~\ref{tab:human_agreement_groups} reports selected agreement measures for
each paired group. Rank~1 exact agreement ranges from 66.7\% to 93.3\%.
Despite group-level variation, every paired group exhibits a positive mean
ranked-list Spearman correlation, and most groups show strong agreement.

\begin{table*}[t]
\centering
\caption{
Inter-rater agreement by paired evaluation group. $N$ is the number of cases
available to both evaluators. QWK denotes quadratic weighted $\kappa$ for the
three-level quality rating.
}
\label{tab:human_agreement_groups}
\scriptsize
\setlength{\tabcolsep}{3.8pt}
\renewcommand{\arraystretch}{1.08}
\resizebox{\textwidth}{!}{%
\begin{tabular}{@{}lrrrrrrr@{}}
\toprule
Group
& $N$
& Rank-1 exact
& Rank-1 $\kappa$
& Top-2 Jaccard
& Top-3 Jaccard
& List $\rho$
& Quality QWK \\
\midrule
01 & 28 & 0.923 & 0.906 & 0.821 & 0.846 & 0.873 & 0.519 \\
02 & 30 & 0.900 & 0.852 & 0.822 & 0.773 & 0.822 & 0.944 \\
03 & 30 & 0.828 & 0.703 & 0.806 & 0.846 & 0.896 & 0.682 \\
04 & 30 & 0.867 & 0.772 & 0.889 & 0.869 & 0.900 & 0.792 \\
05 & 30 & 0.933 & 0.872 & 0.867 & 0.867 & 0.910 & 0.777 \\
06 & 29 & 0.821 & 0.682 & 0.845 & 0.815 & 0.819 & 0.736 \\
07 & 30 & 0.867 & 0.792 & 0.911 & 0.845 & 0.893 & 0.837 \\
08 & 30 & 0.767 & 0.647 & 0.756 & 0.783 & 0.815 & 0.800 \\
09 & 30 & 0.833 & 0.732 & 0.789 & 0.850 & 0.867 & 0.783 \\
10 & 30 & 0.867 & 0.785 & 0.800 & 0.817 & 0.839 & 0.853 \\
11 & 30 & 0.833 & 0.620 & 0.889 & 0.833 & 0.867 & 0.926 \\
14 & 30 & 0.667 & 0.526 & 0.722 & 0.680 & 0.682 & 0.721 \\
15 & 30 & 0.833 & 0.739 & 0.800 & 0.840 & 0.849 & 0.899 \\
\bottomrule
\end{tabular}%
}
\end{table*}

\subsection{Alignment between automatic metrics and human judgments}
\label{app:human_metric_alignment}

We evaluate whether the quantitative metrics used in the paper rank candidate
reconstructions consistently with the human evaluators. The candidate-level
human target is the mean score from Eq.~\ref{eq:human_ranking_score}, averaged
over the available evaluators for the corresponding case.

For every lower-is-better metric, such as Chamfer distance or dimensional
error, the metric is multiplied by $-1$ before computing correlations. Thus, a
positive coefficient always indicates that a better automatic score is
associated with a better human ranking.

A pooled correlation across all methods and CAD cases can be influenced by
differences in case difficulty and by systematic differences between methods.
We therefore use the mean within-case Spearman correlation as the primary
statistic. For each CAD case, Spearman correlation is computed between the
automatic metric and human scores across the six candidate methods. These
case-level correlations are then averaged across cases. The confidence
interval is obtained by bootstrapping CAD cases.

We additionally report pooled Spearman correlation and pairwise ranking
accuracy. Pairwise accuracy is the proportion of non-tied method pairs for
which the automatic metric and the human score identify the same preferred
candidate.

Automatic geometry and visual metrics were available for 2445 of the 2658
candidate--case records, corresponding to 92.0\% coverage. The within-case
analysis contains up to 440 cases for which sufficient finite and non-constant
metric values were available.

Table~\ref{tab:metric_human_alignment} reports the strongest metric variants
together with the compact metrics emphasized in the main paper. Multiview
DINO-based similarities show the strongest alignment with human judgments.
The centered-and-scaled DINO patch-Chamfer similarity reaches a mean
within-case Spearman correlation of 0.735 and a human pairwise accuracy of
87.9\%. The centered-and-scaled DINO patch-correlation and DINO-CLS
similarities reach $\rho=0.719$ and $\rho=0.718$, respectively.

Among the metrics used in the compact main benchmark, PCA-aligned DINO-CLS
reaches $\rho=0.678$, bounding-box error reaches $\rho=0.624$, PCA-Chamfer
reaches $\rho=0.598$, raw Chamfer reaches $\rho=0.535$, and
F-score@0.05 reaches $\rho=0.535$. The unrounded value for raw Chamfer is
marginally higher than that for F-score@0.05. These results indicate that the
principal automatic metrics all provide meaningful signals of human-perceived
quality, while the rendered-view DINO metrics correspond most closely to
visual human judgments.

\begin{table*}[t]
\centering
\caption{
Alignment between automatic metrics and human rankings. Error metrics are
sign-reversed before correlation so that larger oriented values always denote
better performance. ``Within-case $\rho$'' is the mean Spearman correlation
computed separately across the methods for each CAD case. Pairwise accuracy is
the fraction of method pairs for which the metric and human judgment agree.
}
\label{tab:metric_human_alignment}
\scriptsize
\setlength{\tabcolsep}{3.8pt}
\renewcommand{\arraystretch}{1.10}
\begin{tabularx}{\textwidth}{@{}Xrrrr@{}}
\toprule
Metric
& Within-case $\rho$
& 95\% CI
& Pooled $\rho$
& Pairwise acc. \\
\midrule
DINO patch-Chamfer, centered and scaled
& \textbf{0.735}
& [0.705, 0.763]
& 0.648
& \textbf{0.879} \\

DINO patch correlation, centered and scaled
& 0.719
& [0.692, 0.745]
& \textbf{0.658}
& 0.867 \\

DINO-CLS, centered and scaled
& 0.718
& [0.687, 0.747]
& 0.625
& 0.871 \\

DINO patch-Chamfer, PCA rotation
& 0.684
& [0.653, 0.714]
& 0.601
& 0.849 \\

DINO patch correlation, PCA rotation
& 0.682
& [0.652, 0.713]
& 0.609
& 0.845 \\

DINO-CLS, PCA rotation
& 0.678
& [0.648, 0.708]
& 0.605
& 0.847 \\

DINO patch correlation, PCA reflection
& 0.673
& [0.643, 0.704]
& 0.597
& 0.837 \\

DINO patch-Chamfer, PCA reflection
& 0.667
& [0.637, 0.696]
& 0.587
& 0.833 \\

DINO-CLS, PCA reflection
& 0.656
& [0.625, 0.686]
& 0.589
& 0.831 \\

Bounding-box relative error
& 0.624
& [0.592, 0.655]
& 0.573
& 0.813 \\

PCA-reflection Chamfer
& 0.599
& [0.566, 0.631]
& 0.550
& 0.793 \\

PCA-rotation Chamfer
& 0.598
& [0.564, 0.629]
& 0.549
& 0.792 \\

Volume relative error
& 0.596
& [0.564, 0.626]
& 0.541
& 0.796 \\

Surface-area relative error
& 0.572
& [0.538, 0.605]
& 0.545
& 0.787 \\

Raw Chamfer
& 0.535
& [0.500, 0.570]
& 0.531
& 0.769 \\

F-score@0.05, PCA rotation
& 0.535
& [0.501, 0.569]
& 0.509
& 0.762 \\
\bottomrule
\end{tabularx}
\end{table*}

Overall, the human study supports the automatic benchmark results:
\methodname{} is selected as the best reconstruction substantially more often
than every competing method, remains within the Top-3 in more than 90\% of
evaluated cases, and achieves a large pairwise preference advantage against
all external systems. The strong inter-rater agreement indicates that these
preferences are not driven by isolated evaluator behavior. Finally, the
metric-correlation analysis confirms that the automatic geometric and
rendered-view metrics used throughout the paper are meaningfully associated
with human-perceived reconstruction quality.

\section{Ablation studies}
\label{app:ablation_studies}

\subsection{Auxiliary depth-loss weight}
\label{app:ablation_depth_loss_weight}

Table~\ref{tab:app_ablation_depth_loss_weight} compares nonzero auxiliary depth-loss weights. All runs are evaluated on 5000 validation samples. The default setting, $\lambda_{\mathrm{depth}}=0.03$, obtains the best results among the tested weights, with a median Chamfer distance of $0.0158$, PCA-Chamfer of $0.0043$, F-score@0.05 of $0.6613$, and DINO-CLS similarity of $0.8778$. Reducing the weight to $\lambda_{\mathrm{depth}}=0.003$ weakens the effect of the auxiliary task and gives worse geometric and rendered-view metrics. Increasing the weight to $\lambda_{\mathrm{depth}}=0.3$ also degrades performance, suggesting that excessive emphasis on depth prediction can interfere with the main CadQuery-generation objective. Overall, the results indicate that the auxiliary depth objective is most useful when applied with a moderate weight, so that it regularizes the visual representation without dominating the language-modeling loss.

\begin{table}[t]
\centering
\caption{Auxiliary depth-loss weight ablation. All settings use auxiliary depth supervision with different nonzero loss weights. Chamfer and PCA-Chamfer values are medians; F-score@0.05 and DINO-CLS are aggregate means.}
\label{tab:app_ablation_depth_loss_weight}
\scriptsize
\setlength{\tabcolsep}{4pt}
\renewcommand{\arraystretch}{1.12}
\begin{tabular}{@{}l r r r r r r@{}}
\toprule
Setting & N & Exec. $\uparrow$ & Chamfer $\downarrow$ & PCA-Chamfer $\downarrow$ & F@0.05 $\uparrow$ & DINO $\uparrow$ \\
\midrule
Depth $\lambda=0.003$ & 5000 & 95.5 & 0.0198 & 0.0056 & 0.6423 & 0.8679 \\
\textbf{Ours} ($\lambda=0.03$) & 5000 & \textbf{95.7} & \textbf{0.0158} & \textbf{0.0043} & \textbf{0.6613} & \textbf{0.8778} \\
Depth $\lambda=0.3$ & 5000 & 95.6 & 0.0221 & 0.0057 & 0.6402 & 0.8681 \\
\bottomrule
\end{tabular}
\end{table}

\subsection{Depth-head resolution}
\label{app:ablation_depth_resolution}

Table~\ref{tab:app_ablation_depth_map_predictor_size} compares different auxiliary depth-head resolutions. The $16\times16$ depth head obtains the best median Chamfer distance, $0.0158$, compared with $0.0219$ for the $8\times8$ head and $0.0202$ for the $32\times32$ head. It also achieves the best F-score@0.05 and DINO-CLS similarity among the tested depth-head sizes. The $32\times32$ variant has lower execution and export success and larger mean errors, suggesting that increasing the auxiliary depth resolution does not automatically improve CAD generation. We therefore use the $16\times16$ depth head as the default configuration.

\begin{table}[t]
\centering
\caption{Depth-head resolution ablation. Chamfer and PCA-Chamfer values are medians; F-score@0.05 and DINO-CLS are aggregate means.}
\label{tab:app_ablation_depth_map_predictor_size}
\scriptsize
\setlength{\tabcolsep}{4pt}
\renewcommand{\arraystretch}{1.12}
\begin{tabular}{@{}l r r r r r r@{}}
\toprule
Depth head & Exec. $\uparrow$ & Export $\uparrow$ & Chamfer $\downarrow$ & PCA-Chamfer $\downarrow$ & F@0.05 $\uparrow$ & DINO $\uparrow$ \\
\midrule
$8\times8$ & \textbf{96.5} & \textbf{96.5} & 0.0219 & 0.0058 & 0.6395 & 0.8672 \\
$16\times16$ & 95.7 & 95.7 & \textbf{0.0158} & \textbf{0.0043} & \textbf{0.6613} & \textbf{0.8778} \\
$32\times32$ & 94.4 & 94.3 & 0.0202 & 0.0058 & 0.6370 & 0.8631 \\
\bottomrule
\end{tabular}
\end{table}

\subsection{Depth-prediction branch design}
\label{app:ablation_depth_branch}

Table~\ref{tab:app_ablation_prefusion_postfusion_depth_arch} compares different auxiliary depth-prediction locations and decoder designs. We consider three decoder types. The pooled MLP decoder first mean-pools the per-view visual tokens and maps the resulting vector directly to a $16\times16$ depth map. The token-CNN decoder preserves more spatial structure by removing the class token when present, reshaping the remaining patch tokens into a square grid, and decoding the grid with a small convolutional network. The Transformer-CNN decoder further adds token self-attention before the grid-based CNN decoder, allowing patch tokens to interact before depth prediction. For each decoder, we compare attaching the auxiliary branch before or after the text-conditioned visual fusion module.

The default pooled MLP16 pre-fusion model obtains the best raw median Chamfer distance, $0.0158$, while the Transformer-CNN16 post-fusion decoder obtains slightly stronger PCA-Chamfer, F-score@0.05, DINO-CLS, and inference time. However, the Transformer-CNN variant is a heavier auxiliary decoder and does not improve the raw Chamfer distance over the default. The token-CNN decoder also does not improve over the pooled MLP16 pre-fusion model. We therefore use the pooled MLP16 pre-fusion depth head as the default because it gives the best raw geometric accuracy while keeping the auxiliary branch simple.

\begin{table}[t]
\centering
\caption{Ablation of auxiliary depth-prediction location and decoder design. Execution and export are percentages. Chamfer and PCA-Chamfer values are medians; F-score@0.05, DINO-CLS, and inference time are aggregate means.}
\label{tab:app_ablation_prefusion_postfusion_depth_arch}
\scriptsize
\setlength{\tabcolsep}{3.5pt}
\renewcommand{\arraystretch}{1.12}
\begin{tabular}{@{}l r r r r r r r@{}}
\toprule
Depth branch & Exec. $\uparrow$ & Export $\uparrow$ & Chamfer $\downarrow$ & PCA-Chamfer $\downarrow$ & F@0.05 $\uparrow$ & DINO $\uparrow$ & Time $\downarrow$ \\
\midrule
Pooled MLP16 post-fusion & 96.7 & 96.7 & 0.0197 & 0.0049 & 0.6502 & 0.8745 & 2.70 \\
Pooled MLP16 pre-fusion & 95.7 & 95.7 & \textbf{0.0158} & 0.0043 & 0.6613 & 0.8778 & 2.76 \\
Transformer-CNN16 post-fusion & 96.9 & 96.9 & 0.0167 & \textbf{0.0041} & \textbf{0.6706} & \textbf{0.8807} & \textbf{2.57} \\
Transformer-CNN16 pre-fusion & 95.5 & 95.5 & 0.0197 & 0.0059 & 0.6405 & 0.8708 & 2.98 \\
Token-CNN16 post-fusion & 95.9 & 95.9 & 0.0204 & 0.0053 & 0.6443 & 0.8746 & 2.87 \\
Token-CNN16 pre-fusion & \textbf{97.0} & \textbf{96.9} & 0.0183 & 0.0045 & 0.6606 & 0.8773 & 2.67 \\
\bottomrule
\end{tabular}
\end{table}

\subsection{Text-drop robustness}
\label{app:ablation_text_drop}

Table~\ref{tab:app_ablation_text_drop} reports the text-drop ablation. Increasing the text-drop probability improves the visual geometry metrics in this set of experiments: median Chamfer decreases from $0.0645$ at $0\%$ text drop to $0.0401$ at $80\%$ text drop, while F-score@0.05 increases from $0.4041$ to $0.5258$. This suggests that text dropping encourages the model to rely more strongly on visual evidence. However, these runs use the simpler visual-concatenation architecture rather than the full text-conditioned fusion model, so we use them as a robustness diagnostic rather than as the final model selection criterion. More systematic use of text dropping, including its interaction with text-conditioned fusion and auxiliary geometric supervision, is an interesting direction for future work.

\begin{table}[t]
\centering
\caption{Text-drop ablation. Execution and export are percentages. Chamfer and PCA-Chamfer values are medians; F-score@0.05, DINO-CLS, and inference time are aggregate means.}
\label{tab:app_ablation_text_drop}
\scriptsize
\setlength{\tabcolsep}{4pt}
\renewcommand{\arraystretch}{1.12}
\begin{tabular}{@{}l r r r r r r r@{}}
\toprule
Setting & Exec. $\uparrow$ & Export $\uparrow$ & Chamfer $\downarrow$ & PCA-Chamfer $\downarrow$ & F@0.05 $\uparrow$ & DINO $\uparrow$ & Time $\downarrow$ \\
\midrule
Text-drop 0\% & \textbf{97.3} & \textbf{97.3} & 0.0645 & 0.0406 & 0.4041 & 0.7581 & \textbf{1.68} \\
Text-drop 25\% & 97.2 & 97.2 & 0.0496 & 0.0244 & 0.4661 & 0.8155 & 2.55 \\
Text-drop 50\% & 97.0 & 97.0 & 0.0479 & 0.0175 & 0.5107 & 0.8308 & 2.56 \\
Text-drop 80\% & 97.2 & 97.2 & \textbf{0.0401} & \textbf{0.0147} & \textbf{0.5258} & \textbf{0.8375} & 2.74 \\
\bottomrule
\end{tabular}
\end{table}

\subsection{Vision encoder choice}
\label{app:ablation_vision_encoder}

Table~\ref{tab:app_ablation_vision_encoder_basic} compares CLIP, DINOv2-reg, and SigLIP2 under the simpler visual-concatenation setting. DINOv2-reg gives the best median Chamfer distance, $0.0253$, and the best F-score@0.05, $0.5997$, among these basic variants. SigLIP2 has the highest execution and export success, but its geometric metrics are weaker. CLIP is not the strongest encoder in the simple-concatenation setting, but it becomes the strongest option once combined with the full text-conditioned fusion and depth-supervised architecture, as shown in Table~\ref{tab:app_ablation_vision_encoder_full}.

\begin{table}[t]
\centering
\caption{Vision encoder ablation under simple visual concatenation. Execution and export are percentages. Chamfer and PCA-Chamfer values are medians; F-score@0.05, DINO-CLS, and inference time are aggregate means.}
\label{tab:app_ablation_vision_encoder_basic}
\scriptsize
\setlength{\tabcolsep}{4pt}
\renewcommand{\arraystretch}{1.12}
\begin{tabular}{@{}l r r r r r r r@{}}
\toprule
Encoder & Exec. $\uparrow$ & Export $\uparrow$ & Chamfer $\downarrow$ & PCA-Chamfer $\downarrow$ & F@0.05 $\uparrow$ & DINO $\uparrow$ & Time $\downarrow$ \\
\midrule
DINOv2-reg & 95.9 & 95.9 & \textbf{0.0253} & \textbf{0.0085} & \textbf{0.5997} & \textbf{0.8669} & 2.73 \\
SigLIP2 & \textbf{98.0} & \textbf{98.0} & 0.0476 & 0.0175 & 0.4967 & 0.8333 & \textbf{2.39} \\
CLIP & 96.1 & 96.1 & 0.0506 & 0.0188 & 0.5083 & 0.8296 & 2.96 \\
\bottomrule
\end{tabular}
\end{table}

Table~\ref{tab:app_ablation_vision_encoder_full} compares the full architecture using CLIP against a DINOv2-reg full variant. In the full text-conditioned fusion setting, the CLIP-based model performs better across the main geometry metrics, reducing median Chamfer from $0.0302$ to $0.0158$ and increasing F-score@0.05 from $0.5721$ to $0.6613$. It also improves DINO-CLS similarity and bounding-box error. We therefore use CLIP as the default visual encoder in the final model.

\begin{table}[t]
\centering
\caption{Vision encoder ablation in the full architecture. Execution and export are percentages. Chamfer and PCA-Chamfer values are medians; F-score@0.05, DINO-CLS, and inference time are aggregate means.}
\label{tab:app_ablation_vision_encoder_full}
\scriptsize
\setlength{\tabcolsep}{4pt}
\renewcommand{\arraystretch}{1.12}
\begin{tabular}{@{}l r r r r r r r@{}}
\toprule
Encoder & Exec. $\uparrow$ & Export $\uparrow$ & Chamfer $\downarrow$ & PCA-Chamfer $\downarrow$ & F@0.05 $\uparrow$ & DINO $\uparrow$ & Time $\downarrow$ \\
\midrule
DINOv2-reg + full & 94.8 & 94.8 & 0.0302 & 0.0112 & 0.5721 & 0.8621 & \textbf{2.43} \\
CLIP + full & \textbf{95.7} & \textbf{95.7} & \textbf{0.0158} & \textbf{0.0043} & \textbf{0.6613} & \textbf{0.8778} & 2.76 \\
\bottomrule
\end{tabular}
\end{table}

\section{Robustness and uncertainty analysis}
\label{app:robustness_uncertainty}

\subsection{Random-text robustness}
\label{app:random_text_robustness}

Table~\ref{tab:app-random-text-aggregate} reports the aggregate random-text evaluation across all text variants. This evaluation is performed on 1000 validation samples in total. For each sample, we randomly select one of the available Text2CAD textual-description levels: abstract shape descriptions (L0), beginner-level simplified descriptions (L1), intermediate geometric descriptions (L2), or expert-level detailed geometric instructions with relative values (L3). The multimodal variants remain substantially stronger than the external baselines in geometric and perceptual metrics. The two-view model obtains the best PCA-aligned median Chamfer distance, F-score@0.05, and DINO-CLS similarity among the multimodal variants. Text-to-CadQuery remains the fastest method, but its execution rate drops substantially in this setting. CAD-Coder remains robust in execution, but its geometric scores are weaker than those of the multimodal variants.

\begin{table}[t]
\centering
\caption{Aggregate random-text robustness evaluation across all text variants. Execution is reported as a percentage. Chamfer and PCA-Chamfer values are medians; F-score@0.05 and DINO-CLS are aggregate means.}
\label{tab:app-random-text-aggregate}
\scriptsize
\setlength{\tabcolsep}{4pt}
\renewcommand{\arraystretch}{1.12}
\resizebox{\linewidth}{!}{
\begin{tabular}{@{}l l r r r r r r@{}}
\toprule
Method & Input & N & Exec. $\uparrow$ & Chamfer $\downarrow$ & PCA-Chamfer $\downarrow$ & F@0.05 $\uparrow$ & DINO $\uparrow$ \\
\midrule
Ours / 1 view & Text + 1 view & 587 & 97.1 & \textbf{0.0035} & 0.0047 & 0.6681 & 0.8722 \\
Ours / 2 views & Text + 2 views & 587 & 95.9 & 0.0040 & \textbf{0.0029} & \textbf{0.6958} & \textbf{0.8790} \\
Ours / 3 views & Text + 3 views & 587 & 97.4 & 0.0086 & 0.0046 & 0.6425 & 0.8730 \\
Text-to-CadQuery & Text & 973 & 34.7 & 0.0748 & 0.0747 & 0.3249 & 0.7289 \\
CAD-Coder & Image & 427 & \textbf{99.3} & 0.1813 & 0.0476 & 0.3453 & 0.7607 \\
CADFusion & Text & 784 & 86.7 & 0.3737 & 0.1127 & 0.1527 & 0.6729 \\
cadrille-text & Text & 787 & 95.6 & 8588.6492 & 0.2692 & 0.1866 & 0.5439 \\
cadrille-img & Image & 776 & 71.9 & 9438.2713 & 0.1782 & 0.1298 & 0.5239 \\
\bottomrule
\end{tabular}
}
\end{table}

Table~\ref{tab:app-random-text-variant-summary} summarizes the random-text results by text variant. To keep the table compact, we report the two-view multimodal model and the best external score for each metric. The multimodal model is consistently stronger on Chamfer and F-score across the abstract, beginner, intermediate, and expert variants. For the expert prompts, Text-to-CadQuery achieves a slightly higher DINO-CLS score, but the two-view multimodal model still has substantially lower Chamfer distance.

\begin{table}[t]
\centering
\caption{Compact random-text breakdown by text variant. The table compares the two-view multimodal model against the best external value for each metric. Chamfer values are medians; F-score@0.05 and DINO-CLS are aggregate means.}
\label{tab:app-random-text-variant-summary}
\scriptsize
\setlength{\tabcolsep}{4pt}
\renewcommand{\arraystretch}{1.12}
\resizebox{\linewidth}{!}{
\begin{tabular}{@{}l r r r r r r@{}}
\toprule
Variant & Ours Chamfer $\downarrow$ & Best ext. Chamfer $\downarrow$ & Ours F@0.05 $\uparrow$ & Best ext. F@0.05 $\uparrow$ & Ours DINO $\uparrow$ & Best ext. DINO $\uparrow$ \\
\midrule
Abstract & \textbf{0.0097} & 0.1287 & \textbf{0.7043} & 0.3228 & \textbf{0.8953} & 0.7560 \\
Beginner & \textbf{0.0065} & 0.0866 & \textbf{0.6855} & 0.3897 & \textbf{0.8661} & 0.7632 \\
Intermediate & \textbf{0.0141} & 0.0965 & \textbf{0.6806} & 0.3596 & \textbf{0.8728} & 0.7651 \\
Expert & \textbf{0.0001} & 0.0204 & \textbf{0.7125} & 0.6868 & 0.8836 & \textbf{0.8971} \\
\bottomrule
\end{tabular}
}
\end{table}

\subsection{Bootstrap confidence intervals}
\label{app:bootstrap_confidence_intervals}

Table~\ref{tab:app-bootstrap-ci} reports bootstrap confidence intervals for selected mean metrics on the realistic-rendering benchmark. The full model has clearly higher F-score@0.05 and DINO-CLS similarity than the compared baselines. Mean Chamfer intervals are wider because a small number of geometric failures can produce very large errors. This motivates the use of median Chamfer as the primary geometric summary in the main paper, while mean-based uncertainty is reported here for completeness.

\begin{table}[t]
\centering
\caption{Bootstrap confidence intervals for selected mean metrics on the realistic-rendering benchmark. Each entry reports the mean with a 95\% confidence interval.}
\label{tab:app-bootstrap-ci}
\scriptsize
\setlength{\tabcolsep}{4pt}
\renewcommand{\arraystretch}{1.12}
\resizebox{\linewidth}{!}{
\begin{tabular}{@{}l l l l@{}}
\toprule
Method & Chamfer mean $\downarrow$ & F@0.05 mean $\uparrow$ & DINO-CLS mean $\uparrow$ \\
\midrule
Ours & 0.1545 [0.1435, 0.1654] & 0.6613 [0.6513, 0.6709] & 0.8778 [0.8741, 0.8813] \\
Qwen-only & 0.1910 [0.1816, 0.2009] & 0.2479 [0.2396, 0.2556] & 0.7682 [0.7637, 0.7728] \\
Text-to-CadQuery & 0.5297 [0.4806, 0.5826] & 0.1978 [0.1913, 0.2051] & 0.6849 [0.6799, 0.6899] \\
CADFusion & 0.5749 [0.5365, 0.6317] & 0.1639 [0.1591, 0.1691] & 0.6844 [0.6794, 0.6891] \\
CAD-Coder & 0.2962 [0.2852, 0.3094] & 0.3405 [0.3323, 0.3491] & 0.7550 [0.7508, 0.7595] \\
cadrille-img & 9756 [9648, 9864] & 0.1218 [0.1186, 0.1253] & 0.5239 [0.5198, 0.5280] \\
\bottomrule
\end{tabular}
}
\end{table}

\section{Cadrille input-diagnostic experiments}
\label{app:cadrille_input_diagnostics}

To further separate the effect of input modality from the effect of the generative model, we perform an additional diagnostic comparison against Cadrille under several increasingly informative input settings. These experiments are not intended as a replacement for the main realistic-rendering benchmark in Table~\ref{tab:main_results_realistic}; rather, they test whether Cadrille improves when given more favourable inputs, and whether the proposed model remains competitive when evaluated under the same Cadrille-style visual input regime.

We consider three additional Cadrille settings. First, we evaluate Cadrille from the most detailed available textual description, denoted \emph{expert text}, rather than the shorter text used in the main comparison. Second, we evaluate Cadrille from images rendered from the ground-truth STEP geometry using the Cadrille-style rendering pipeline. This controls for the possibility that Cadrille is disadvantaged by our realistic-rendering images. Third, we evaluate Cadrille from a point-cloud input extracted from the ground-truth STEP file. This is an oracle-style input, since it directly exposes 3D geometric information derived from the target shape. Finally, we evaluate our MLP16 pre-fusion model using the same expert text and two Cadrille-style views rendered from the ground-truth STEP mesh. This last experiment is also diagnostic: the model architecture and checkpoint are unchanged, but the visual inputs are replaced by Cadrille-style GT-mesh renderings.

\begin{figure}[t]
\centering
\includegraphics[width=\linewidth]{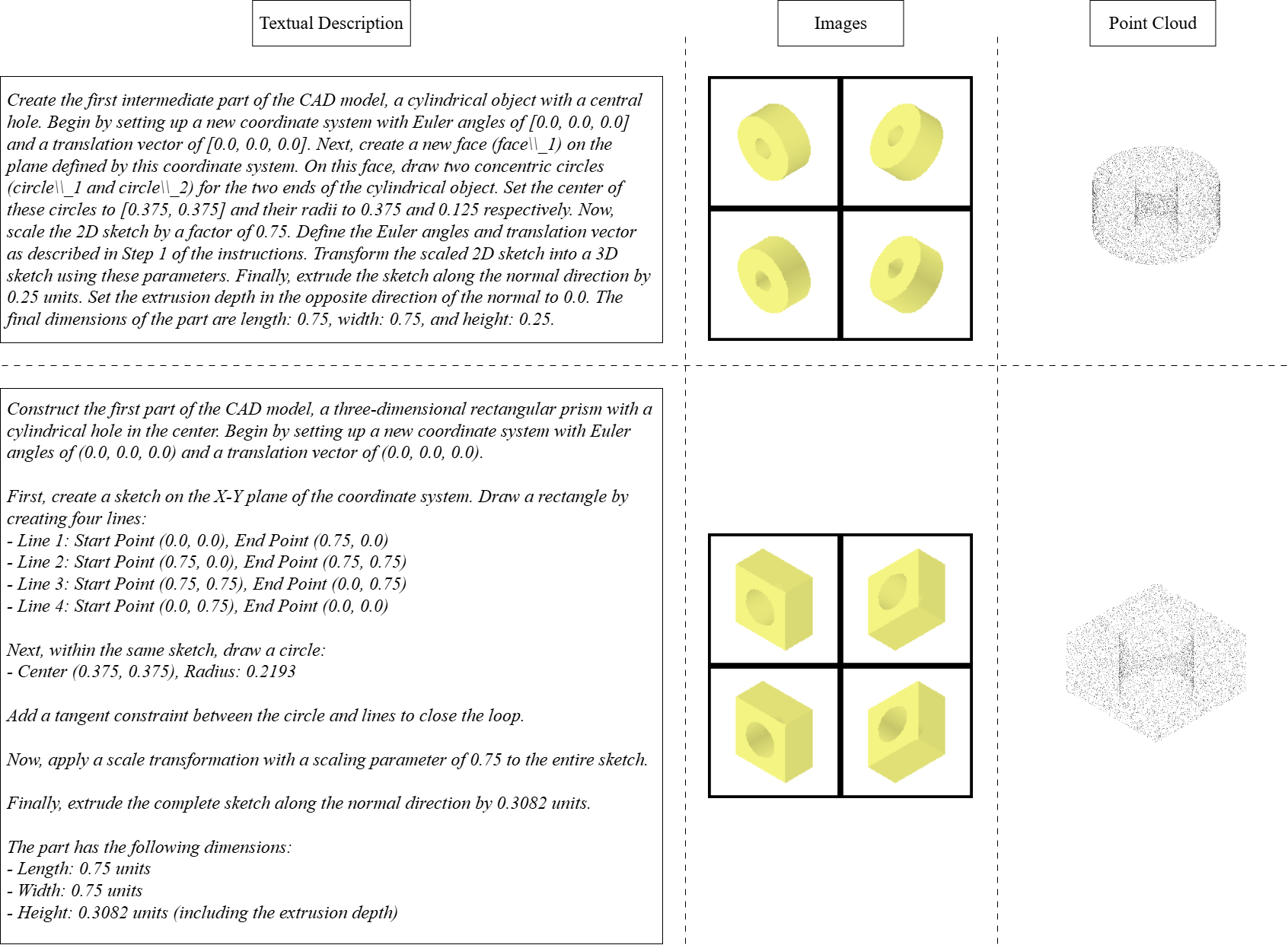}
\caption{
Examples of the diagnostic inputs used for the additional Cadrille experiments.
For two validation instances, the figure shows the expert-level textual description, four Cadrille-style images rendered from the ground-truth STEP geometry, and the corresponding point-cloud input extracted from the same ground-truth geometry.
These inputs are used only for the Cadrille input-diagnostic experiments and are not part of the main realistic-rendering benchmark.
}
\label{fig:cadrille_dataset_examples}
\end{figure}

Figure~\ref{fig:cadrille_dataset_examples} illustrates the diagnostic inputs used in these experiments for two representative validation examples. For each example, we show the detailed expert-level textual description, four Cadrille-style views rendered from the ground-truth STEP geometry, and the corresponding point-cloud input sampled from the same ground-truth geometry. These visualizations make clear that the diagnostic settings provide Cadrille with substantially cleaner or more informative inputs than the realistic RGB renderings used in the main benchmark.

Table~\ref{tab:app_cadrille_input_diagnostics} reports the results. The additional Cadrille settings confirm that Cadrille benefits from more informative inputs. In particular, expert text substantially improves Cadrille's normalized shape and rendered-view metrics compared with the abstract-text Cadrille baseline in the main benchmark: PCA-Chamfer improves from 0.3921 to 0.0359, F@0.05 improves from 0.0311 to 0.2220, and DINO similarity improves from 0.4357 to 0.7918. Similarly, replacing the rendered-image input with Cadrille-style images rendered from the ground-truth mesh improves Cadrille-image relative to its standard rendered-image input, increasing execution rate from 71.6\% to 99.4\%, reducing PCA-Chamfer from 0.1860 to 0.1139, and improving DINO similarity from 0.5364 to 0.6260. Thus, the diagnostic settings behave as expected: more detailed text and cleaner Cadrille-style visual inputs both help Cadrille.

However, even under these more favourable conditions, Cadrille remains far below our model evaluated with expert text and Cadrille-style GT-mesh views on absolute CAD fidelity. Our model obtains orders-of-magnitude lower raw Chamfer and bounding-box error than all Cadrille variants, while also outperforming Cadrille-text and Cadrille-image on PCA-aligned overlap and DINO similarity. The Cadrille point-cloud setting is the only Cadrille variant that achieves stronger PCA-normalized overlap metrics than ours, with a lower PCA-Chamfer and higher F@0.05 and DINO similarity. However, this comes with extremely large raw Chamfer and dimensional errors, indicating that the centered-and-scaled shape can be close while the generated CAD geometry remains poorly scaled or placed in the original coordinate system. Thus, the point-cloud result should be interpreted as an oracle-style normalized-shape diagnostic rather than as evidence of stronger absolute CAD reconstruction.

\begin{table}[t]
\centering
\caption{
Cadrille input-diagnostic experiments. We compare the main Cadrille text/image settings with additional expert-text, GT-mesh-image, and GT-point-cloud variants. We also evaluate our MLP16 pre-fusion model using expert text and two Cadrille-style views rendered from the ground-truth STEP mesh. Best values are shown in bold.
}
\label{tab:app_cadrille_input_diagnostics}
\scriptsize
\setlength{\tabcolsep}{3.0pt}
\renewcommand{\arraystretch}{1.12}
\resizebox{\linewidth}{!}{%
\begin{tabular}{@{}l l r r r r r r r r@{}}
\toprule
Method & Input & $N$ & Exec. $\uparrow$ & Chamfer $\downarrow$ & PCA-Chamfer $\downarrow$ & F@0.05 $\uparrow$ & DINO $\uparrow$ & BBox err. $\downarrow$ & Time $\downarrow$ \tabularnewline
\midrule
Cadrille-text & abstract text & 5000 & 96.4 & 7002.4748 & 0.3921 & 0.0311 & 0.4357 & 330.4846 & 2.16 \tabularnewline
Cadrille-image & rendered images & 5000 & 71.6 & 9478.6945 & 0.1860 & 0.1113 & 0.5364 & 712.0975 & 6.51 \tabularnewline
Cadrille-text & expert text & 500 & 96.2 & 7875.9545 & 0.0359 & 0.2220 & 0.7918 & 404.9766 & 2.86 \tabularnewline
Cadrille-image & GT-mesh images & 500 & \textbf{99.4} & 7302.7823 & 0.1139 & 0.1341 & 0.6260 & 746.6459 & 22.17 \tabularnewline
Cadrille-PC & GT point cloud & 500 & 81.0 & 6480.3842 & \textbf{0.0013} & \textbf{0.9880} & \textbf{0.9638} & 353.5425 & \textbf{2.14} \tabularnewline
\textbf{Ours} & expert text + 2 GT-mesh views & 500 & 95.6 & \textbf{0.0167} & 0.0070 & 0.7443 & 0.8815 & \textbf{0.1662} & 4.80 \tabularnewline
\bottomrule
\end{tabular}%
}
\end{table}

These diagnostics support three conclusions. First, Cadrille improves when provided with more informative expert text, which confirms that the main comparison is not merely penalizing Cadrille for insufficient textual detail. Second, Cadrille also improves when its image input is replaced by Cadrille-style renderings from the ground-truth mesh, showing that the visual diagnostic input is beneficial; however, this improvement is still not sufficient to make the image-conditioned Cadrille variant competitive with our model. Third, the point-cloud oracle variant shows that Cadrille can recover strong centered-and-scaled shape similarity when it receives direct 3D information, but its absolute geometric and dimensional errors remain very large. In contrast, our model with expert text and Cadrille-style GT-mesh views achieves the best absolute CAD fidelity while remaining strong on normalized overlap and rendered-view similarity. This indicates that the proposed model is not simply benefiting from the realistic-rendering input distribution, but also provides a more reliable mapping from multimodal conditioning to executable, dimensionally consistent CadQuery geometry.

\end{document}